\PassOptionsToPackage{table}{xcolor}
\documentclass{article}
\usepackage{iclr2027_conference,times}

\usepackage{amsmath,amsfonts,bm}

\def\eqref#1{equation~\ref{#1}}

\def\1{\bm{1}}

\DeclareMathAlphabet{\mathsfit}{\encodingdefault}{\sfdefault}{m}{sl}
\SetMathAlphabet{\mathsfit}{bold}{\encodingdefault}{\sfdefault}{bx}{n}

\usepackage{hyperref}
\usepackage{url}
\usepackage[utf8]{inputenc}
\usepackage[T1]{fontenc}
\usepackage{hyperref}
\usepackage{url}
\usepackage{booktabs}
\usepackage{amsfonts}
\usepackage{nicefrac}
\usepackage{microtype}
\usepackage[table]{xcolor} 
\usepackage{graphicx}
\usepackage{subcaption}
\definecolor{supgray}{gray}{0.92}
\definecolor{phenoVeg}{HTML}{2E7D32}
\definecolor{phenoFru}{HTML}{6A1B9A}
\definecolor{phenoFlo}{HTML}{C62828}
\definecolor{phenoBud}{HTML}{F5D327}
\newif\ifarxiv
\arxivtrue
\usepackage{fontawesome5}
\usepackage{float}
\usepackage{multirow}
\usepackage{amssymb}
\usepackage{enumitem}
\usepackage{listings}

\usepackage{amsmath}
\usepackage{dsfont}
\usepackage{bm}
\newcommand{\bz}{\bm{z}}

\newcommand{\bh}{\bm{h}}

\usepackage{xspace}
\newcommand{\name}{PhenoMap\xspace}

\title{\name: Phenological Neural Fields \\ for Ecological Mapping}

\author{Daniel Cher\thanks{Equal contribution.}, Brian Wei\footnotemark[1], Srikumar Sastry, Eric Xing, \\
\textbf{Phoenix Jarosz, Rowan Sandvig \& Nathan Jacobs} \\
Washington University in St. Louis
}

\iclrfinalcopy
\begin{document}

\maketitle
\lhead{}
\renewcommand{\headrulewidth}{0pt}

\begin{abstract}

Foundation models in scientific domains have predominantly organized representations around a single dominant axis of supervision. In biology, this axis has been species identity, typically captured via image--text contrastive pretraining or multimodal systems that use species as the binding modality. Yet for plants, visual appearance changes dynamically across developmental stages, a process known as \emph{phenology}, making species an incomplete signature. Dedicated phenology models reduce this variability to narrow classification targets, while standard taxonomic foundation models encode species identity with bias to phenophases overrepresented in training distributions. To close this gap, we introduce \textbf{\name}, a multimodal model that leverages time, location, climate, and species to produce factorized species and phenology embeddings aligned with plant imagery. To train and benchmark our model, we curate \textbf{Pheno3M}, pairing citizen-science plant imagery and phenophase annotations with per-observation climate histories and satellite-derived environmental features, and an external benchmark of standardized USA-NPN survey records. We extensively evaluate \name on new phenological benchmarks built from Pheno3M, where it excels on compositional species $\times$ phenophase and fine-grained phenophase retrieval. We further demonstrate its utility by qualitatively showing phenological processes emerging when the spatiotemporal field is queried as a map, and evaluating those learned embeddings on USA-NPN survey records. Code and data are available at \url{https://github.com/mvrl/phenomap}.
\vspace{-10pt}
\end{abstract}
\begin{figure}[H]
    \centering
    \includegraphics[width=0.65\linewidth]{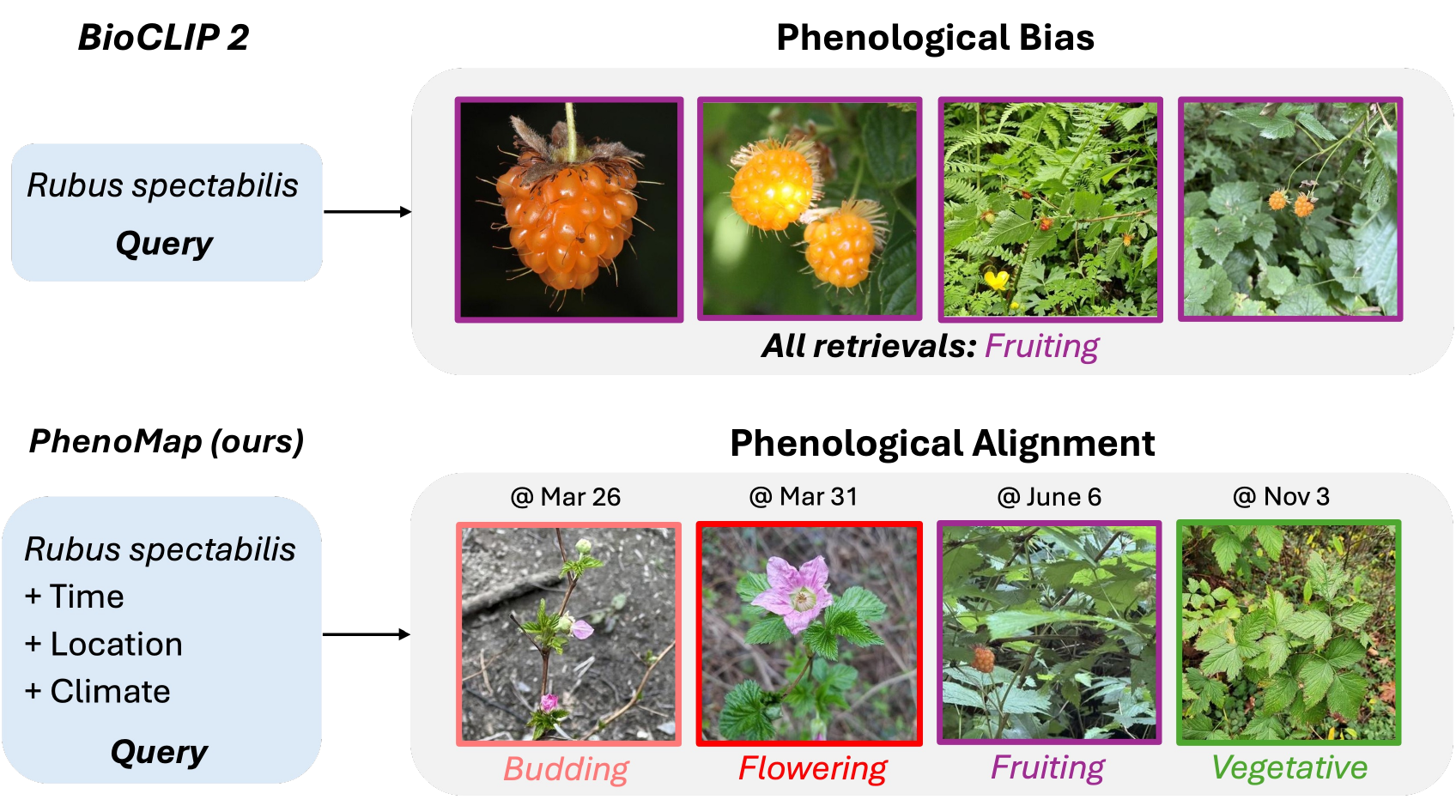}
    \caption{\textbf{Overcoming phenological bias in taxonomic foundation models.} Standard taxonomic foundation models (e.g. BioCLIP 2~\citep{gu2025bioclip2}) exhibit dataset-driven phenological bias \textit{(top)}. Our \name framework leverages time, location, and climate context to generate phenologically aware embeddings, achieving phenological alignment across a species' entire lifecycle \textit{(bottom)}.}
    \label{fig:ppe_teaser}
\end{figure}

\section{Introduction}
\label{sec:intro}

Web-scale pretraining based on cross-modal matching has been a dominant paradigm in machine learning literature, with early works like CLIP~\citep{radford2021learning}, inspiring similarly trained foundation models in other domains~\citep{zhang2023biomedclip,remoteclip,wu2023clap}. Ecology has been no exception, with ecological foundation models~\citep{stevens2024bioclip,yang2024arboretum} showing strong performance on the longstanding species recognition task, with recent work scaling to hundreds of millions of pretraining  images~\citep{gu2025bioclip2}. However, in the ecological domain, the matching task between visual appearance and species identity is a complex function largely governed by \textit{phenology}: the biologically grounded process by which species change across seasons. Understanding the range of appearances a species takes on is a major component of the formal study of plant ecology~\citep{west1989phenotypic, des2021conserving}. Phenological states and transitions are among the most sensitive biological indicators of climate change~\citep{parmesan2003biological,cleland2007phenology}, modulate ecosystem-scale carbon, water, and energy fluxes~\citep{richardson2013phenology}, and propagate timing shifts across food-web hierarchies~\citep{edwards2004trophic}. 

Despite phenology's foundational role in these applications, state-of-the-art models for ecology still fail to encode these dynamics. This shortcoming can be largely attributed to misalignment between dominant pretraining objectives and the structure of phenological variation. Models like BioCLIP~\citep{stevens2024bioclip} optimize a matching loss between species identity and ecological imagery, which encourages the model to discard variance in imagery that cannot be explained by coarse species labels. Standard contrastive losses only preserve the information shared between paired views~\citep{liang2023factorized}. As a result, phenological signals, which the species label does not encode, are among the variance discarded. BioCLIP 2~\citep{gu2025bioclip2} responds by scaling pretraining to hundreds of millions of images to residually encode intra-species structure. While scale erodes the effect, it does not close it. The residual remains entangled with species identity and lacks cross-modal alignment, meaning species text cannot query specific phenophases (Figure~\ref{fig:ppe_teaser}). Furthermore, because observational datasets are heavily biased toward salient developmental phases like \textit{flowering}, we show in \S~\ref{sec:entanglement} that text embeddings absorb phenological bias, consistent with other findings in representation learning that show it is difficult to factorize these underlying dynamics without inductive biases~\citep{locatello2019challenging}.

In contrast, works that target phenology treat it as an isolated prediction task rather than an axis of a shared representation with species. Image-based phenophase classifiers operate at small scale or with binary supervision~\citep{reeb2022}, climate-time-series models predict phenological dates without imagery~\citep{garnot2025phenoformer,liu2024deepphenomem}, and pixel-scale satellite models forecast vegetation indices as a community-level proxy~\citep{benson2023earthnet}. None of these approaches produce a unified understanding of the visual and taxonomic traits that define ecological tasks.

In this work, we aim to bridge gaps in ecological representation learning by injecting phenologically-grounded indicators into foundation models. We make three contributions:
\begin{itemize}[leftmargin=*]
    \item We introduce \emph{\name}, a multimodal model that produces factorized species and phenology embeddings. The species channel is aligned with species text, and the phenology channel with a species-conditioned spatiotemporal neural field.
    \item We curate \emph{Pheno3M}, pairing $\sim$3M citizen-science plant observations~\citep{inaturalistdata} and their phenophase annotations with per-observation climate histories and satellite-derived environmental features, and an external benchmark of standardized survey records from the USA National Phenology Network~\citep{schwartz2012usanpn}. 
    \item We show analytically and empirically that species-supervised foundation models absorb the phenological bias of their training data, and that \name removes it. \name outperforms species-aligned baselines on cross-modal phenophase retrieval, on compositional species$\times$phenophase queries, and on USA-NPN survey records. Its embeddings also recover species-specific phenology across space and time.
\end{itemize}
\section{Related Work}
\label{sec:related-work}

\textbf{Foundation models for taxonomic imagery.} Foundation models for taxonomic imagery largely organize around species identity, either through image--text contrastive pretraining over taxonomic labels~\citep{stevens2024bioclip,gu2025bioclip2,yang2024arboretum} or by treating species imagery as the binding modality across geography, satellite, audio, DNA and text~\citep{sastry2024birdsat,huynh2024contrastive,sastry2024taxabind,gong2024clibd,Daroya_2025_ICCV,sastry2025prom3e,zhang2025biocap,khanal2024psm}. Adjacent lines of work have modeled the hierarchical structure of the tree of life~\citep{sastry2025global,gong2025hyperbolic} and works like PlantTraitNet~\citep{sharma2026planttraitnet} predict plant traits from imagery in a multi-task framework. Recently, BioCLIP 2~\citep{gu2025bioclip2} showed that scaling species-aligned objectives to hundreds of millions of images yields emergent capabilities within vision encoders, capturing animal life stages and sex in intra-species residual subspaces. This emergent intra-species structure is reported on animal life-stage and sex axes. Whether it transfers to plant phenophase is a distinct empirical question we investigate in \S~\ref{sec:experiments}. As this emergence is confined to the image space, cross-modal phenological querying is unsupported.

\textbf{Spatiotemporal grounding and structured supervision.} Beyond species identity, spatial and temporal context provide additional signals for learning visual representations. Early work incorporated spatio-temporal priors to enhance species classification~\citep{mac2019presence}. Early coordinate-encoding work introduced multi-scale spatial representations~\citep{mai2020grid} while others learned species-conditioned spatial priors from location and satellite imagery~\citep{cole2023sinr, hamilton2024combining, sastry2024ldsdm, teng2023satbird, dollinger2024sat,lange2025feedforward}. Image-location contrastive pretraining methods yielded general-purpose location encoders~\citep{cepeda2023geoclip,klemmer2023satclip,mai2023csp,dhakal2024range}, and other work jointly embeds images, time, and location for compositional retrieval~\citep{zhai2017learning, shatwell2025gtloc}. Foundation-scale satellite embeddings extend this to dense, globally available spatial features~\citep{brown2025alphaearth}. These models ground representations in time and space as \emph{universal} axes, leaving species-conditioned axes like phenology unsupervised: two plants in the same phenophase at different places and dates stay far apart in latent space. Structured contrastive objectives can encode such relations, but SupCon~\citep{khosla2020supcon} treats all same-phenophase observations as equal positives, ignoring the matched field context, and Rank-N-Contrast~\citep{zha2023rank} and ConOrd~\citep{lee2026conord} assume a linear order, missing adjacency across the cycle boundary. \name aligns each image with its matched field context while respecting shared phenophases and their cyclic order.

\textbf{Phenology modeling and benchmarks.} Phenology has long been studied through process models~\citep{hufkens2018phenor,basler2016evaluation} and standardized growth-stage scales~\citep{meier2018bbch}, and, recently, through deep models predicting phenological dates from climate time series~\citep{garnot2025phenoformer,liu2024deepphenomem}. Pixel-scale satellite work models vegetation indices over time as a community-level phenological proxy~\citep{benson2023earthnet}. Phenology benchmarks remain site-specific, species-specific~\citep{reeb2022}, pixel-scale, or binary~\citep{dinnage2025phenovision} in nature. Citizen-science platforms~\citep{inaturalistdata} and phenology observer networks~\citep{schwartz2012usanpn} provide rich raw data, but have not been packaged into a large-scale, individual-image, phenophase-labeled benchmark. Recent ecology benchmarks focus on species identification or distribution rather than phenophase~\citep{goeau2025overview,teng2023satbird,picek2024geoplant,picek2024geolifeclef}. Pheno3M fills this gap with a large-scale, image-grounded phenophase corpus, and \name is the first model to tie individual plant imagery to phenophase under joint species and spatiotemporal supervision.
\begin{figure}[t]
\centering
\begin{minipage}[c]{0.53\linewidth}
    \centering
    \includegraphics[width=\linewidth]{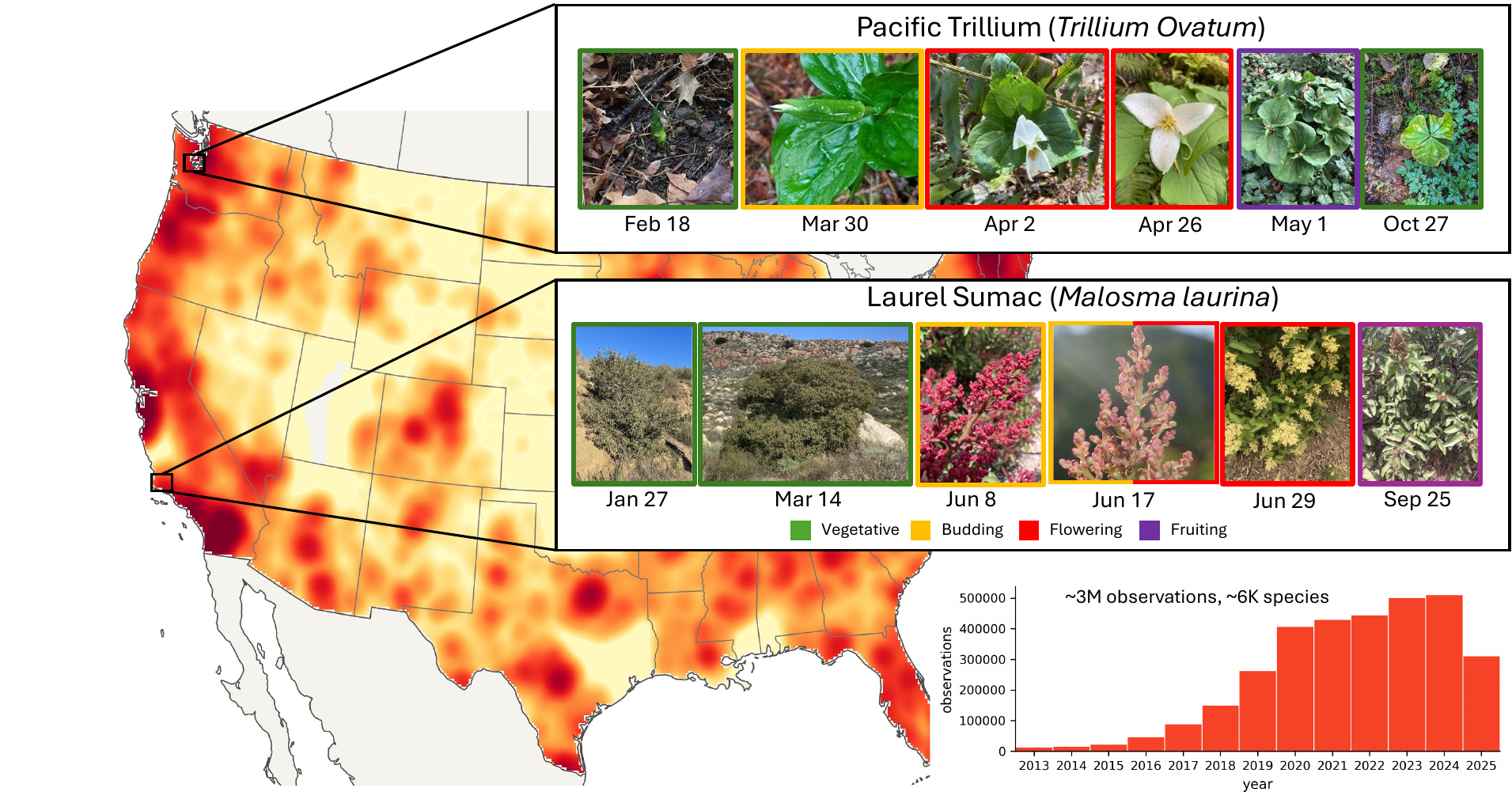}
\end{minipage}\hfill
\begin{minipage}[c]{0.38\linewidth}
    \centering
    \scriptsize
    \setlength{\tabcolsep}{3pt}
    \renewcommand{\arraystretch}{1.05}
    \resizebox{\linewidth}{!}{%
    \begin{tabular}{@{}l r l@{}}
    \toprule
    \textbf{Benchmark} & \textbf{Size} & \textbf{Phenology} \\
    \midrule
    iNat-21 (Plants)~\citep{vanhorn2021benchmarking}          & 1.2M & --- \\
    PlantCLEF 2022            & 4M   & --- \\
    GeoPlant                  & 5M   & --- \\
    BioTrove (Plants)         & 67M  & --- \\
    TreeOfLife-200M (Plants)  & 101M & --- \\
    PlantTraitNet             & 307K & --- \\
    \midrule
    Phenology-2.4K            & 2.4K & 4-stage, 3 species \\
    PhenoVision               & 1.5M & binary flower/fruit \\
    \midrule
    \rowcolor{supgray}Pheno3M (ours) & 3M & 4-stage + 25 concepts \\
    \bottomrule
    \end{tabular}}
\end{minipage}
\caption{\textbf{Pheno3M.} A large-scale plant phenology dataset of \textbf{$\sim$3M citizen-science observations} spanning $\sim$6.8K species annotated with 4-class multi-hot phenophase labels (\textcolor{phenoVeg}{vegetative}, \textcolor{phenoBud}{budding}, \textcolor{phenoFlo}{flowering}, \textcolor{phenoFru}{fruiting}). \textbf{Left:} observation density (spatially and temporally) with per-location phenophase progressions. We show the spring-flowering \textit{Trillium ovatum} and the summer-flowering \textit{Malosma laurina} illustrating within-species visual transitions. \textbf{Right (table):} Comparison to existing plant-image datasets and benchmarks.}
\label{fig:pheno4m}
\end{figure}

\section{Pheno3M}
\label{sec:dataset}

\textbf{Source and phenophase labels.} Pheno3M consists of approximately 3M plant observations spanning $\sim$6.8K species, curated from research-grade iNaturalist records~\citep{inaturalistdata} with phenology annotations. Each observation $(\mathbf{x}, s, \ell, t, \mathbf{y})$ pairs a ground-level photograph $\mathbf{x}$ with a species identifier $s$, a geographic location $\ell$ $(\text{lat}, \text{lon})$, an observation date $t$, and a phenophase label $\mathbf{y} \in \{0,1\}^{4}$ over four cyclically ordered phases: \emph{no phenology / vegetative}, \emph{budding}, \emph{flowering}, and \emph{fruiting}. The label is multi-hot with a single observation possibly having co-occurring phenophases. Adjacent phenophases are visually and ecologically more similar than distant ones. Pheno3M is restricted to the continental United States, 2013--2025 (partial 2025 year). Figure~\ref{fig:pheno4m} summarizes spatial and temporal coverage, and example progressions. 

\textbf{Phenological concepts.} Compared to published phenological scales, four phenophases are too coarse to capture within-phase variation. We therefore define \textbf{25} fine-grained phenological concepts, each visually grounded and linked to the four coarse phenophases, drawing on seasonal partitioning in ecological analyses, visible phenology staging in observer networds~\citep{cleland2007phenology,richardson2013phenology,schwartz2012usanpn}, and the principal growth stages of the BBCH scale~\citep{meier2018bbch}. We describe the VLM-based pipeline for synthesizing concept annotations in App.~\ref{app:concepts} and validate them in App.~\ref{app:concept-validation}.

\textbf{Generalization splits.} We construct two observation-level held-out splits: \textbf{(i) random}, i.i.d.\ held-out observations measuring in-distribution performance, and \textbf{(ii) spatial}, held-out geographic clusters measuring transfer to unseen regions. Refer to App.~\ref{app:splits} for more details.

\textbf{Spatiotemporal signals.} To support the field branch (\S\ref{sec:methodology}), every observation is augmented with a year-long daily PRISM climate history~\citep{daly2008prism} preceding the observation date and an AlphaEarth satellite embedding~\citep{brown2025alphaearth} sampled at the observation coordinates.

\textbf{USA-NPN (external evaluation).}  We curate a visit-level benchmark from the USA National Phenology Network (USA-NPN) Status \& Intensity product~\citep{usanpn_status_data}. Observers revisit plants following standardized protocols~\citep{denny2014standardized,schwartz2012usanpn}. We apply four quality filters and two structural steps (App.~\ref{app:npn-construction}), following the data-cleaning steps documented with the \texttt{rnpn} package~\citep{switzer2026rnpn} and the product documentation~\citep{rosemartin2018usanpn}. The corpus contains 3.78M visits (one per individual plant and date) across 1,312 species (2013--2025, Plantae, contiguous United States) with complete climate and satellite context. We collapse growth-form-dependent phenophases into 13 USA-NPN plant phenophase classes and represent each visit as a multi-label vector. Reported cells are binary. Unreported and non-applicable cells are masked~\citep{rosemartin2018usanpn,garnot2025phenoformer}. This benchmark is disjoint from Pheno3M and evaluates transfer from opportunistic photos to standardized phenological surveys.

\section{Methodology}
\label{sec:methodology}
\begin{figure}
    \centering
    \includegraphics[width=\linewidth]{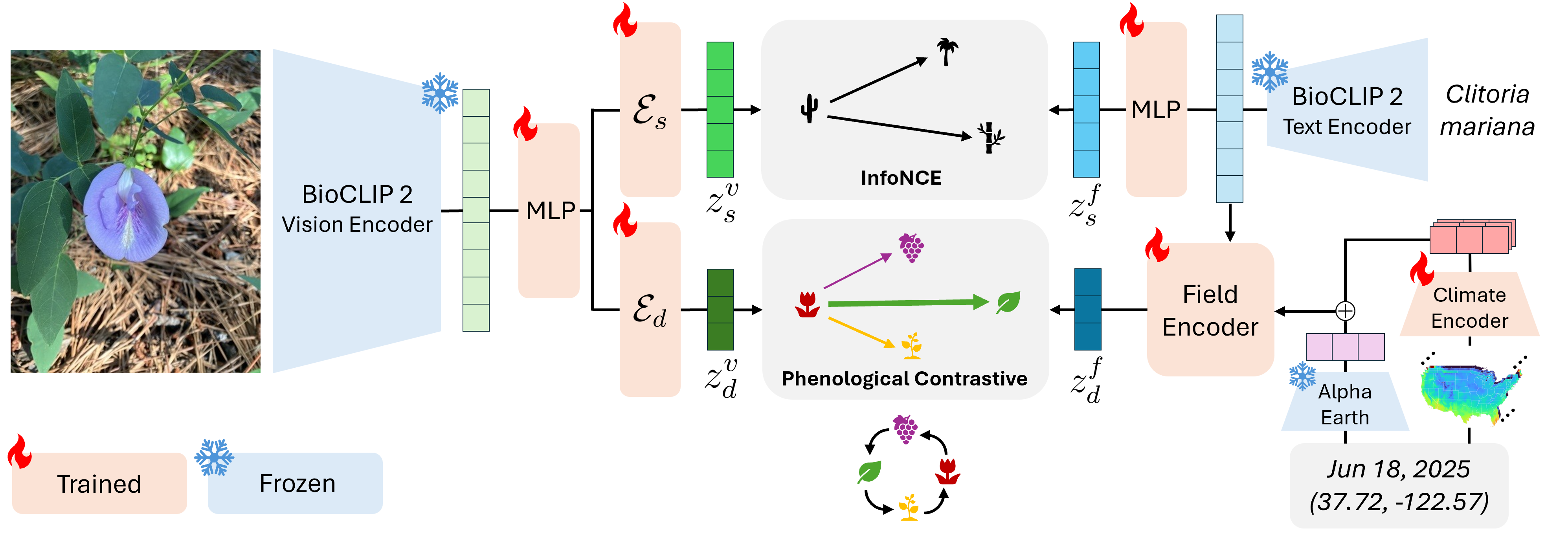}
    \caption{\textbf{\name Architecture.} Frozen BioCLIP 2 encoders process species text and plant imagery. The visual embeddings are factorized into static ($\bz_s^v$) and dynamic ($\bz_d^v$) components via MLPs and aligned with corresponding text and environmental field embeddings ($\bz_s^f$, $\bz_d^f$) using dual contrastive losses, while a decoder (omitted from the figure for clarity) reconstructs the original visual embedding.}
    \label{fig:ppe_arch}
\end{figure}

We learn cross-modal representations of phenology by factorizing visual embeddings into \textit{static} and \textit{dynamic} components corresponding to species and phenological supervision, respectively. We summarize the architecture of \name in Figure~\ref{fig:ppe_arch}.

\subsection{Architecture}
\label{sec:method:arch}

\textbf{Image Branch}. A frozen BioCLIP 2 image embedding $\bz$ is passed through an MLP to a static encoder and a dynamic encoder, giving the factorized embeddings $\bz_s^v = \mathcal{E}_s(\bz)$ and $\bz_d^v = \mathcal{E}_d(\bz)$. Both encoders use the same MLP design and differ in their supervision. To prevent representation collapse, a decoder $\mathcal{D}$ reconstructs the original embedding $\bz$ from both factors.

\textbf{Field Branch}. For the static field embedding ($\bz^f_s$), a frozen BioCLIP 2 species embedding is passed through a projection. The dynamic field embedding ($\bz^f_d$) captures environmental context using the observation's geolocation and day-of-year to extract an AlphaEarth embedding and a 365-day PRISM climate window. The PRISM data is processed by a learnable convolutional climate encoder into weekly tokens. These tokens, alongside the AlphaEarth embedding, are fed into a self-attention transformer. Since phenological responses are intrinsically tied to taxonomy, the frozen species embedding conditions the transformer blocks using zero-initialized adaptive layer normalization~\citep{peebles2023scalable}. Because it maps any species, location, and date to a phenology embedding, the field branch is a species-conditioned spatiotemporal neural field, which we query on a grid of the Contiguous United States (CONUS) in \S\ref{sec:field-ica}.
Further architectural details are provided in App.~\ref{app:implementation}.

\subsection{Training Objective}
\label{sec:method:loss}

The composite objective is formulated as:
\begin{equation}
  \mathcal{L} \;=\; \mathcal{L}_{\text{recon}} \;+\; \lambda_s \mathcal{L}_{\text{static}} \;+\; \lambda_d \mathcal{L}_{\text{dynamic}},
  \label{eq:total}
\end{equation}
where $\lambda_s$ and $\lambda_d$ are the contrastive loss weights, both set to $4.0$.

To prevent the collapse of the visual embeddings, we apply a Mean Squared Error (MSE) reconstruction loss $\mathcal{L}_{\text{recon}}$ to the frozen representation $\bz$. To align the static visual ($\bz_s^v$) and field ($\bz_s^f$) embeddings, we use a standard InfoNCE loss~\citep{oord2018representation} across the batch $B=8192$, with temperature $\tau_s=0.07$:
\begin{equation}
  \mathcal{L}_{\text{static}} \;=\; - \frac{1}{B} \sum_{i=1}^B \log \frac{\exp\bigl((\bz_{s,i}^v)^\top \bz_{s,i}^f / \tau_s\bigr)}{\sum_{k=1}^B \exp\bigl((\bz_{s,i}^v)^\top \bz_{s,k}^f / \tau_s\bigr)}.
\end{equation}

\subsubsection{Phenological Contrastive Loss}
\label{sec:method:loss:dynamic}

We align paired image and field embeddings using a cyclically weighted contrastive loss, which penalizes similarity between opposite phenophases more strongly than between adjacent ones. To allow variation within each phenophase, we use only matched image--field pairs as positives and mask other samples sharing a phenophase.

Let $\bh \in \mathds{R}^{2B \times D}$ be the concatenation of the $B$ dynamic image and $B$ dynamic field embeddings in a batch, $p(i)$ the index of the cross-modal positive for anchor $i$, and $W_{ik}$ a cyclic weight that masks negatives at the anchor's phenophase and down-weights adjacent ones ($W_{ik} = 0.8$). The dynamic alignment loss is:
\begin{equation}
  \label{eq:dynamic}
  \mathcal{L}_{\text{dynamic}} = - \frac{1}{2B} \sum_{i=1}^{2B} \log \frac{ \exp\Bigl( \bh_i^\top \bh_{p(i)} / \tau_d \Bigr) }{ \sum_{k=1, k \neq i}^{2B} W_{ik} \exp\Bigl( \bh_i^\top \bh_k / \tau_d \Bigr) },
\end{equation}
where $\tau_d = 0.1$ is the temperature scale and $W_{i, p(i)} = 1$ for the matched positive pair.

\subsection{Batch Balancing}
\label{sec:method:batch}
Training must balance $\mathcal{L}_{\text{static}}$, which relies on high intra-species density, and $\mathcal{L}_{\text{dynamic}}$, which requires balanced phenological coverage. We achieve this with a species-stratified, phenology-balanced sampling strategy. Each round assigns a budget of 128 samples per species, divided equally across its observed phenophases. To prevent dominant phenological states from biasing the dynamic loss, we cap each phase's allocation at the species' median per-phase count. A species with all four phases therefore contributes at most 32 samples per phase.

\begin{table*}[t]
\centering
\caption{\textbf{Training Skew and Species $\rightarrow$ Image Phenological Retrieval Bias.} (Top) Phenophase proportions in Pheno3M and its overlap with TOL-200M. (Bottom) Mean retrieval rate per phenophase $\pm$ 95\% CI in a balanced gallery (null $=0.25$). \textbf{Bolding} indicates significant deviation from the null ($p<0.003$), while JSD is Jensen--Shannon Divergence of each row's distribution to the null. $\bz_s$ is the static PhenoMap embedding.}
\scriptsize
\begin{tabular}{lccccc}
\toprule
Train Dataset / Model & Vegetative & Budding & Flowering & Fruiting & JSD ($\downarrow$) \\
\midrule
Pheno3M & $0.15$ & $0.12$ & $0.57$ & $0.17$ & -- \\
Pheno3M $\wedge$ TOL-200M & $0.17$ & $0.10$ & $0.56$ & $0.17$ & -- \\
\midrule
TaxaBind~\citep{sastry2024taxabind} & $\mathbf{0.13} \pm 0.015$ & $\mathbf{0.29} \pm 0.017$ & $\mathbf{0.33} \pm 0.018$ & $0.25 \pm 0.017$ & $0.0126$ \\
BioCLIP~\citep{stevens2024bioclip} & $\mathbf{0.13} \pm 0.015$ & $\mathbf{0.29} \pm 0.017$ & $\mathbf{0.33} \pm 0.017$ & $0.24 \pm 0.017$ & $0.0130$ \\
BioCLIP 2~\citep{gu2025bioclip2} & $\mathbf{0.18} \pm 0.017$ & $0.26 \pm 0.015$ & $\mathbf{0.29} \pm 0.017$ & $\mathbf{0.28} \pm 0.017$ & $0.0040$ \\
Ours $\bz_s$ (random batching) & $\mathbf{0.19} \pm 0.016$ & $0.27 \pm 0.015$ & $\mathbf{0.28} \pm 0.016$ & $0.26 \pm 0.015$ & $0.0026$ \\
\rowcolor{supgray}Ours $\bz_s$ (balanced batching) & $0.25 \pm 0.016$ & $0.25 \pm 0.015$ & $0.24 \pm 0.015$ & $0.26 \pm 0.016$ & $0.0001$ \\
\toprule
\textit{Unbiased null} & $0.25$ & $0.25$ & $0.25$ & $0.25$ & $0.0000$ \\
\bottomrule
\end{tabular}
\vspace{4pt}
\label{tab:retrieval-bias}
\end{table*}

\section{Experiments}
\label{sec:experiments}

\subsection{Phenology as a First-Class Channel}
\label{sec:entanglement}

Citizen-science training data are skewed toward conspicuous phenophases (Table~\ref{tab:retrieval-bias}), and models trained with only species-level supervision inherit this skew, making their performance unstable across phenological states. Because general contrastive objectives are hypersensitive to batch-distribution skew, they pull the species text embedding toward the most frequent visual phenological state~\citep{oord2018representation,radford2021learning} (see App.~\ref{app:infonce-proof}). Empirically, web-scraped datasets suffer from severe observation bias toward conspicuous phenology~\citep{iwanycki2022comparison, chapman2015unbiased}, and as shown in Table~\ref{tab:retrieval-bias}, datasets like Pheno3M and its overlap with TOL-200M are heavily skewed toward flowering imagery.

To quantify how this bias impacts taxonomic representations, we isolate and test the species axis directly. We pool our test sets to construct a perfectly balanced gallery for $344$ species, each containing exactly $K=8$ images per phenological state ($32$ images per species). We then query this gallery using species-name text embeddings and record the distribution of the top-$8$ retrievals. If a model's representation is truly agnostic to phenological change, the retrieval rate should be uniform.

All baseline models significantly overrepresent flowering imagery, as shown in Table~\ref{tab:retrieval-bias}. Incorporating other modalities (e.g., TaxaBind: flowering at 0.33) and scaling up training data (e.g., BioCLIP to BioCLIP 2) fail to resolve this bias. Budding and fruiting are also over-retrieved (0.29 budding for TaxaBind and BioCLIP) despite their low training share, which we attribute to shortcut learning on their highly discriminative visual features. To isolate the impact of our balanced batching, we compare with random batching, which underrepresents the vegetative phenophase (0.19) and overrepresents flowering (0.28) like baseline models. However, after balancing, the retrieval rates stabilize across all phenophases, demonstrating the phenological invariance of our static representations. On species identification, \name's static channel has the highest accuracy in every phenophase and the smallest flowering-to-vegetative gap (App.~\ref{app:species-id-phenophase}, Table~\ref{tab:species-id-phenophase}).

\begin{figure}[t]
    \centering
    \includegraphics[width=\linewidth]{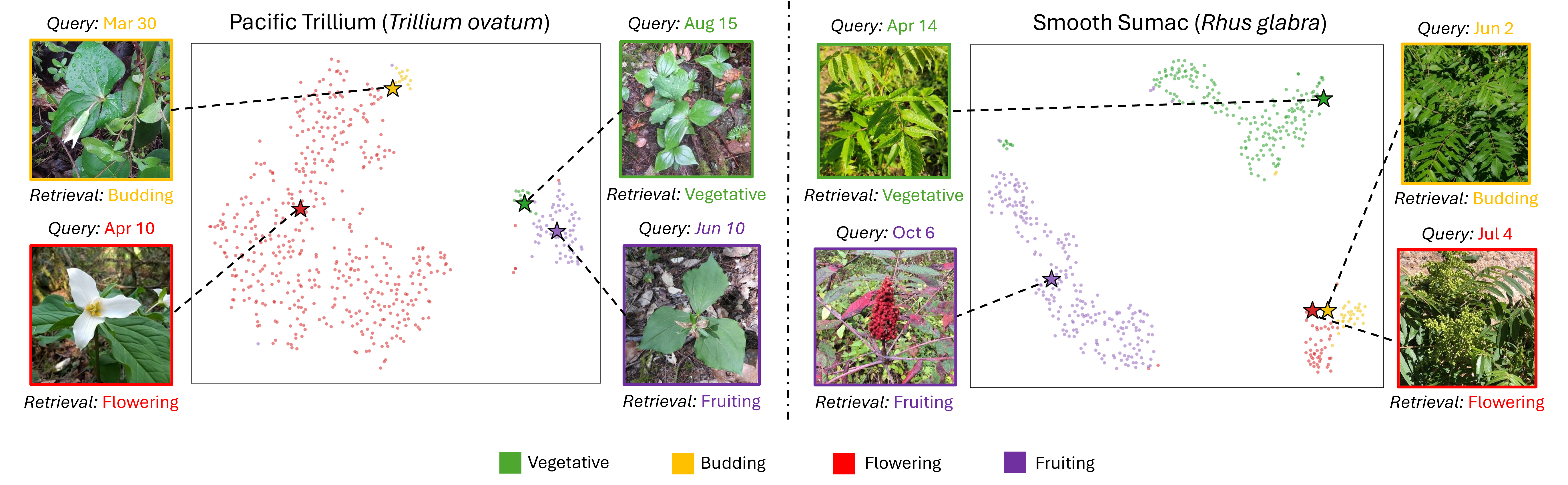}
    \caption{\textbf{Field$\to$Image retrieval in dynamic latent space.} In this t-SNE projection, dynamic image embeddings (circles) organize by phenophase, while field queries (stars) retrieve imagery at matching phenological stages.}
    \label{fig:dyn_retrieval_tsne}
\end{figure}

\vspace{-10pt}

\subsection{Phenological and compositional retrieval}

\paragraph{Task setup.} We define two complementary retrieval benchmarks. \emph{Compositional matched-pair retrieval} (Table~\ref{tab:matched-pair}) asks whether a query retrieves images that jointly match \emph{species $\land$ phenophase}. We report Recall@5, Recall@10 and mAP for field$\to$image and image$\to$image across splits. \name ranks gallery items by late fusion of the two channels, $s = \alpha\, s_s + (1-\alpha)\, s_d$, where $s_s$ and $s_d$ are the static- and dynamic-channel similarities, respectively, and $\alpha = 0.9$. Table~\ref{tab:factorized-ablation} compares each channel alone with this fusion. \emph{Fine-grained phenological retrieval} (Table~\ref{tab:ndcg-combined-k5}) instead ranks with a 25-concept caption relevance signal at NDCG@5, using the full pool, same-species and cross-species galleries. The cross-species columns evaluate phenophase transfer without shared taxonomy.

\paragraph{Baselines.} In addition to pretrained baselines~\citep{gu2025bioclip2, stevens2024bioclip, yang2024arboretum, sastry2024taxabind, sastry2025prom3e, sastry2025global}, we fine-tune BioCLIP 2's vision encoder on the species labels in our training dataset (BioCLIP 2-FT). We also fine-tune the BioCLIP 2 vision encoder on a probing objective for phenophase classification using a simple binary cross-entropy loss (BioCLIP 2-Sup). We use LoRA~\citep{hu2022lora} for both models.

\begin{table}[t]
    \centering
    \renewcommand{\arraystretch}{1.2}
    \setlength{\aboverulesep}{0pt}
    \setlength{\belowrulesep}{0pt}
    \caption{\textbf{Compositional matched-pair retrieval (species $\land$ phenophase).} Recall@5, Recall@10, and mean average precision for field$\to$image and image$\to$image retrieval on the random and spatial test splits. A gallery item is relevant only when species and coarse phenophase both match the query. Values are percentages; best per column in bold.}
    \resizebox{\textwidth}{!}{%
    \begin{tabular}{l | ccc ccc | ccc ccc}
    \hline
    \multirow{3}{*}{\textbf{Method}}
    & \multicolumn{6}{c|}{\textbf{Field$\to$Image Retrieval}}
    & \multicolumn{6}{c}{\textbf{Image$\to$Image Retrieval}} \\
    \cline{2-13}
    & \multicolumn{3}{c}{\textbf{Random}}
    & \multicolumn{3}{c|}{\textbf{Spatial}}
    & \multicolumn{3}{c}{\textbf{Random}}
    & \multicolumn{3}{c}{\textbf{Spatial}} \\
    \cmidrule(lr){2-4}\cmidrule(lr){5-7}\cmidrule(lr){8-10}\cmidrule(lr){11-13}
    & $R@5$ & $R@10$ & $mAP$
    & $R@5$ & $R@10$ & $mAP$
    & $R@5$ & $R@10$ & $mAP$
    & $R@5$ & $R@10$ & $mAP$ \\
    \hline
    TaxaBind~\citep{sastry2024taxabind} & 21.0 & 38.0 & 39.5 & 19.7 & 35.5 & 36.7 & 16.7 & 27.0 & 25.6 & 18.4 & 29.4 & 28.6 \\
    RCME~\citep{sastry2025global} & 21.2 & 39.6 & 41.9 & 20.1 & 37.3 & 39.4 & 18.4 & 30.5 & 29.6 & 20.2 & 32.9 & 32.6 \\
    ProM3E~\citep{sastry2025prom3e}   & 13.8 & 24.4 & 23.9 & 12.4 & 21.8 & 21.6 & 16.7 & 27.0 & 25.6 & 18.4 & 29.4 & 28.6 \\
    BioTrove-CLIP~\citep{yang2024arboretum} & 12.5 & 24.8 & 27.2 & 11.9 & 23.4 & 25.5 & 20.9 & 36.1 & 36.6 & 21.9 & 37.4 & 37.6 \\
    BioCLIP~\citep{stevens2024bioclip} & 21.3 & 38.8 & 40.4 & 19.9 & 36.5 & 37.9 & 17.1 & 28.0 & 26.7 & 18.9 & 30.8 & 30.0 \\
    BioCLIP 2~\citep{gu2025bioclip2} & 21.3 & 43.4 & 48.6 & 21.5 & 42.7 & 47.9 & 27.2 & 48.8 & 51.5 & 27.9 & 49.6 & 52.3 \\
    BioCLIP 2--FT~\citep{gu2025bioclip2}  & 23.2 & 44.5 & 49.3 & 20.8 & 39.2 & 43.7 & 25.6 & 46.8 & 51.5 & 25.0 & 45.0 & 48.9 \\
    BioCLIP 2--Sup~\citep{gu2025bioclip2}                    & 22.5 & 43.0 & 47.8 & 20.1 & 38.0 & 42.5 & 27.4 & 50.3 & 54.2 & 27.0 & 48.3 & 52.6 \\
    \hline
    \rowcolor{supgray}\name & \textbf{29.2} & \textbf{55.1} & \textbf{60.3} & \textbf{27.7} & \textbf{52.0} & \textbf{56.7} & \textbf{28.6} & \textbf{52.0} & \textbf{56.1} & \textbf{28.4} & \textbf{51.0} & \textbf{54.9} \\
    \hline
    \end{tabular}%
    }
    \label{tab:matched-pair}
\end{table}

\begin{table*}[t]
    \centering
    \renewcommand{\arraystretch}{1.2}
    \setlength{\aboverulesep}{0pt}
    \setlength{\belowrulesep}{0pt}
     \caption{\textbf{Fine-grained phenological retrieval (25 concepts, NDCG@5).} Field$\to$image and image$\to$image ranking on the random and spatial splits. \textit{Same} restricts the gallery to same-species images, \textit{All} uses the full pool, and \textit{Cross} restricts to cross-species images. Relevance uses caption-derived concept agreement. $\bz_d$ is the dynamic PhenoMap embedding. Best per column in bold.}
    \resizebox{\textwidth}{!}{%
    \begin{tabular}{l | ccc ccc | ccc ccc}
    \hline
    \multirow{3}{*}{\textbf{Method}}
    & \multicolumn{6}{c|}{\textbf{Field$\to$Image Retrieval}}
    & \multicolumn{6}{c}{\textbf{Image$\to$Image Retrieval}} \\
    \cline{2-13}
    & \multicolumn{3}{c}{\textbf{Random}}
    & \multicolumn{3}{c|}{\textbf{Spatial}}
    & \multicolumn{3}{c}{\textbf{Random}}
    & \multicolumn{3}{c}{\textbf{Spatial}} \\
    \cmidrule(lr){2-4}\cmidrule(lr){5-7}\cmidrule(lr){8-10}\cmidrule(lr){11-13}
    & $Same$ & $All$ & $Cross$
    & $Same$ & $All$ & $Cross$
    & $Same$ & $All$ & $Cross$
    & $Same$ & $All$ & $Cross$ \\
    \hline
    TaxaBind~\citep{sastry2024taxabind} & 0.634 & 0.615 & 0.402 & 0.601 & 0.612 & 0.413 & 0.758 & 0.714 & 0.546 & 0.745 & 0.712 & 0.565 \\
    RCME~\citep{sastry2025global} & 0.644 & 0.620 & 0.406 & 0.603 & 0.613 & 0.415 & 0.767 & \textbf{0.719} & \textbf{0.554} & 0.750 & 0.716 & \textbf{0.572} \\
    ProM3E~\citep{sastry2025prom3e} & 0.626 & 0.523 & 0.322 & 0.595 & 0.544 & 0.340 & 0.724 & 0.679 & 0.478 & 0.705 & 0.673 & 0.495 \\
    BioTrove-CLIP~\citep{yang2024arboretum} & 0.621 & 0.601 & 0.387 & 0.592 & 0.591 & 0.412 & 0.746 & 0.701 & 0.493 & 0.737 & 0.697 & 0.515 \\
    BioCLIP~\citep{stevens2024bioclip} & 0.634 & 0.616 & 0.402 & 0.608 & 0.612 & 0.420 & 0.766 & 0.716 & 0.549 & 0.750 & \textbf{0.717} & 0.570 \\
    BioCLIP 2~\citep{gu2025bioclip2} & 0.628 & 0.590 & 0.377 & 0.594 & 0.590 & 0.383 & 0.764 & 0.703 & 0.510 & 0.754 & 0.700 & 0.540 \\
    BioCLIP 2--FT~\citep{gu2025bioclip2} & 0.641 & 0.637 & 0.405 & 0.614 & 0.629 & 0.421 & 0.738 & 0.667 & 0.433 & 0.721 & 0.669 & 0.458 \\
    BioCLIP 2--Sup~\citep{gu2025bioclip2} & 0.640 & 0.635 & 0.402 & 0.612 & 0.625 & 0.418 & 0.762 & 0.688 & 0.460 & 0.745 & 0.682 & 0.475 \\
    \hline
    \rowcolor{supgray}\name $\bz_d$ & \textbf{0.740} & \textbf{0.671} & \textbf{0.502} & \textbf{0.697} & \textbf{0.654} & \textbf{0.498} & \textbf{0.776} & 0.702 & 0.545 & \textbf{0.761} & 0.696 & 0.558 \\
    \hline
    \end{tabular}%
    }
    \label{tab:ndcg-combined-k5}
\end{table*}

\paragraph{Results.} On matched-pair retrieval (Table~\ref{tab:matched-pair}), \name exceeds all baselines with the clearest margins over BioCLIP 2 when queries are field metadata (e.g.\ +7.9 R@5 and +11.7 mAP on Random field$\to$image). On concept retrieval (Table~\ref{tab:ndcg-combined-k5}), \name exceeds most baselines, especially in field$\to$image cross-species cells where species priors are absent (+0.115 NDCG@5 vs.\ BioCLIP 2 on Spatial). BioCLIP 2 improves upon BioCLIP most where species$\times$phase binding dominates, but trails BioCLIP in a majority of fine-grained phenology cells, indicating that scaling species-first contrastive pretraining does not by itself align the representation to within-phase retrieval. Supervising on phenophase naively (BioCLIP 2-Sup) produces similar performance, motivating the need for explicitly disentangled learning. RCME leads image$\to$image cross-species retrieval, which we attribute to its explicit taxonomic hierarchy bridging visual gaps through shared morphology. Figure~\ref{fig:dyn_retrieval_tsne} qualitatively illustrates the dynamic channel with image embeddings organized by phenophase, and field queries retrieving phenologically aligned imagery.

\begin{figure}[t]
    \centering
    \includegraphics[width=\linewidth]{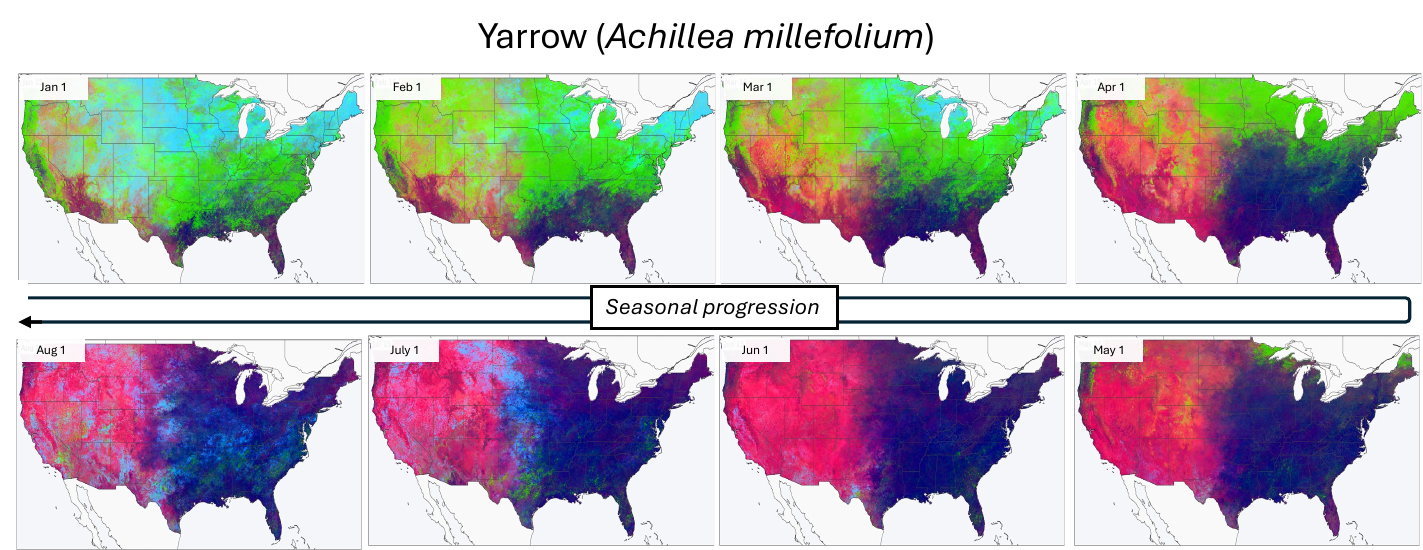}
    \caption{\textbf{Bioclimatic structure in our field encoder.} CONUS field embeddings for \textit{Achillea millefolium} in eight monthly snapshots (January--August), projected via ICA to three components and rendered as RGB. Recovered axes show trends of south$\to$north shift tracking seasonal progression, and a longitudinal component aligned with the $\sim$100th meridian (the canonical East/West bioclimatic divide).}
    \label{fig:achillea-maps}
\end{figure}

\begin{figure}[h]
  \centering
  \includegraphics[width=\textwidth]{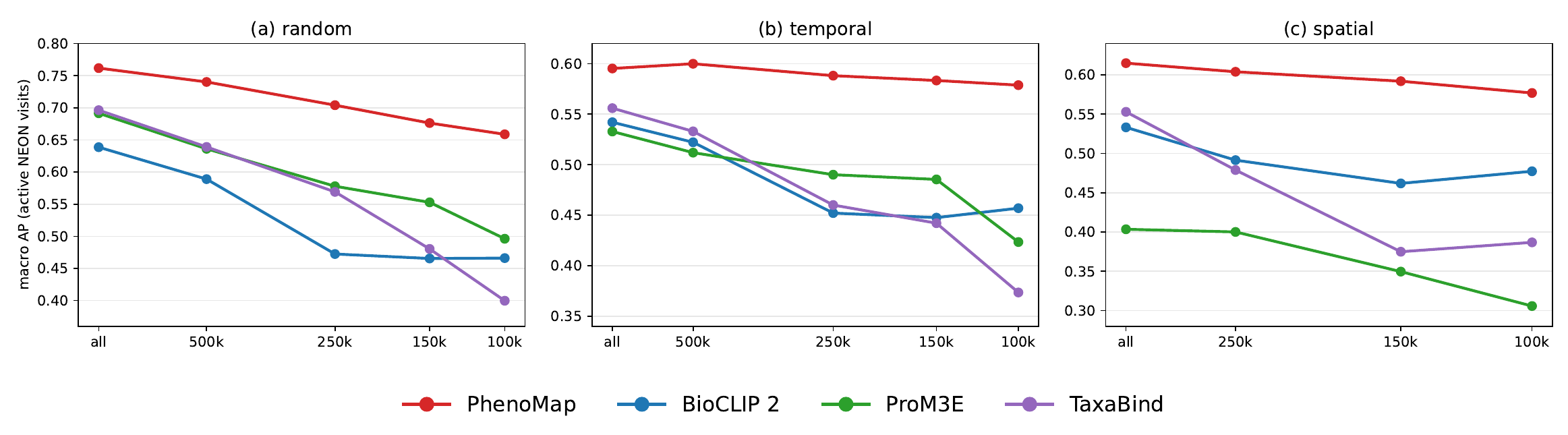}
  \caption{\textbf{USA-NPN evaluation on NEON field-technician records.} Macro AP on active visits over the 8 phenophase classes recorded by NEON vs.\ training-set size, from 100K to all NEON training visits, for random, temporal, and spatial splits. Mean over 3 seeds. Baselines pair species text with year-to-date growing degree days (GDD). \name leads at every budget and degrades more gradually as supervision shrinks.}
  \label{fig:npn-data-efficiency}
\end{figure}

\subsection{USA-NPN evaluation}
\label{sec:results-foundation-probe}

We evaluate frozen foundation features on the USA-NPN visit benchmark from \S\ref{sec:dataset}. We use a species-masked binary cross-entropy over a 13-way multi-label presence of \texttt{phenophase}, matching species-conditioned phenophase heads in prior models~\citep{garnot2025phenoformer,korschens2025plantcapnet}. Figure~\ref{fig:npn-data-efficiency} reports macro average precision (macro AP) on records from professional NEON field technicians, who follow standardized protocols. Probes are trained and evaluated on NEON visits only, over the phenophase classes NEON records. We use three splits, \textbf{random} (stratified visit holdout), \textbf{spatial} (leave-region-out)~\citep{brun2024multispecies}, and \textbf{temporal} (train on early years, test on recent years), with training budgets from 100K visits to all NEON training visits. Every method uses the same two-layer MLP probe (width $128$, dropout $0.1$) on frozen features. Baselines lack a temporal encoder, so we pair them with growing degree days at the observation date, the canonical thermal-time phenology covariate. \name leads at every budget and split, and also on visits from all observers (App.~\ref{app:npn-all-observers}).

\begin{figure*}[t]
\centering
\includegraphics[width=\textwidth]{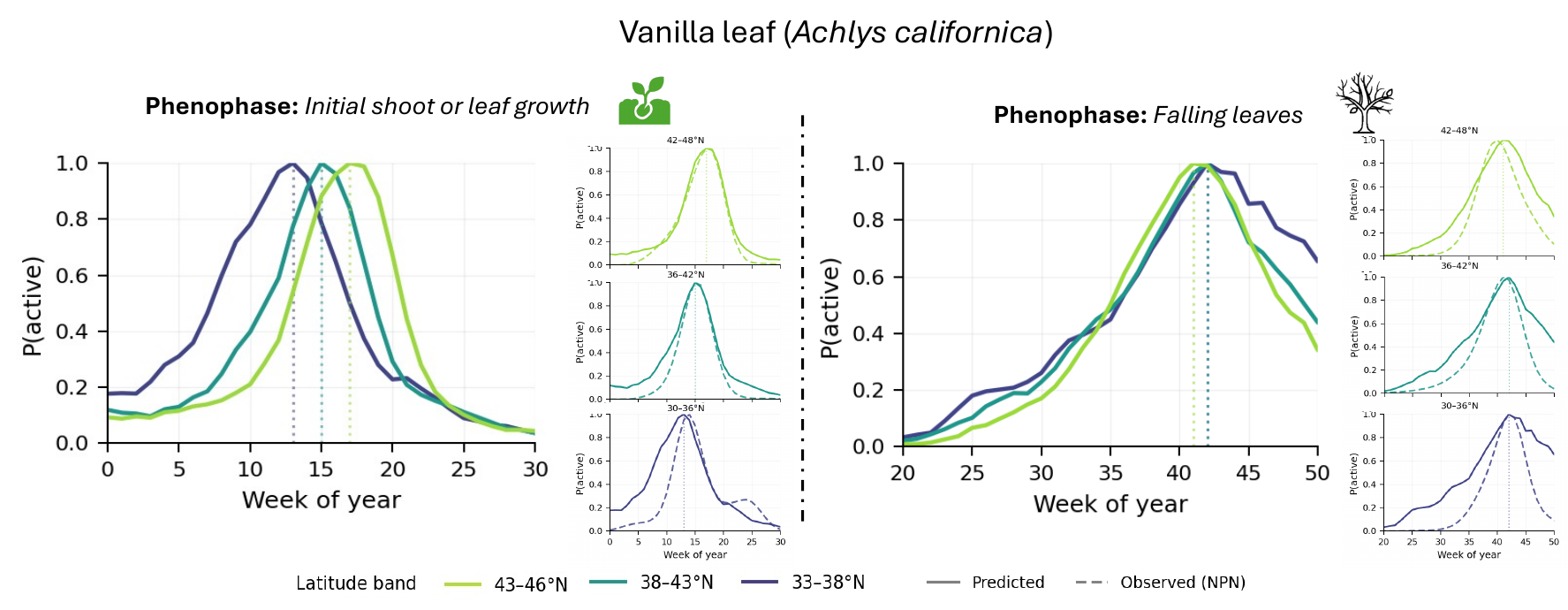}
\caption{\textbf{Predicted vs.\ observed phenophase activity curves.} \textbf{Left:} Initial shoot or leaf growth. \textbf{Right:} Falling leaves. Predicted curves (solid) come from a linear probe on frozen \name field embeddings. Observed curves (dashed) are USA-NPN ground-truth rates. Moving north we see spring onset shifting later and fall senescence shifting earlier.}
\label{fig:phenology-curves}
\end{figure*}

Figure~\ref{fig:phenology-curves} suggests our neural field has internalized phenological structure by comparing predicted and observed phenophase activity curves for Vanilla leaf (\textit{Achlys californica}) across three latitude bands at two phenophases. Spring onset shifts later as latitude increases, while fall senescence shifts earlier, moving in opposite directions across the cycle. This is consistent with latitude-photoperiod-temperature coupling. Predicted curves track the USA-NPN observed rates within each band in timing and amplitude. Construction details are in App.~\ref{app:curve-construction}.

\subsection{Spatiotemporal Neural Field Representations}
\label{sec:field-ica}
\begin{figure}[t]
\centering
\includegraphics[width=0.8\linewidth]{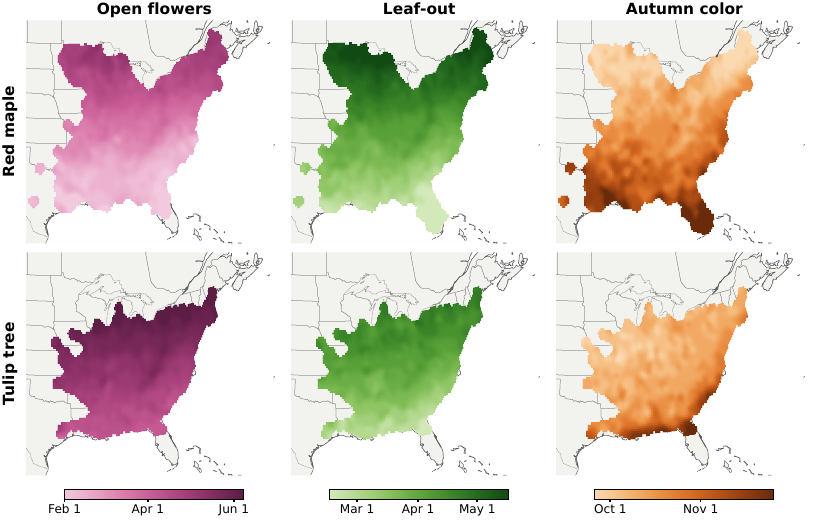}
\caption{\textbf{Phenology maps from the field.} Predicted peak date of open flowers, leaf-out and autumn color (columns) for red maple and tulip tree (rows), read from \name's field by a USA-NPN probe trained without the held-out regions. One color scale per column.}
\label{fig:npn-stage-maps}
\end{figure}

Querying the neural field for a single species over the year on a CONUS grid and decomposing the embeddings with ICA yields phenology maps, shown for January--August in Figure~\ref{fig:achillea-maps}. We observe visible latitudinal trends tied to seasonal development and a longitudinal separation aligned with the 100th meridian, the canonical North American bioclimatic boundary between the humid East and semi-arid West~\citep{seager2018meridian}. This longitudinal boundary is consistent with ecological findings that eastern US phenology is temperature-driven and western US phenology is water-driven~\citep{forrest2010phenology}. Reading the field with the USA-NPN probe (\S\ref{sec:results-foundation-probe}) gives explicit stage maps (Figure~\ref{fig:npn-stage-maps}). Leaf-out advances northward while autumn color progresses southward, and red maple flowers about two weeks before leaf-out, whereas tulip tree flowers about five weeks after. Appendix~\ref{app:phenology-maps} details the procedure, adds first-bloom maps, and scores field-only predictions.

\begin{table}[t]                                                                                                                                                                           
  \centering      
  \renewcommand{\arraystretch}{1.2}
  \setlength{\aboverulesep}{0pt}
  \setlength{\belowrulesep}{0pt}  
  \setlength{\tabcolsep}{3pt}
  
  \caption{\textbf{\name Ablations.} We evaluate on matched-pair retrieval. We use a scaled down version of \name (\name-S), trained for 15k steps. 
  }   \scriptsize                                                  
  \begin{tabular}{l | ccc ccc | ccc ccc}                                                                                                                                                      
  \hline          
  \multirow{3}{*}{\textbf{Method}}
  & \multicolumn{6}{c|}{\textbf{Field$\to$Image Retrieval}}
  & \multicolumn{6}{c}{\textbf{Image$\to$Image Retrieval}} \\
  \cline{2-13}
  & \multicolumn{3}{c}{\textbf{Random}}
  & \multicolumn{3}{c|}{\textbf{Spatial}}
  & \multicolumn{3}{c}{\textbf{Random}}
  & \multicolumn{3}{c}{\textbf{Spatial}} \\
  \cmidrule(lr){2-4}\cmidrule(lr){5-7}\cmidrule(lr){8-10}\cmidrule(lr){11-13}
  & $R@5$ & $R@10$ & $mAP$
  & $R@5$ & $R@10$ & $mAP$
  & $R@5$ & $R@10$ & $mAP$
  & $R@5$ & $R@10$ & $mAP$ \\
  \hline
  \rowcolor{supgray} \name-S & 26.2 & 49.6 & 54.3 & 25.4 & 47.4 & 51.9 & 27.3 & 49.5 & 53.0 & 27.9 & 50.0 & 53.5 \\
  \hline
  \multicolumn{13}{@{}l}{\textit{Architecture}} \\
  \hline
  w/ TaxaBind backbone  & 19.7 & 35.2 & 36.7 & 18.0 & 32.2 & 33.6 & 19.1 & 32.2 & 32.2 & 20.1 & 33.9 & 34.3 \\
  w/ BioCLIP backbone   & 19.2 & 34.4 & 35.3 & 17.6 & 31.7 & 32.8 & 18.1 & 30.4 & 30.1 & 19.4 & 32.6 & 32.7 \\
  w/ DINOv3 (ViT)       & 20.9 & 37.3 & 38.7 & 20.6 & 37.1 & 38.4 & 18.7 & 31.0 & 30.5 & 21.0 & 34.7 & 35.0 \\
  w/ no factorization   & 21.8 & 37.7 & 37.7 & 21.9 & 38.0 & 38.6 & 24.4 & 42.1 & 42.7 & 25.2 & 43.2 & 44.5 \\
  \hline                                                   
  \multicolumn{13}{@{}l}{\textit{Field Encoder Modalities}} \\
  \hline
  w/o AlphaEarth & 26.1 & 49.5 & 54.3 & 25.2 & 47.5 & 51.8 & 27.3 & 49.6 & 53.0 & 27.9 & 49.9 & 53.5 \\
  w/o PRISM      & 21.5 & 42.7 & 47.4 & 21.3 & 41.3 & 46.1 & 26.4 & 47.8 & 51.4 & 27.1 & 48.4 & 52.1 \\
  w/o Species    & 24.8 & 47.2 & 51.8 & 24.0 & 45.0 & 49.4 & 26.8 & 48.6 & 52.0 & 27.3 & 48.8 & 52.2 \\
  \hline
  \end{tabular}%
  \label{tab:matched-pair-k5-log}                                                                                                                                                             
\end{table}

\subsection{Ablations}
\label{sec:ablations}
Table~\ref{tab:matched-pair-k5-log} shows that each component of \name contributes to strong phenological retrieval. Replacing the BioCLIP 2 backbone with other visual backbones significantly reduces retrieval accuracy, emphasizing the importance of a strong pretrained backbone. Using an unfactorized approach also leads to a performance drop, highlighting the need to separate static taxonomic information from dynamic phenological information. Field encoder ablations further show that temporal climate information is the most important contextual signal. In addition, removing the species-conditioning signal also reduces performance, confirming that phenology must be modeled jointly with taxonomy. For additional ablations, please refer to App.~\ref{sec:add_ablate}.

\section{Conclusions}
\label{sec:conclusion}

In this work, we proposed \textbf{\name}, a multimodal model that produces factorized species and phenology embeddings by aligning plant images with species text and a spatiotemporal field encoder. To train \name, we curated \textbf{Pheno3M}, a large-scale dataset of plant observations with phenophase and concept annotations, paired with an external benchmark of standardized USA-NPN survey records. We showed that \name exceeds species-aligned baselines on compositional and fine-grained phenology retrieval, retains accuracy under spatial and temporal shift on USA-NPN, recovers a debiased species channel, and qualitatively shows intuitive trends in its field-encoder latent space. The results showed that phenology can be a first-class representational channel, queryable by species and phenological context. \name provides a strong foundation for phenology-aware ecological research and points the way toward multimodal foundation models that go beyond taxonomy to the within-species axes it suppresses.

\subsection*{Acknowledgments}
This research used the TGI RAILs advanced compute and data resource, which is supported by the National Science Foundation (award OAC-2232860) and the Taylor Geospatial Institute. This work is also supported by the Ann W. and Spencer T. Olin-Chancellor’s Fellowship at Washington University in St. Louis and by the AI-ACCESS National Research Traineeship, funded by the National Science Foundation (award DGE-2244165).

\bibliography{iclr2027_conference}

\begin{thebibliography}{86}
\providecommand{\natexlab}[1]{#1}
\providecommand{\url}[1]{\texttt{#1}}
\expandafter\ifx\csname urlstyle\endcsname\relax
  \providecommand{\doi}[1]{doi: #1}\else
  \providecommand{\doi}{doi: \begingroup \urlstyle{rm}\Url}\fi

\bibitem[Ansuini et~al.(2019)Ansuini, Laio, Macke, and Zoccolan]{ansuini2019intrinsic}
Alessio Ansuini, Alessandro Laio, Jakob~H Macke, and Davide Zoccolan.
\newblock Intrinsic dimension of data representations in deep neural networks.
\newblock \emph{Advances in Neural Information Processing Systems}, 32, 2019.

\bibitem[Basler(2016)]{basler2016evaluation}
David Basler.
\newblock Evaluating phenological models for the prediction of leaf-out dates in six temperate tree species across central europe.
\newblock \emph{Agricultural and Forest Meteorology}, 217:\penalty0 10--21, 2016.
\newblock \doi{10.1016/j.agrformet.2015.11.007}.

\bibitem[Benson et~al.(2023)Benson, Robin, Requena-Mesa, Alonso, Carvalhais, Cort{\'e}s, Gao, Linscheid, Weynants, and Reichstein]{benson2023earthnet}
Vitus Benson, Claire Robin, Christian Requena-Mesa, Lazaro Alonso, Nuno Carvalhais, Jos{\'e} Cort{\'e}s, Zhihan Gao, Nora Linscheid, M{\'e}lanie Weynants, and Markus Reichstein.
\newblock Multi-modal learning for geospatial vegetation forecasting.
\newblock \emph{arXiv preprint arXiv:2303.16198}, 2023.

\bibitem[Bevan et~al.(2026)Bevan, Pantazis, Pringle, Braga~Ferreira, Ingram, Madsen, Thomas, Thanet, Silwal, Rayamajhi, Brostow, Mac~Aodha, and Jones]{bevan2026camera}
Peggy~A. Bevan, Omiros Pantazis, Holly A.~I. Pringle, Guilherme Braga~Ferreira, Daniel~J. Ingram, Emily~K. Madsen, Liam Thomas, Dol~Raj Thanet, Thakur Silwal, Santosh Rayamajhi, Gabriel~J. Brostow, Oisin Mac~Aodha, and Kate~E. Jones.
\newblock Deep learning-based ecological analysis of camera trap images is impacted by training data quality and quantity.
\newblock \emph{Remote Sensing in Ecology and Conservation}, 12\penalty0 (3):\penalty0 494--508, 2026.
\newblock \doi{10.1002/rse2.70052}.

\bibitem[Brown et~al.(2025)Brown, Kazmierski, Pasquarella, Rucklidge, Samsikova, Zhang, Shelhamer, Lahera, Wiles, Ilyushchenko, Gorelick, Zhang, Alj, Schechter, Askay, Guinan, Moore, Boukouvalas, and Kohli]{brown2025alphaearth}
Christopher~F Brown, Michal~R Kazmierski, Valerie~J Pasquarella, William~J Rucklidge, Masha Samsikova, Chenhui Zhang, Evan Shelhamer, Estefania Lahera, Olivia Wiles, Simon Ilyushchenko, Noel Gorelick, Lihui~Lydia Zhang, Sophia Alj, Emily Schechter, Sean Askay, Oliver Guinan, Rebecca Moore, Alexis Boukouvalas, and Pushmeet Kohli.
\newblock {AlphaEarth} foundations: An embedding field model for accurate and efficient global mapping from sparse label data.
\newblock \emph{arXiv preprint arXiv:2507.22291}, 2025.

\bibitem[Brun et~al.(2024)Brun, Karger, Zurell, Descombes, de~Witte, de~Lutio, Wegner, and Zimmermann]{brun2024multispecies}
Philipp Brun, Dirk~N Karger, Damaris Zurell, Patrice Descombes, Lucienne~C de~Witte, Riccardo de~Lutio, Jan~Dirk Wegner, and Niklaus~E Zimmermann.
\newblock Multispecies deep learning using citizen science data produces more informative plant community models.
\newblock \emph{Nature Communications}, 15\penalty0 (1):\penalty0 4421, 2024.

\bibitem[Chapman et~al.(2015)Chapman, Bell, Helfer, and Roy]{chapman2015unbiased}
Daniel~S Chapman, Sandra Bell, Stephan Helfer, and David~B Roy.
\newblock Unbiased inference of plant flowering phenology from biological recording data.
\newblock \emph{Biological Journal of the Linnean Society}, 115\penalty0 (3):\penalty0 543--554, 2015.

\bibitem[Cheng et~al.(2020)Cheng, Hao, Dai, Liu, Gan, and Carin]{cheng2020club}
Pengyu Cheng, Weituo Hao, Shuyang Dai, Jiachang Liu, Zhe Gan, and Lawrence Carin.
\newblock Club: A contrastive log-ratio upper bound of mutual information.
\newblock In \emph{International conference on machine learning}, pp.\  1779--1788. PMLR, 2020.

\bibitem[Cleland et~al.(2007)Cleland, Chuine, Menzel, Mooney, and Schwartz]{cleland2007phenology}
Elsa~E Cleland, Isabelle Chuine, Annette Menzel, Harold~A Mooney, and Mark~D Schwartz.
\newblock Shifting plant phenology in response to global change.
\newblock \emph{Trends in Ecology \& Evolution}, 22\penalty0 (7):\penalty0 357--365, 2007.

\bibitem[Cole et~al.(2023)Cole, Van~Horn, Lange, Shepard, Leary, Perona, Loarie, and Mac~Aodha]{cole2023sinr}
Elijah Cole, Grant Van~Horn, Christian Lange, Alexander Shepard, Patrick Leary, Pietro Perona, Scott Loarie, and Oisin Mac~Aodha.
\newblock Spatial implicit neural representations for global-scale species mapping.
\newblock In \emph{International Conference on Machine Learning (ICML)}, pp.\  6320--6342, 2023.

\bibitem[Daly et~al.(2008)Daly, Halbleib, Smith, Gibson, Doggett, Taylor, Curtis, and Pasteris]{daly2008prism}
Christopher Daly, Michael Halbleib, Joseph~I Smith, Wayne~P Gibson, Matthew~K Doggett, George~H Taylor, Jan Curtis, and Phillip~P Pasteris.
\newblock Physiographically sensitive mapping of climatological temperature and precipitation across the conterminous {United States}.
\newblock \emph{International Journal of Climatology}, 28\penalty0 (15):\penalty0 2031--2064, 2008.

\bibitem[Daroya et~al.(2025)Daroya, Cole, Mac~Aodha, Van~Horn, and Maji]{Daroya_2025_ICCV}
Rangel Daroya, Elijah Cole, Oisin Mac~Aodha, Grant Van~Horn, and Subhransu Maji.
\newblock Wildsat: Learning satellite image representations from wildlife observations.
\newblock In \emph{Proceedings of the IEEE/CVF International Conference on Computer Vision (ICCV)}, pp.\  6143--6154, October 2025.

\bibitem[de~Lutio et~al.(2022)de~Lutio, Park, Watson, D'Aronco, Wegner, Wieringa, Tulig, Pyle, Gallaher, Brown, et~al.]{de2022herbarium}
Riccardo de~Lutio, John~Y Park, Kimberly~A Watson, Stefano D'Aronco, Jan~D Wegner, Jan~J Wieringa, Melissa Tulig, Richard~L Pyle, Timothy~J Gallaher, Gillian Brown, et~al.
\newblock The herbarium 2021 half--earth challenge dataset and machine learning competition.
\newblock \emph{Frontiers in Plant Science}, 12:\penalty0 787127, 2022.

\bibitem[Denny et~al.(2014)Denny, Gerst, Miller-Rushing, Tierney, Crimmins, Enquist, Guertin, Rosemartin, Schwartz, Thomas, et~al.]{denny2014standardized}
Ellen~G Denny, Katharine~L Gerst, Abraham~J Miller-Rushing, Geraldine~L Tierney, Theresa~M Crimmins, Carolyn~AF Enquist, Patricia Guertin, Alyssa~H Rosemartin, Mark~D Schwartz, Kathryn~A Thomas, et~al.
\newblock Standardized phenology monitoring methods to track plant and animal activity for science and resource management applications.
\newblock \emph{International journal of Biometeorology}, 58\penalty0 (4):\penalty0 591--601, 2014.

\bibitem[Des~Roches et~al.(2021)Des~Roches, Pendleton, Shapiro, and Palkovacs]{des2021conserving}
Simone Des~Roches, Linwood~H Pendleton, Beth Shapiro, and Eric~P Palkovacs.
\newblock Conserving intraspecific variation for nature’s contributions to people.
\newblock \emph{Nature ecology \& evolution}, 5\penalty0 (5):\penalty0 574--582, 2021.

\bibitem[Dhakal et~al.(2025)Dhakal, Sastry, Khanal, Ahmad, Xing, and Jacobs]{dhakal2024range}
Aayush Dhakal, Srikumar Sastry, Subash Khanal, Adeel Ahmad, Eric Xing, and Nathan Jacobs.
\newblock Range: Retrieval augmented neural fields for multi-resolution geo-embeddings.
\newblock In \emph{Proceedings of the IEEE/CVF Conference on Computer Vision and Pattern Recognition}, pp.\  24680--24689, 2025.

\bibitem[Dinnage et~al.(2025)Dinnage, Grady, Neal, Deck, Denny, Walls, Seltzer, Guralnick, and Li]{dinnage2025phenovision}
Russell Dinnage, Erin Grady, Nevyn Neal, Jonn Deck, Ellen Denny, Ramona Walls, Carrie Seltzer, Robert Guralnick, and Daijiang Li.
\newblock Phenovision: A framework for automating and delivering research-ready plant phenology data from field images.
\newblock \emph{Methods in Ecology and Evolution}, 16\penalty0 (8):\penalty0 1763--1780, 2025.

\bibitem[Dollinger et~al.(2024)Dollinger, Brun, Sainte Fare~Garnot, and Wegner]{dollinger2024sat}
Johannes Dollinger, Philipp Brun, Vivien Sainte Fare~Garnot, and Jan~Dirk Wegner.
\newblock Sat-sinr: High-resolution species distribution models through satellite imagery.
\newblock \emph{ISPRS Annals of the Photogrammetry, Remote Sensing and Spatial Information Sciences}, 10:\penalty0 41--48, 2024.

\bibitem[Edwards \& Richardson(2004)Edwards and Richardson]{edwards2004trophic}
Martin Edwards and Anthony~J Richardson.
\newblock Impact of climate change on marine pelagic phenology and trophic mismatch.
\newblock \emph{Nature}, 430\penalty0 (7002):\penalty0 881--884, 2004.

\bibitem[Facco et~al.(2017)Facco, d’Errico, Rodriguez, and Laio]{facco2017estimating}
Elena Facco, Maria d’Errico, Alex Rodriguez, and Alessandro Laio.
\newblock Estimating the intrinsic dimension of datasets by a minimal neighborhood information.
\newblock \emph{Scientific reports}, 7\penalty0 (1):\penalty0 12140, 2017.

\bibitem[Feldman et~al.(2018)Feldman, {\v{Z}}emait{\.e}, and Miller-Rushing]{feldman2018training}
Richard~E. Feldman, Irma {\v{Z}}emait{\.e}, and Abraham~J. Miller-Rushing.
\newblock How training citizen scientists affects the accuracy and precision of phenological data.
\newblock \emph{International Journal of Biometeorology}, 62\penalty0 (8):\penalty0 1421--1435, 2018.
\newblock \doi{10.1007/s00484-018-1540-4}.

\bibitem[Finn et~al.(2007)Finn, Straszewski, and Peterson]{finn2007woody}
G.~A. Finn, A.~E. Straszewski, and V.~Peterson.
\newblock A general growth stage key for describing trees and woody plants.
\newblock \emph{Annals of Applied Biology}, 151\penalty0 (1):\penalty0 127--131, 2007.
\newblock \doi{10.1111/j.1744-7348.2007.00159.x}.

\bibitem[Forrest \& Miller-Rushing(2010)Forrest and Miller-Rushing]{forrest2010phenology}
Jessica Forrest and Abraham~J. Miller-Rushing.
\newblock Toward a synthetic understanding of the role of phenology in ecology and evolution.
\newblock \emph{Philosophical Transactions of the Royal Society B}, 365\penalty0 (1555):\penalty0 3101--3112, 2010.

\bibitem[Fuccillo et~al.(2015)Fuccillo, Crimmins, de~Rivera, and Elder]{fuccillo2015accuracy}
Kerissa~K. Fuccillo, Theresa~M. Crimmins, Catherine~E. de~Rivera, and Timothy~S. Elder.
\newblock Assessing accuracy in citizen science-based plant phenology monitoring.
\newblock \emph{International Journal of Biometeorology}, 59\penalty0 (7):\penalty0 917--926, 2015.
\newblock \doi{10.1007/s00484-014-0892-7}.

\bibitem[Garcin et~al.(2021)Garcin, Bonnet, Affouard, Lombardo, Chouet, Servajean, Lorieul, Salmon, et~al.]{garcin2021pl}
Camille Garcin, Pierre Bonnet, Antoine Affouard, Jean-Christophe Lombardo, Mathias Chouet, Maximilien Servajean, Titouan Lorieul, Joseph Salmon, et~al.
\newblock Pl@ ntnet-300k: a plant image dataset with high label ambiguity and a long-tailed distribution.
\newblock In \emph{Thirty-fifth Conference on Neural Information Processing Systems Datasets and Benchmarks Track (Round 2)}, 2021.

\bibitem[Go{\"e}au et~al.(2025)Go{\"e}au, Bonnet, and Joly]{goeau2025overview}
Herv{\'e} Go{\"e}au, Pierre Bonnet, and Alexis Joly.
\newblock Overview of plantclef 2022: Image-based plant identification at global scale.
\newblock \emph{arXiv preprint arXiv:2509.17632}, 2025.

\bibitem[Gong et~al.(2024)Gong, Wang, Huo, Haurum, Lowe, Taylor, and Chang]{gong2024clibd}
ZeMing Gong, Austin~T Wang, Xiaoliang Huo, Joakim~Bruslund Haurum, Scott~C Lowe, Graham~W Taylor, and Angel~X Chang.
\newblock Clibd: Bridging vision and genomics for biodiversity monitoring at scale.
\newblock \emph{arXiv preprint arXiv:2405.17537}, 2024.

\bibitem[Gong et~al.(2025)Gong, Tang, Huo, Pellegrino, Wang, Taylor, Chang, Lowe, and Haurum]{gong2025hyperbolic}
ZeMing Gong, Chuanqi Tang, Xiaoliang Huo, Nicholas Pellegrino, Austin~T Wang, Graham~W Taylor, Angel~X Chang, Scott~C Lowe, and Joakim~Bruslund Haurum.
\newblock Hyperbolic multimodal representation learning for biological taxonomies.
\newblock \emph{arXiv preprint arXiv:2508.16744}, 2025.

\bibitem[Gu et~al.(2025{\natexlab{a}})Gu, Stevens, Campolongo, Thompson, Zhang, Wu, Kopanev, Mai, White, Balhoff, et~al.]{gu2025bioclip2}
Jianyang Gu, Sam Stevens, Elizabeth Campolongo, Matthew Thompson, Net Zhang, Jiaman Wu, Andrei Kopanev, Zheda Mai, Alexander White, James Balhoff, et~al.
\newblock Bioclip 2: Emergent properties from scaling hierarchical contrastive learning.
\newblock \emph{Advances in Neural Information Processing Systems}, 2025{\natexlab{a}}.

\bibitem[Gu et~al.(2025{\natexlab{b}})Gu, Stevens, Campolongo, Thompson, Zhang, Wu, Kopanev, Mai, White, Balhoff, Dahdul, Rubenstein, Lapp, Berger-Wolf, Chao, and Su]{treeoflife200m_dataset}
Jianyang Gu, Samuel Stevens, Elizabeth~G. Campolongo, Matthew~J. Thompson, Net Zhang, Jiaman Wu, Andrei Kopanev, Zheda Mai, Alexander~E. White, James Balhoff, Wasila~M. Dahdul, Daniel Rubenstein, Hilmar Lapp, Tanya Berger-Wolf, Wei-Lun Chao, and Yu~Su.
\newblock {TreeOfLife-200M}.
\newblock \url{https://huggingface.co/datasets/imageomics/TreeOfLife-200M}, 2025{\natexlab{b}}.

\bibitem[Hamilton et~al.(2024)Hamilton, Lange, Cole, Shepard, Heinrich, Mac~Aodha, Van~Horn, and Maji]{hamilton2024combining}
Max Hamilton, Christian Lange, Elijah Cole, Alexander Shepard, Samuel Heinrich, Oisin Mac~Aodha, Grant Van~Horn, and Subhransu Maji.
\newblock Combining observational data and language for species range estimation.
\newblock \emph{Advances in Neural Information Processing Systems}, 37:\penalty0 17719--17742, 2024.

\bibitem[Hu et~al.(2021)Hu, Shen, Wallis, Allen-Zhu, Li, Wang, Wang, and Chen]{hu2022lora}
Edward~J Hu, Yelong Shen, Phillip Wallis, Zeyuan Allen-Zhu, Yuanzhi Li, Shean Wang, Lu~Wang, and Weizhu Chen.
\newblock Lora: Low-rank adaptation of large language models.
\newblock \emph{arXiv preprint arXiv:2106.09685}, 2021.

\bibitem[Hufkens et~al.(2018)Hufkens, Basler, Milliman, Melaas, and Richardson]{hufkens2018phenor}
Koen Hufkens, David Basler, Tom Milliman, Eli~K Melaas, and Andrew~D Richardson.
\newblock An integrated phenology modelling framework in r.
\newblock \emph{Methods in Ecology and Evolution}, 9\penalty0 (5):\penalty0 1276--1285, 2018.

\bibitem[Huynh et~al.(2024)Huynh, Gillespie, Lopez-Saucedo, Tang, Sikand, and Exp{\'o}sito-Alonso]{huynh2024contrastive}
Andy~V Huynh, Lauren~E Gillespie, Jael Lopez-Saucedo, Claire Tang, Rohan Sikand, and Mois{\'e}s Exp{\'o}sito-Alonso.
\newblock Contrastive ground-level image and remote sensing pre-training improves representation learning for natural world imagery.
\newblock In \emph{European Conference on Computer Vision}, pp.\  173--190. Springer, 2024.

\bibitem[{iNaturalist community}(2026)]{inaturalistdata}
{iNaturalist community}.
\newblock Observations of plants from the contiguous united states, observed between 2013 and 2025.
\newblock Exported from \url{https://www.inaturalist.org} on March 16, 2026, 2026.

\bibitem[Iwanycki~Ahlstrand et~al.(2022)Iwanycki~Ahlstrand, Primack, and T{\o}ttrup]{iwanycki2022comparison}
Natalie Iwanycki~Ahlstrand, Richard~B Primack, and Anders~P T{\o}ttrup.
\newblock A comparison of herbarium and citizen science phenology datasets for detecting response of flowering time to climate change in denmark.
\newblock \emph{International Journal of Biometeorology}, 66\penalty0 (5):\penalty0 849--862, 2022.

\bibitem[Khanal et~al.(2024)Khanal, Xing, Sastry, Dhakal, Xiong, Ahmad, and Jacobs]{khanal2024psm}
Subash Khanal, Eric Xing, Srikumar Sastry, Aayush Dhakal, Zhexiao Xiong, Adeel Ahmad, and Nathan Jacobs.
\newblock {PSM}: Learning probabilistic embeddings for multi-scale zero-shot soundscape mapping.
\newblock In \emph{ACM Multimedia}, October 2024.
\newblock \doi{10.1145/3664647.3681620}.

\bibitem[Khosla et~al.(2020)Khosla, Teterwak, Wang, Sarna, Tian, Isola, Maschinot, Liu, and Krishnan]{khosla2020supcon}
Prannay Khosla, Piotr Teterwak, Chen Wang, Aaron Sarna, Yonglong Tian, Phillip Isola, Aaron Maschinot, Ce~Liu, and Dilip Krishnan.
\newblock Supervised contrastive learning.
\newblock In \emph{Advances in Neural Information Processing Systems}, volume~33, 2020.

\bibitem[Klemmer et~al.(2025)Klemmer, Rolf, Robinson, Mackey, and Ru{\ss}wurm]{klemmer2023satclip}
Konstantin Klemmer, Esther Rolf, Caleb Robinson, Lester Mackey, and Marc Ru{\ss}wurm.
\newblock {SatCLIP}: Global, general-purpose location embeddings with satellite imagery.
\newblock In \emph{Proceedings of the AAAI Conference on Artificial Intelligence}, 2025.

\bibitem[K{\"o}rschens et~al.(2025)K{\"o}rschens, Bucher, Bodesheim, Denzler, and R{\"o}mermann]{korschens2025plantcapnet}
Matthias K{\"o}rschens, Solveig~Franziska Bucher, Paul Bodesheim, Joachim Denzler, and Christine R{\"o}mermann.
\newblock Plantcapnet: A deep learning system for image-based plant cover and phenology analysis.
\newblock \emph{Ecological Informatics}, pp.\  103413, 2025.

\bibitem[Lange et~al.(2025)Lange, Hamilton, Cole, Shepard, Heinrich, Zhu, Maji, Van~Horn, and Mac~Aodha]{lange2025feedforward}
Christian Lange, Max Hamilton, Elijah Cole, Alexander Shepard, Samuel Heinrich, Angela Zhu, Subhransu Maji, Grant Van~Horn, and Oisin Mac~Aodha.
\newblock Feedforward few-shot species range estimation.
\newblock \emph{arXiv preprint arXiv:2502.14977}, 2025.

\bibitem[Lee et~al.(2026)Lee, Shim, Choi, and Kim]{lee2026conord}
Chaewon Lee, Beomjun Shim, Kwang~Pyo Choi, and Chang-Su Kim.
\newblock Contrastive order learning: A general framework for ordinal regression.
\newblock In \emph{Proceedings of the 43rd International Conference on Machine Learning}, volume 306 of \emph{Proceedings of Machine Learning Research}, pp.\  65001--65031. PMLR, 2026.
\newblock URL \url{https://proceedings.mlr.press/v306/lee26bd.html}.

\bibitem[Liang et~al.(2023)Liang, Deng, Ma, Zou, Morency, and Salakhutdinov]{liang2023factorized}
Paul~Pu Liang, Zihao Deng, Martin~Q Ma, James~Y Zou, Louis-Philippe Morency, and Ruslan Salakhutdinov.
\newblock Factorized contrastive learning: Going beyond multi-view redundancy.
\newblock \emph{Advances in Neural Information Processing Systems}, 36:\penalty0 32971--32998, 2023.

\bibitem[Liu et~al.(2024{\natexlab{a}})Liu, Chen, Guan, Zhou, Zhu, Ye, Fu, and Zhou]{remoteclip}
Fan Liu, Delong Chen, Zhangqingyun Guan, Xiaocong Zhou, Jiale Zhu, Qiaolin Ye, Liyong Fu, and Jun Zhou.
\newblock Remoteclip: {A} vision language foundation model for remote sensing.
\newblock \emph{{IEEE} Transactions on Geoscience and Remote Sensing}, 62:\penalty0 1--16, 2024{\natexlab{a}}.
\newblock \doi{10.1109/TGRS.2024.3390838}.
\newblock URL \url{https://doi.org/10.1109/TGRS.2024.3390838}.

\bibitem[Liu et~al.(2024{\natexlab{b}})Liu, Migliavacca, Reimers, Kraft, Reichstein, Richardson, Wingate, Delpierre, Yang, and Winkler]{liu2024deepphenomem}
Guohua Liu, Mirco Migliavacca, Christian Reimers, Basil Kraft, Markus Reichstein, Andrew~D. Richardson, Lisa Wingate, Nicolas Delpierre, Hui Yang, and Alexander~J. Winkler.
\newblock Deepphenomem v1.0: Deep learning modelling of canopy greenness dynamics accounting for multi-variate meteorological memory effects on vegetation phenology.
\newblock \emph{Geoscientific Model Development}, 17:\penalty0 6683--6701, 2024{\natexlab{b}}.
\newblock \doi{10.5194/gmd-17-6683-2024}.

\bibitem[Locatello et~al.(2019)Locatello, Bauer, Lucic, Raetsch, Gelly, Sch{\"o}lkopf, and Bachem]{locatello2019challenging}
Francesco Locatello, Stefan Bauer, Mario Lucic, Gunnar Raetsch, Sylvain Gelly, Bernhard Sch{\"o}lkopf, and Olivier Bachem.
\newblock Challenging common assumptions in the unsupervised learning of disentangled representations.
\newblock In \emph{international conference on machine learning}, pp.\  4114--4124. PMLR, 2019.

\bibitem[Mac~Aodha et~al.(2019)Mac~Aodha, Cole, and Perona]{mac2019presence}
Oisin Mac~Aodha, Elijah Cole, and Pietro Perona.
\newblock Presence-only geographical priors for fine-grained image classification.
\newblock In \emph{Proceedings of the IEEE/CVF international conference on computer vision}, pp.\  9596--9606, 2019.

\bibitem[Mai et~al.(2020)Mai, Janowicz, Yan, Zhu, Cai, and Lao]{mai2020grid}
Gengchen Mai, Krzysztof Janowicz, Bo~Yan, Rui Zhu, Ling Cai, and Ni~Lao.
\newblock Multi-scale representation learning for spatial feature distributions using grid cells.
\newblock In \emph{International Conference on Learning Representations (ICLR)}, 2020.

\bibitem[Mai et~al.(2023)Mai, Lao, He, Song, and Ermon]{mai2023csp}
Gengchen Mai, Ni~Lao, Yutong He, Jiaming Song, and Stefano Ermon.
\newblock {CSP}: Self-supervised contrastive spatial pre-training for geospatial-visual representations.
\newblock In \emph{International Conference on Machine Learning (ICML)}, 2023.

\bibitem[Meier(2018)]{meier2018bbch}
Uwe Meier.
\newblock \emph{Growth Stages of Mono- and Dicotyledonous Plants: {BBCH} Monograph}.
\newblock Julius K{\"u}hn-Institut (JKI), Quedlinburg, Germany, 2 edition, 2018.
\newblock \doi{10.5073/20180906-074619}.

\bibitem[Oord et~al.(2018)Oord, Li, and Vinyals]{oord2018representation}
Aaron van~den Oord, Yazhe Li, and Oriol Vinyals.
\newblock Representation learning with contrastive predictive coding.
\newblock \emph{arXiv preprint arXiv:1807.03748}, 2018.

\bibitem[Parmesan \& Yohe(2003)Parmesan and Yohe]{parmesan2003biological}
Camille Parmesan and Gary Yohe.
\newblock A globally coherent fingerprint of climate change impacts across natural systems.
\newblock \emph{Nature}, 421\penalty0 (6918):\penalty0 37--42, 2003.

\bibitem[Peebles \& Xie(2023)Peebles and Xie]{peebles2023scalable}
William Peebles and Saining Xie.
\newblock Scalable diffusion models with transformers.
\newblock In \emph{Proceedings of the IEEE/CVF International Conference on Computer Vision}, pp.\  4199--4209, 2023.

\bibitem[Picek et~al.(2024{\natexlab{a}})Picek, Botella, Servajean, Leblanc, Palard, Larcher, Deneu, Marcos, Bonnet, and Joly]{picek2024geoplant}
Lukas Picek, Christophe Botella, Maximilien Servajean, C{\'e}sar Leblanc, R{\'e}mi Palard, Th{\'e}o Larcher, Benjamin Deneu, Diego Marcos, Pierre Bonnet, and Alexis Joly.
\newblock {GeoPlant}: Spatial plant species prediction dataset.
\newblock In \emph{Advances in Neural Information Processing Systems (NeurIPS) Datasets and Benchmarks Track}, 2024{\natexlab{a}}.

\bibitem[Picek et~al.(2024{\natexlab{b}})Picek, Botella, Servajean, Leblanc, Palard, Larcher, Deneu, Marcos, Estopinan, Bonnet, and Joly]{picek2024geolifeclef}
Lukas Picek, Christophe Botella, Maximilien Servajean, C{\'e}sar Leblanc, R{\'e}mi Palard, Th{\'e}o Larcher, Benjamin Deneu, Diego Marcos, Joaquim Estopinan, Pierre Bonnet, and Alexis Joly.
\newblock Overview of {GeoLifeCLEF} 2024: Species composition prediction with high spatial resolution at continental scale using remote sensing.
\newblock In \emph{Working Notes of the Conference and Labs of the Evaluation Forum (CLEF 2024)}, volume 3740 of \emph{CEUR Workshop Proceedings}, pp.\  1966--1977, 2024{\natexlab{b}}.

\bibitem[Radford et~al.(2021)Radford, Kim, Hallacy, Ramesh, Goh, Agarwal, Sastry, Askell, Mishkin, Clark, et~al.]{radford2021learning}
Alec Radford, Jong~Wook Kim, Chris Hallacy, Aditya Ramesh, Gabriel Goh, Sandhini Agarwal, Girish Sastry, Amanda Askell, Pamela Mishkin, Jack Clark, et~al.
\newblock Learning transferable visual models from natural language supervision.
\newblock In \emph{International conference on machine learning}, pp.\  8748--8763. PmLR, 2021.

\bibitem[Rao et~al.(2025)Rao, Ru{\ss}wurm, Klemmer, and Rolf]{rao2025measuring}
Arjun Rao, Marc Ru{\ss}wurm, Konstantin Klemmer, and Esther Rolf.
\newblock Measuring the intrinsic dimension of earth representations.
\newblock \emph{arXiv preprint arXiv:2511.02101}, 2025.

\bibitem[Reeb et~al.(2022)Reeb, Aziz, Lapp, Kitzes, Heberling, and Kuebbing]{reeb2022}
Rachel~A. Reeb, Naeem Aziz, Samuel~M. Lapp, Justin Kitzes, J.~Mason Heberling, and Sara~E. Kuebbing.
\newblock Using convolutional neural networks to efficiently extract immense phenological data from community science images.
\newblock \emph{Frontiers in Plant Science}, 12:\penalty0 787407, 2022.
\newblock \doi{10.3389/fpls.2021.787407}.

\bibitem[Richardson et~al.(2013)Richardson, Keenan, Migliavacca, Ryu, Sonnentag, and Toomey]{richardson2013phenology}
Andrew~D Richardson, Trevor~F Keenan, Mirco Migliavacca, Youngryel Ryu, Oliver Sonnentag, and Michael Toomey.
\newblock Climate change, phenology, and phenological control of vegetation feedbacks to the climate system.
\newblock \emph{Agricultural and Forest Meteorology}, 169:\penalty0 156--173, 2013.

\bibitem[Rosemartin et~al.(2018)Rosemartin, Denny, Gerst, Marsh, Posthumus, Crimmins, and Weltzin]{rosemartin2018usanpn}
Alyssa~H. Rosemartin, Ellen~G. Denny, Katharine~L. Gerst, R.~Lee Marsh, Erin~E. Posthumus, Theresa~M. Crimmins, and Jake~F. Weltzin.
\newblock {USA} national phenology network observational data documentation.
\newblock Open-File Report 2018-1060, U.S. Geological Survey, 2018.

\bibitem[Sainte Fare~Garnot et~al.(2025)Sainte Fare~Garnot, Spafford, Lever, Sigg, Pietragalla, Vitasse, Gessler, and Wegner]{garnot2025phenoformer}
Vivien Sainte Fare~Garnot, Lynsay Spafford, Jelle Lever, Christian Sigg, Barbara Pietragalla, Yann Vitasse, Arthur Gessler, and Jan~Dirk Wegner.
\newblock Deep learning meets tree phenology modelling: {PhenoFormer} versus process-based models.
\newblock \emph{Methods in Ecology and Evolution}, 2025.

\bibitem[Sastry et~al.(2023)Sastry, Xing, Dhakal, Khanal, Ahmad, and Jacobs]{sastry2024ldsdm}
Srikumar Sastry, Xin Xing, Aayush Dhakal, Subash Khanal, Adeel Ahmad, and Nathan Jacobs.
\newblock {LD-SDM}: Language-driven hierarchical species distribution modeling.
\newblock \emph{arXiv preprint arXiv:2312.08334}, 2023.

\bibitem[Sastry et~al.(2024)Sastry, Khanal, Dhakal, Huang, and Jacobs]{sastry2024birdsat}
Srikumar Sastry, Subash Khanal, Aayush Dhakal, Di~Huang, and Nathan Jacobs.
\newblock Birdsat: Cross-view contrastive masked autoencoders for bird species classification and mapping.
\newblock In \emph{Proceedings of the IEEE/CVF winter conference on applications of computer vision}, pp.\  7136--7145, 2024.

\bibitem[Sastry et~al.(2025{\natexlab{a}})Sastry, Dhakal, Xing, Khanal, and Jacobs]{sastry2025global}
Srikumar Sastry, Aayush Dhakal, Eric Xing, Subash Khanal, and Nathan Jacobs.
\newblock Global and local entailment learning for natural world imagery.
\newblock In \emph{Proceedings of the IEEE/CVF International Conference on Computer Vision}, pp.\  15770--15780, 2025{\natexlab{a}}.

\bibitem[Sastry et~al.(2025{\natexlab{b}})Sastry, Khanal, Dhakal, Ahmad, and Jacobs]{sastry2024taxabind}
Srikumar Sastry, Subash Khanal, Aayush Dhakal, Adeel Ahmad, and Nathan Jacobs.
\newblock Taxabind: A unified embedding space for ecological applications.
\newblock In \emph{2025 IEEE/CVF Winter Conference on Applications of Computer Vision (WACV)}, pp.\  1765--1774. IEEE, 2025{\natexlab{b}}.

\bibitem[Sastry et~al.(2026)Sastry, Khanal, Dhakal, Lin, Cher, Jarosz, and Jacobs]{sastry2025prom3e}
Srikumar Sastry, Subash Khanal, Aayush Dhakal, Jiayu Lin, Dan Cher, Phoenix Jarosz, and Nathan Jacobs.
\newblock Prom3e: Probabilistic masked multimodal embedding model for ecology.
\newblock In \emph{Proceedings of the IEEE/CVF Conference on Computer Vision and Pattern Recognition}, pp.\  20564--20574, 2026.

\bibitem[Schwartz et~al.(2012)Schwartz, Betancourt, and Weltzin]{schwartz2012usanpn}
Mark~D Schwartz, Julio~L Betancourt, and Jake~F Weltzin.
\newblock From {Caprio's} lilacs to the {USA} national phenology network.
\newblock \emph{Frontiers in Ecology and the Environment}, 10\penalty0 (6):\penalty0 324--327, 2012.

\bibitem[Seager et~al.(2018)Seager, Lis, Feldman, Ting, Williams, Nakamura, Liu, and Henderson]{seager2018meridian}
Richard Seager, Nathan Lis, Jamie Feldman, Mingfang Ting, A.~Park Williams, Jennifer Nakamura, Haibo Liu, and Naomi Henderson.
\newblock Whither the 100th meridian? the once and future physical and human geography of america's arid--humid divide. {P}art {I}: The story so far.
\newblock \emph{Earth Interactions}, 22\penalty0 (5):\penalty0 1--22, 2018.

\bibitem[Sharma et~al.(2026)Sharma, Trost, Lusk, Dollinger, Schrader, Rossi, Lopatin, Lalibert{\'e}, Haberstroh, Eichel, et~al.]{sharma2026planttraitnet}
Ayushi Sharma, Johanna Trost, Daniel Lusk, Johannes Dollinger, Julian Schrader, Christian Rossi, Javier Lopatin, Etienne Lalibert{\'e}, Simon Haberstroh, Jana Eichel, et~al.
\newblock Planttraitnet: An uncertainty-aware multimodal framework for global-scale plant trait inference from citizen science data.
\newblock In \emph{Proceedings of the AAAI Conference on Artificial Intelligence}, volume~40, pp.\  39239--39248, 2026.

\bibitem[Shatwell et~al.(2025)Shatwell, Dave, Swetha, and Shah]{shatwell2025gtloc}
David~G Shatwell, Ishan~Rajendrakumar Dave, Sirnam Swetha, and Mubarak Shah.
\newblock {GT-Loc}: Unifying when and where in images through a joint embedding space.
\newblock In \emph{Proceedings of the IEEE/CVF International Conference on Computer Vision (ICCV)}, 2025.

\bibitem[Sim{\'e}oni et~al.(2025)Sim{\'e}oni, Vo, Seitzer, Baldassarre, Oquab, Jose, Khalidov, Szafraniec, Yi, Ramamonjisoa, Massa, Haziza, Wehrstedt, Wang, Darcet, Moutakanni, Sentana, Roberts, Vedaldi, Tolan, Brandt, Couprie, Mairal, J{\'e}gou, Labatut, and Bojanowski]{simeoni2025dinov3}
Oriane Sim{\'e}oni, Huy~V. Vo, Maximilian Seitzer, Federico Baldassarre, Maxime Oquab, Cijo Jose, Vasil Khalidov, Marc Szafraniec, Seungeun Yi, Micha{\"e}l Ramamonjisoa, Francisco Massa, Daniel Haziza, Luca Wehrstedt, Jianyuan Wang, Timoth{\'e}e Darcet, Th{\'e}o Moutakanni, Leonel Sentana, Claire Roberts, Andrea Vedaldi, Jamie Tolan, John Brandt, Camille Couprie, Julien Mairal, Herv{\'e} J{\'e}gou, Patrick Labatut, and Piotr Bojanowski.
\newblock {DINOv3}.
\newblock \emph{arXiv preprint arXiv:2508.10104}, 2025.

\bibitem[Stevens et~al.(2024)Stevens, Wu, Thompson, Campolongo, Song, Carlyn, Dong, Dahdul, Stewart, Berger-Wolf, et~al.]{stevens2024bioclip}
Samuel Stevens, Jiaman Wu, Matthew~J Thompson, Elizabeth~G Campolongo, Chan~Hee Song, David~Edward Carlyn, Li~Dong, Wasila~M Dahdul, Charles Stewart, Tanya Berger-Wolf, et~al.
\newblock Bioclip: A vision foundation model for the tree of life.
\newblock In \emph{2024 IEEE/CVF Conference on Computer Vision and Pattern Recognition (CVPR)}, pp.\  19412--19424. IEEE, 2024.

\bibitem[Stucky et~al.(2018)Stucky, Guralnick, Deck, Denny, Bolmgren, and Walls]{stucky2018ppo}
Brian~J. Stucky, Rob Guralnick, John Deck, Ellen~G. Denny, Kjell Bolmgren, and Ramona Walls.
\newblock The plant phenology ontology: A new informatics resource for large-scale integration of plant phenology data.
\newblock \emph{Frontiers in Plant Science}, 9:\penalty0 517, 2018.
\newblock \doi{10.3389/fpls.2018.00517}.

\bibitem[Switzer et~al.(2026)Switzer, Chamberlain, Marsh, Wong, and Scott]{switzer2026rnpn}
Jeff Switzer, Scott Chamberlain, Lee Marsh, Kevin Wong, and Eric~R. Scott.
\newblock rnpn: Interface to the {USA} national 'phenology' network '{API}', 2026.
\newblock URL \url{http://usa-npn.github.io/rnpn/}.
\newblock R package version 1.4.2.

\bibitem[Teng et~al.(2023)Teng, Elmustafa, Akera, Bengio, Radi, Larochelle, and Rolnick]{teng2023satbird}
M{\'e}lisande Teng, Amna Elmustafa, Benjamin Akera, Yoshua Bengio, Hager Radi, Hugo Larochelle, and David Rolnick.
\newblock Satbird: A dataset for bird species distribution modeling using remote sensing and citizen science data.
\newblock In \emph{NeurIPS Datasets and Benchmarks Track}, 2023.

\bibitem[{USA National Phenology Network}(2026)]{usanpn_status_data}
{USA National Phenology Network}.
\newblock {USA} national phenology network in-situ phenology observation data. data type: Status and intensity. years 2013--2025, contiguous united states, 2026.
\newblock Data set accessed 2026-04-29.

\bibitem[Van~Horn et~al.(2021)Van~Horn, Cole, Beery, Wilber, Belongie, and Mac~Aodha]{vanhorn2021benchmarking}
Grant Van~Horn, Elijah Cole, Sara Beery, Kimberly Wilber, Serge Belongie, and Oisin Mac~Aodha.
\newblock Benchmarking representation learning for natural world image collections.
\newblock In \emph{Proceedings of the IEEE/CVF Conference on Computer Vision and Pattern Recognition (CVPR)}, pp.\  12884--12893, 2021.
\newblock \doi{10.1109/cvpr46437.2021.01269}.
\newblock URL \url{https://arxiv.org/abs/2103.16483}.

\bibitem[Vivanco~Cepeda et~al.(2023)Vivanco~Cepeda, Nayak, and Shah]{cepeda2023geoclip}
Vicente Vivanco~Cepeda, Gaurav~Kumar Nayak, and Mubarak Shah.
\newblock {GeoCLIP}: Clip-inspired alignment between locations and images for effective worldwide geo-localization.
\newblock In \emph{Advances in Neural Information Processing Systems (NeurIPS)}, 2023.

\bibitem[West-Eberhard(1989)]{west1989phenotypic}
Mary~Jane West-Eberhard.
\newblock Phenotypic plasticity and the origins of diversity.
\newblock \emph{Annual review of Ecology and Systematics}, 20:\penalty0 249--278, 1989.

\bibitem[Wu et~al.(2023)Wu, Chen, Zhang, Hui, Berg-Kirkpatrick, and Dubnov]{wu2023clap}
Yusong Wu, Ke~Chen, Tianyu Zhang, Yuchen Hui, Taylor Berg-Kirkpatrick, and Shlomo Dubnov.
\newblock Large-scale contrastive language-audio pretraining with feature fusion and keyword-to-caption augmentation.
\newblock In \emph{ICASSP}, 2023.

\bibitem[Yang et~al.(2024)Yang, Feuer, Jubery, Deng, Nakkab, Hasan, Chiranjeevi, Marshall, Baishnab, Singh, et~al.]{yang2024arboretum}
Chih-Hsuan Yang, Ben Feuer, Zaki Jubery, Zi~K Deng, Andre Nakkab, Zahid Hasan, Shivani Chiranjeevi, Kelly Marshall, Nirmal Baishnab, Asheesh~K Singh, et~al.
\newblock Biotrove: A large curated image dataset enabling ai for biodiversity.
\newblock \emph{Advances in Neural Information Processing Systems}, 37:\penalty0 102101--102120, 2024.

\bibitem[Zha et~al.(2023)Zha, Cao, Son, Yang, and Katabi]{zha2023rank}
Kaiwen Zha, Peng Cao, Jeany Son, Yuzhe Yang, and Dina Katabi.
\newblock Rank-n-contrast: Learning continuous representations for regression.
\newblock \emph{Advances in Neural Information Processing Systems}, 36:\penalty0 17882--17903, 2023.

\bibitem[Zhai et~al.(2019)Zhai, Salem, Greenwell, Workman, Pless, and Jacobs]{zhai2017learning}
Menghua Zhai, Tawfiq Salem, Connor Greenwell, Scott Workman, Robert Pless, and Nathan Jacobs.
\newblock Learning geo-temporal image features.
\newblock \emph{arXiv preprint arXiv:1909.07499}, 2019.

\bibitem[Zhang et~al.(2023)Zhang, Xu, Usuyama, Xu, Bagga, Tinn, Preston, Rao, Wei, Valluri, et~al.]{zhang2023biomedclip}
Sheng Zhang, Yanbo Xu, Naoto Usuyama, Hanwen Xu, Jaspreet Bagga, Robert Tinn, Sam Preston, Rajesh Rao, Mu~Wei, Naveen Valluri, et~al.
\newblock Biomedclip: a multimodal biomedical foundation model pretrained from fifteen million scientific image-text pairs.
\newblock \emph{arXiv preprint arXiv:2303.00915}, 2023.

\bibitem[Zhang et~al.(2026)Zhang, Ma, Chowdhury, Campolongo, Thompson, Zhang, Stevens, Lapp, Berger-Wolf, Su, et~al.]{zhang2025biocap}
Ziheng Zhang, Xinyue Ma, Arpita Chowdhury, Elizabeth Campolongo, Matthew Thompson, Net Zhang, Samuel Stevens, Hilmar Lapp, Tanya Berger-Wolf, Yu~Su, et~al.
\newblock Biocap: exploiting synthetic captions beyond labels in biological foundation models.
\newblock In \emph{International Conference on Learning Representations}, 2026.

\bibitem[Zhu et~al.(2025)Zhu, Wang, Chen, Liu, Ye, Gu, Tian, Duan, Su, Shao, et~al.]{zhu2025internvl3}
Jinguo Zhu, Weiyun Wang, Zhe Chen, Zhaoyang Liu, Shenglong Ye, Lixin Gu, Hao Tian, Yuchen Duan, Weijie Su, Jie Shao, et~al.
\newblock Internvl3: Exploring advanced training and test-time recipes for open-source multimodal models.
\newblock \emph{arXiv preprint arXiv:2504.10479}, 2025.

\end{thebibliography}
\bibliographystyle{iclr2027_conference}

\clearpage
\raggedbottom
\appendix
\section*{Appendix}

\section{Pheno3M: Additional Details}
\label{app:pheno3m-details}

\subsection{Curation pipeline}
\label{app:curation}

We curate Pheno3M directly from the iNaturalist API~\citep{inaturalistdata}. We retain only research-grade observations carrying phenology annotations, restricted to plant taxa, with non-null geographic coordinates and observation dates, at least one accessible image URL, and at least one phenophase annotation. We keep species with at least 30 records before deduplication, and observations from 2013 onward with PRISM coverage, which restricts the data to the contiguous United States.

\textbf{Phenophase label assembly.} We prompt InternVL3-38B~\citep{zhu2025internvl3} with each image and output a ternary score per concept (absent / present / prominent) plus a short caption. We generate VLM outputs for \emph{25{,}000} observations \textit{per test split}.  iNaturalist exposes phenology as a set of community-contributed annotation flags per observation, drawn from \emph{flowering}, \emph{flower budding}, \emph{fruiting}, and \emph{no evidence of flowering}. We treat each flag independently and aggregate across annotators by inclusive disjunction, yielding a multi-hot label over four phases: \emph{vegetative} (the implicit complement, set when only \emph{no evidence of flowering} is reported), \emph{budding}, \emph{flowering}, and \emph{fruiting}. Because the four phases follow a natural seasonal cycle (vegetative $\rightarrow$ budding $\rightarrow$ flowering $\rightarrow$ fruiting $\rightarrow$ vegetative), adjacent phases co-occur far more often than opposite phases, a property we exploit during training (\S\ref{sec:methodology}). 

\textbf{Deduplication.} A single botanical observation can yield multiple iNaturalist records --- e.g., several photos of the same individual taken minutes apart, or a contributor uploading the same plant from different angles. We deduplicate at the $(\text{species\_id}, \text{lat}, \text{lon}, \text{day-of-year}, \text{year})$ level, with coordinates discretized to four decimal places ($\sim$10\,m). When duplicates collapse to a single entry, we take the union of their multi-hot phenophase labels.

\begin{figure}[b]
    \centering
    \includegraphics[width=\linewidth]{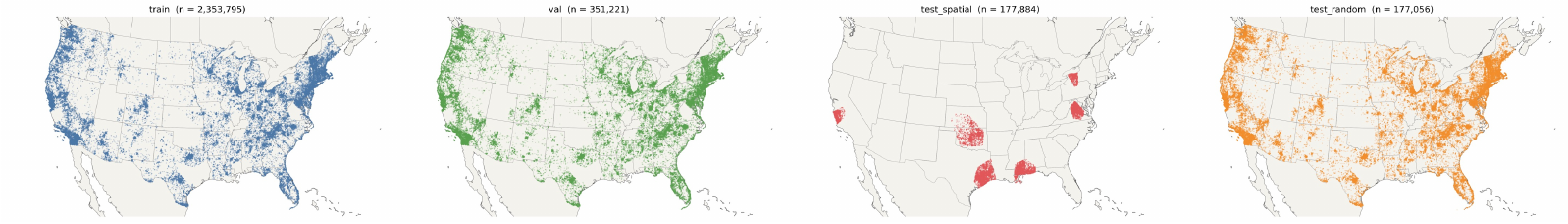}
    \caption{\textbf{Pheno3M Splits.} Dataset splits of Pheno3M. We show observation density across the Contiguous United States of the sampled citizen science phenology observations.}
    \label{fig:inat-splits}
\end{figure}

\textbf{Final dataset statistics.} After filtering and deduplication, Pheno3M contains approximately 3M observations across approximately 6.8K plant species. Training, validation and testing splits are shown in Figure~\ref{fig:inat-splits}.

\textbf{Existing datasets.} In Table~\ref{tab:benchmark-comparison}, we compare our curated dataset with other plant-based benchmarks.

\begin{table*}[t]
\centering
\renewcommand{\arraystretch}{1.15}
\setlength{\aboverulesep}{0pt}
\setlength{\belowrulesep}{0pt}
\caption{\textbf{Existing plant-image benchmarks.} Most large benchmarks are designed for species identification, while existing phenology datasets either provide binary supervision at scale or finer-grained supervision at much smaller size. Pheno3M is designed for fine-grained phenology learning at larger scale.}
\resizebox{.9\textwidth}{!}{%
\begin{tabular}{@{}l r r l l@{}}
\toprule
\textbf{Benchmark} & \textbf{Size} & \textbf{\# Species} & \textbf{Primary task} & \textbf{Phenology} \\
\midrule
\multicolumn{5}{@{}l}{\textit{General plant benchmarks}} \\
\midrule
Pl@ntNet-300K~\citep{garcin2021pl}     & 306K & 1K   & species ID & ---                  \\
iNat-21 (Plants)~\citep{vanhorn2021benchmarking}  & 1.2M & 4K   & species ID & ---                  \\
Herbarium-21~\citep{de2022herbarium}      & 2.5M & 64K  & species ID & ---                  \\
PlantCLEF 2022~\citep{goeau2025overview}    & 4M   & 80K  & species ID & ---                  \\
GeoPlant~\citep{picek2024geoplant}          & 5M   & 11K  & SDM        & ---                  \\
TreeOfLife-10M (Plants)~\citep{stevens2024bioclip}   & 3.6M  & 38K & species ID & ---                  \\
BioTrove (Plants)~\citep{yang2024arboretum} & 67M & 42K & species ID & ---                  \\
TreeOfLife-200M (Plants)~\citep{gu2025bioclip2}   & 101M & 104K & species ID & ---                  \\
PlantTraitNet~\citep{sharma2026planttraitnet} & 307K & 5K & Trait Regression & --- \\
\midrule
\multicolumn{5}{@{}l}{\textit{Phenology benchmarks}} \\
\midrule
Phenology-2.4K \citep{reeb2022} & 2.4K & 3  & phenology classification & 4-stage              \\
PhenoVision~\citep{dinnage2025phenovision}       & 1.5M & 4K  & phenology classification & binary flower/fruit  \\
\midrule
\rowcolor{supgray}Pheno3M (ours) & 3M & 6.8K & phenology retrieval & 4-stage + 25 concepts \\
\bottomrule
\end{tabular}%
}
\label{tab:benchmark-comparison}
\end{table*}

\subsection{Phenological concept generation}
\label{app:concepts}

We derive $C{=}25$ per-image concept scores used during evaluation in two stages: a hand-designed ontology, and VLM annotations on selected observations.

\paragraph{Ontology.} The vocabulary lists 25 fine-grained phenology concepts grouped under the same four cyclic phenophase classes as the iNaturalist-derived multi-hot label (vegetative, budding, flowering, fruiting), plus a small set of cross-class leaf traits (e.g.\ mature, coloring, senescent leaves) that often co-occur with reproductive stages. The concepts were defined with reference to the principal growth stages of the BBCH scale~\citep{meier2018bbch} and to USA-NPN phenophase definitions~\citep{denny2014standardized}. We align to principal stages rather than two-digit BBCH codes because the latter are defined by proportions (e.g.\ code 65, half of all flowers open) that a single opportunistic photograph cannot support. The concept-to-stage mapping is given in App.~\ref{app:bbch}.

\paragraph{VLM annotations.} We use InternVL3-38B in bfloat16 with dynamic-resolution tiling (at most six multi-crop tiles per image), generating up to 512 new tokens per call with temperature $0.6$ and nucleus top-$p{=}0.9$. The prompt asks for two outputs in order: (1) a JSON object assigning each of the 25 concepts a rating in $\{0,1,2\}$ (absent, present, prominent), with instructions to rate only visible evidence and to use $0$ when unsure; (2) a one- to two-sentence caption of visible phenophase (growth, reproduction, leaves, transitions) without naming the species. The iNaturalist phenophase multi-hot for that image is included in a short preamble to disambiguate structurally similar stages (e.g.\ flower vs.\ fruit), while still requiring descriptions grounded in pixels.

\paragraph{Concept list (25).} \textsc{bud\_dormant}, \textsc{bark\_only}, \textsc{leaf\_fallen}, \textsc{withered\_stems}; \textsc{bud\_swelling}, \textsc{bud\_burst}, \textsc{leaf\_emerging}, \textsc{leaf\_expanding}, \textsc{new\_growth}; \textsc{flower\_bud}, \textsc{flower\_open}, \textsc{flower\_wilting}, \textsc{petal\_fall}; \textsc{dead\_flowers}, \textsc{seed\_head}; \textsc{fruit\_green}, \textsc{fruit\_colored}, \textsc{fruit\_set}, \textsc{fruit\_developing}, \textsc{fruit\_mature}, \textsc{fruit\_dispersing}, \textsc{seed\_pod}; \textsc{leaf\_mature}, \textsc{leaf\_coloring}, \textsc{leaf\_senescent}.

\paragraph{Prompt.} The prompt sent to InternVL3-38B is reproduced verbatim below. The second paragraph is present only when the observation carries an iNaturalist phenophase flag. It is built from a fixed template in which \texttt{\{stages\}} joins the active flags with \texttt{AND}, using the strings ``No phenology present (no buds, flowers, or fruit observed)'', ``Budding (new buds or leaves emerging)'', ``Flowering (flowers present)'', and ``Fruiting/Ripe (fruit or seed development)''. The example below shows an observation flagged as flowering and fruiting. The no-context variant used in the prompt ablation omits this paragraph and is otherwise identical.

\lstset{basicstyle=\small\ttfamily, breaklines=true, breakatwhitespace=true, columns=fullflexible, keepspaces=true, frame=single}
\begin{lstlisting}
You are a plant phenology expert. Examine this image of a plant and describe its phenological state.

Expert phenological observers have classified this plant as: Flowering (flowers present) AND Fruiting/Ripe (fruit or seed development). Use this context to guide your interpretation of ambiguous structures (e.g. distinguishing fruit from flowers), but still describe only what you can actually see.

First, output a JSON object rating each phenological attribute (0 = absent, 1 = present, 2 = prominent):

{"bud_dormant", "bark_only", "leaf_fallen", "withered_stems", "bud_swelling", "bud_burst", "leaf_emerging", "leaf_expanding", "new_growth", "flower_bud", "flower_open", "flower_wilting", "petal_fall", "dead_flowers", "seed_head", "fruit_green", "fruit_colored", "fruit_set", "fruit_developing", "fruit_mature", "fruit_dispersing", "seed_pod", "leaf_mature", "leaf_coloring", "leaf_senescent"}

Rate ONLY what you can see in the image. Use 0 if unsure.

Then write a 1-2 sentence caption describing the visible phenological state, focusing on: growth stage, reproductive status, leaf condition, and any transitional features. Be specific about what you observe, not what you expect. Do NOT mention or guess the species name.

Output format (no other text):
```json
{...ratings...}
Caption: <your caption>
\end{lstlisting}

\subsection{Concept-to-BBCH mapping}
\label{app:bbch}

Table~\ref{tab:bbch} maps the 25 concepts to BBCH principal growth stages~\citep{meier2018bbch}. We map to principal stages only following \citet{finn2007woody} which adopt the same principal-stage-only key for woody plants. Boundary cases reflect ambiguity intrinsic to single images: a swelling bud can be vegetative (stage 0) or floral (stage 5), which is why concept scores are multi-hot rather than forced to one code. USA-NPN phenophases are status-based rather than BBCH-coded, but the Plant Phenology Ontology~\citep{stucky2018ppo} reconciles the two vocabularies.

\begin{table}[tbp]
\centering
\footnotesize
\caption{\textbf{Concept to BBCH principal growth stage.} 14 concepts map to a single stage, 9 are boundary or type-dependent cases listed with both candidate stages, and 2 do not correspond to a growth stage.}
\label{tab:bbch}
\renewcommand{\arraystretch}{1.15}
\begin{tabular}{@{}l c l@{}}
\toprule
\textbf{Concept} & \textbf{Stage} & \textbf{Note} \\
\midrule
\multicolumn{3}{@{}l}{\textit{Clean single principal stage}} \\
\midrule
\textsc{bud\_dormant}      & 0 & 00 dormancy \\
\textsc{leaf\_expanding}   & 1 & 11--19 \\
\textsc{flower\_bud}       & 5 & 55 flower buds visible, still closed \\
\textsc{flower\_open}      & 6 & 60--65 \\
\textsc{flower\_wilting}   & 6 & 67 flowers fading \\
\textsc{petal\_fall}       & 6 & 67--68 \\
\textsc{fruit\_green}      & 7 & \\
\textsc{fruit\_developing} & 7 & \\
\textsc{fruit\_colored}    & 8 & 81 beginning of colouration \\
\textsc{fruit\_mature}     & 8 & 89 fully ripe \\
\textsc{leaf\_coloring}    & 9 & 92--93 \\
\textsc{leaf\_senescent}   & 9 & \\
\textsc{leaf\_fallen}      & 9 & 97 end of leaf fall \\
\textsc{withered\_stems}   & 9 & 97, herbaceous above-ground parts dead \\
\midrule
\multicolumn{3}{@{}l}{\textit{Boundary or type-dependent}} \\
\midrule
\textsc{bud\_swelling}     & 0 $|$ 5 & vegetative vs floral bud \\
\textsc{bud\_burst}        & 0 $|$ 5 & vegetative vs floral bud \\
\textsc{leaf\_emerging}    & 0 $|$ 1 & 09 green tips $\to$ 10 leaves separating \\
\textsc{new\_growth}       & 1 $|$ 3 & leaf vs shoot development \\
\textsc{fruit\_set}        & 6 $|$ 7 & 69 fruit set visible $\to$ 71 \\
\textsc{dead\_flowers}     & 6 $|$ 7 & 69 end of flowering, all flowers dry \\
\textsc{seed\_head}        & 7 $|$ 8 & maturity dependent \\
\textsc{seed\_pod}         & 7 $|$ 8 & maturity dependent \\
\textsc{fruit\_dispersing} & 8 $|$ 9 & \\
\midrule
\multicolumn{3}{@{}l}{\textit{Unmapped}} \\
\midrule
\textsc{bark\_only}        & --- & visibility artifact, encodes framing not stage \\
\textsc{leaf\_mature}      & --- & persistent state spanning stages 1--8 \\
\bottomrule
\end{tabular}
\end{table}

\subsection{Validation of the concept annotations}
\label{app:concept-validation}

The 25 concepts are used for evaluation: the fine-grained retrieval benchmark (Table~\ref{tab:ndcg-combined-k5}) and the fractional-phenology analysis (Figure~\ref{fig:fractional-line}). We validate the annotations in the following ways:

\textbf{Agreement with iNaturalist flags.} We cross-check all 62,924 annotated test observations against the community phenophase flags. Due to the multi-hot nature of the concepts, we score each flag against the rating mass of its associated concepts and report AUC (Table~\ref{tab:concept-flag-auc}). Agreement is high on every recorded phenophase (mean AUC 0.86). Budding is the hardest stage visually, since buds are small and transient, and is the softest here.

\begin{table}[H]
\centering
\small
\caption{\textbf{Agreement between concept ratings and iNaturalist phenophase flags} over the 62,924 annotated test observations.}
\label{tab:concept-flag-auc}
\begin{tabular}{@{}l r r@{}}
\toprule
\textbf{iNaturalist phenophase} & \textbf{Prevalence} & \textbf{Concept--flag AUC} \\
\midrule
No phenology & 0.14 & 0.97 \\
Flowering    & 0.63 & 0.89 \\
Fruiting     & 0.19 & 0.85 \\
Budding      & 0.20 & 0.74 \\
\bottomrule
\end{tabular}
\end{table}

\textbf{Human agreement study.} Six of the authors independently labeled the 25 concepts on a stratified 200-image sample from the test splits, balanced across the four phenophase classes and boosted so that every concept appears in at least four images. Annotators saw the image and species name but not the iNaturalist flag or the VLM output. The VLM agrees with the annotators about as closely as they agree with one another, and its $\kappa$ against the six-annotator consensus is higher than against any single annotator (Table~\ref{tab:human-agreement}). Absolute $\kappa$ is modest because most concepts are rare, the low-base-rate regime in which high raw agreement coexists with low $\kappa$. Where the VLM disagrees with the annotators, the annotators also disagree with each other, so residual error reflects genuine visual ambiguity rather than annotator failure.

\begin{table}[H]
\centering
\small
\caption{\textbf{Human agreement study.} 200 images, 25 concepts, six author annotators. Agreement is mean per-concept percent agreement; $\kappa$ is computed over concepts present in at least 10\% of the sample, with bootstrap 95\% confidence intervals.}
\label{tab:human-agreement}
\begin{tabular}{@{}l r l@{}}
\toprule
\textbf{Comparison} & \textbf{Agreement (\%)} & \textbf{$\kappa$ (95\% CI)} \\
\midrule
Human--human (mean over 15 annotator pairs) & 93.0 & 0.236 (0.209--0.264) \\
Human--VLM (mean over 6 annotators)         & 91.8 & 0.305 (0.269--0.338) \\
Consensus--VLM (six-annotator majority)     & 93.6 & 0.414 \\
\bottomrule
\end{tabular}
\end{table}

\subsection{Per-species observation distribution}
\label{app:species-dist}

\begin{figure}[h]
  \centering
    \includegraphics[width=\linewidth]{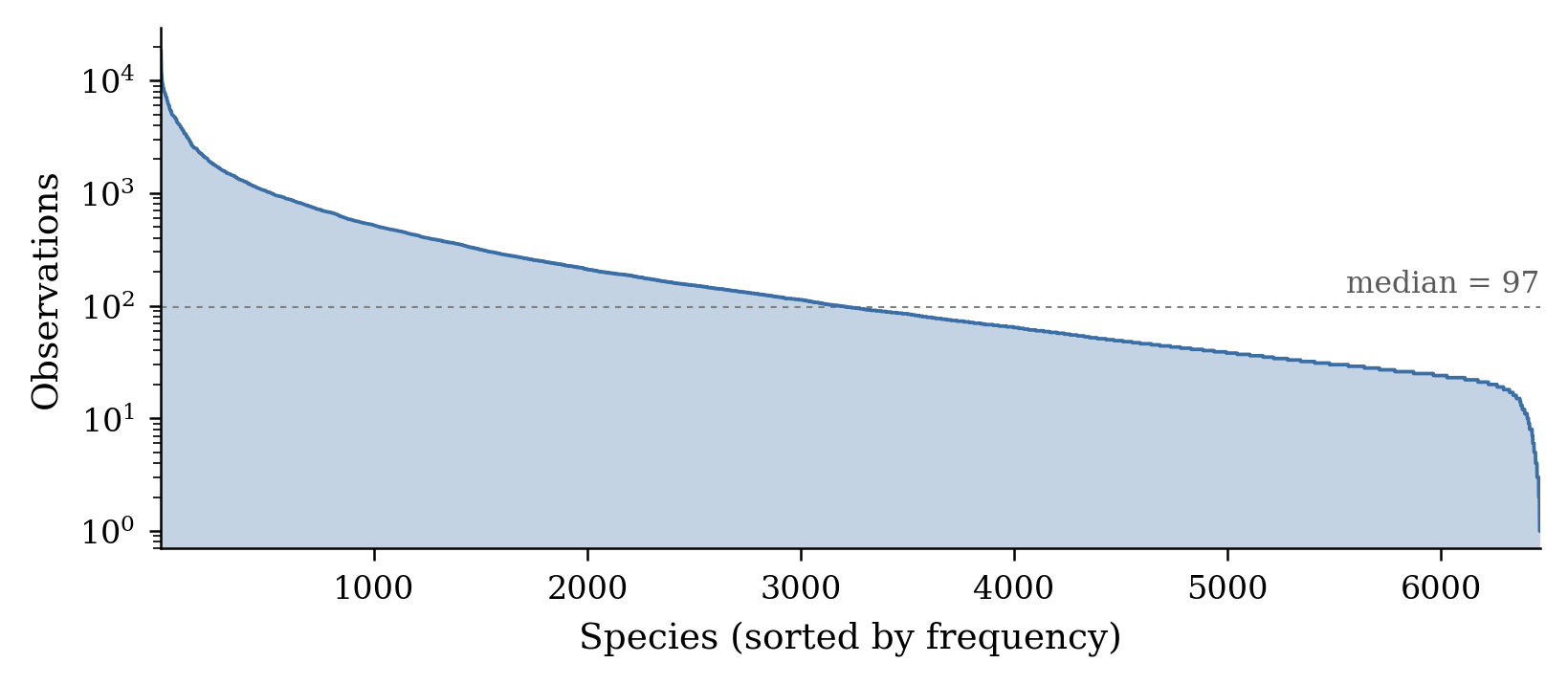}
  \caption{\textbf{Species abundance distribution in Pheno3M}. We show species abundance in a log-scale distribution. Similar to other large taxonomic datasets, Pheno3M exhibits a long-tail distribution with regards to species counts.} 
  \label{fig:species-distribution}
\end{figure}

Like all citizen-science datasets, Pheno3M exhibits a long-tailed species distribution: a small number of charismatic or widely-distributed species account for a disproportionate share of observations, while the majority of species have far fewer. Figure~\ref{fig:species-distribution} shows the per-species observation count on log-log axes.

\subsection{Spatiotemporal context: curation details}
\label{app:context-signals}

For each observation on date $t$, we extract a 365-day daily climate history from the PRISM gridded climate dataset~\citep{daly2008prism} over the window, sampled at the 800\,m (30-arcsecond) grid cell containing the observation's coordinates. In addition, we sample a 64-dimensional landcover embedding from AlphaEarth~\citep{brown2025alphaearth} at the observation's coordinates sourced from SOURCE COOP. 

\subsection{Generalization splits: construction}
\label{app:splits}

Both held-out splits are constructed at the deduplicated observation level on the full curated dataset, then frozen and reused across all experiments and baselines. We use a uniform random partition with fixed seed for the random split. For the spatial split, we cluster observation coordinates with $k$-means on $(\text{lat}, \text{lon})$ and hold out whole clusters, drawn at random until the test set reaches about 5\% of observations. A held-out observation lies a median 71\,km from the nearest training observation (4\% within 10\,km). Table~\ref{tab:split-counts} reports the size of each split.

We additionally test phenological retrieval on cross-species galleries (e.g. no imagery of queried species in gallery). Under this regime, the model must recover phenophase from imagery characteristics seperate from the dominant species signal. We observe that approximately 40\% of all observations in Pheno3M overlap with TreeOfLife-200M~\citep{gu2025bioclip2}. To ensure fair comparison against foundation baselines pretrained on TOL-200M, which mirrors a substantial portion of public iNaturalist records, we restrict all evaluation to observations \emph{not} present in TOL-200M.  All numbers reported in \S\ref{sec:experiments} are computed on this contamination-filtered evaluation set.

\begin{table}[h]
  \centering
  \small
  \caption{\textbf{Dataset split statistics.} A single training set is used across all evaluations; we report counts for each test protocol.}
  \label{tab:split-counts}
  \begin{tabular}{lcc}
    \toprule
    Split & Observations & Species \\
    \midrule
    Train  & 2.3M & 6.4K \\
    Val  & 351K & 6.4K \\
    \midrule
    Random test & 178K & 6.2K \\
    Spatial test & 178K & 3.3K \\
    \bottomrule
  \end{tabular}
\end{table}

\subsection{USA-NPN activity curve construction}
\label{app:curve-construction}

In ecological monitoring, dense labeled datasets are sparse: expert and volunteer effort limits how many visits receive complete phenophase reporting, and models are often deployed under partial budgets or narrow regions. We therefore stress-test representations with nested training subsets. Because USA-NPN supervision is attached to repeat visits (taxonomy, place, time, climate, and remote-sensing context) rather than opportunistic photographs, we probe a series of \emph{field-aligned} encoders and baselines.

Observed rates in Figure~\ref{fig:phenology-curves} (main text) are empirical fractions of active visits per calendar week within each latitude band, computed from USA-NPN Status \& Intensity rows after the filters in \S\ref{sec:dataset}. Predicted curves apply the same binning to probe outputs on held-out visits: we aggregate sigmoid probabilities per week and band, smoothing with a trailing three-week moving average for visualization only.

\subsection{USA-NPN benchmark construction}
\label{app:npn-construction}

\begin{figure*}[!b]
    \centering
    \includegraphics[width=\linewidth]{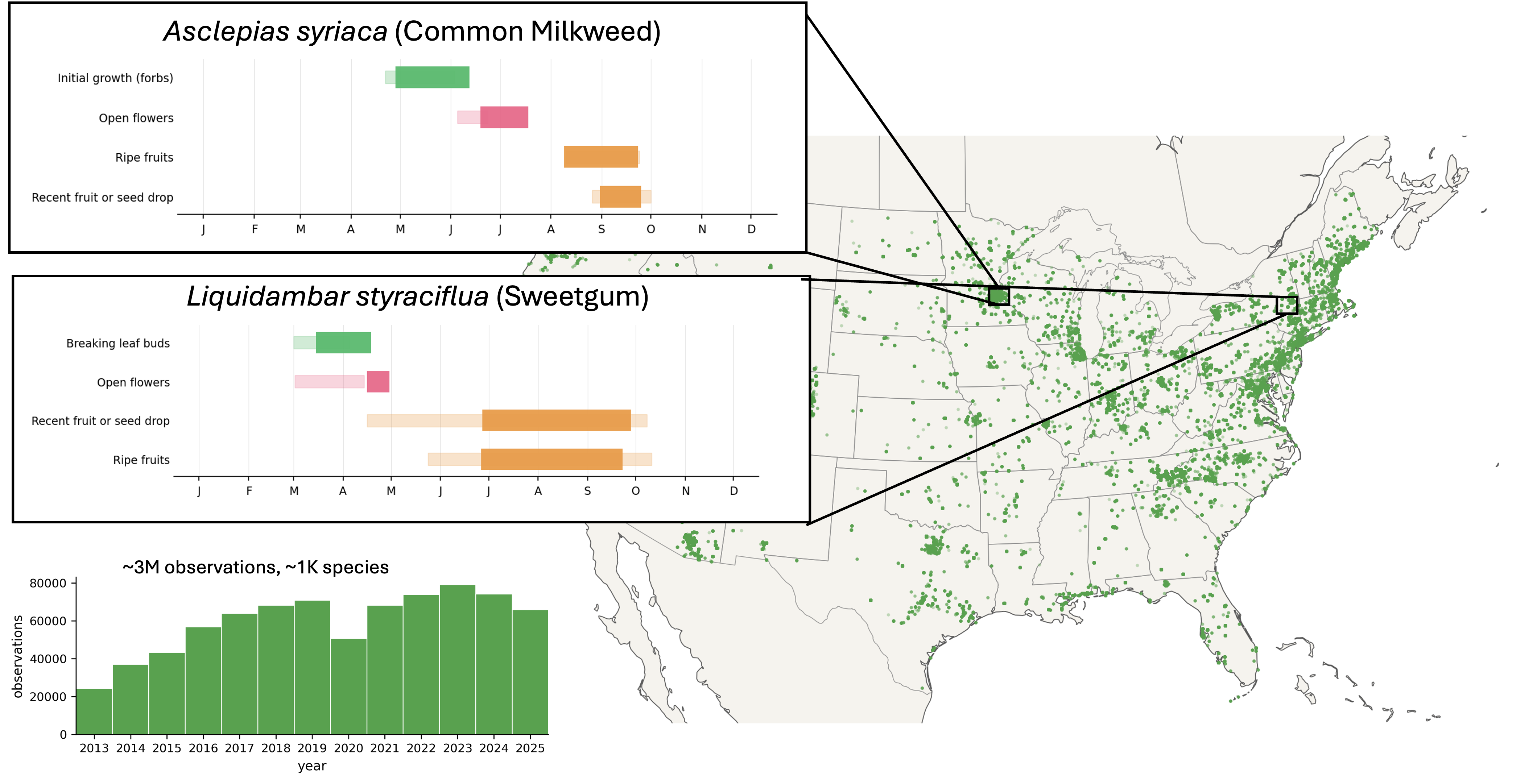}
    \caption{\textbf{USA-NPN data.} Spatial and temporal coverage of the USA-NPN benchmark. We show observation density across the contiguous United States in addition to recorded species-specific phenophases gathered through systematic surveys.}
    \label{fig:usa-npn-data-viz}
\end{figure*}

\textbf{Source and observers.} We use plant records from the USA-NPN Status \& Intensity product~\citep{usanpn_status_data,rosemartin2018usanpn} for 2013--2025, retrieved through \texttt{rnpn}~\citep{switzer2026rnpn}. Figure~\ref{fig:usa-npn-data-viz} shows the benchmark's spatial and temporal coverage. USA-NPN brings together volunteers and professional monitoring programs under a standardized observation protocol~\citep{denny2014standardized}. We do not filter records by observer expertise. Volunteer participation supports repeat visits across many sites, allowing individual plants to be followed through seasonal changes. The quality of volunteer observations has been assessed through comparisons with professional ecologists. \citet{fuccillo2015accuracy} reported 91\% agreement, while \citet{feldman2018training} found agreement at peak flowering and fruiting among both trained and untrained observers. USA-NPN also checks for conflicting reports as part of its quality control~\citep{rosemartin2018usanpn}. Professional monitoring programs contribute a substantial share of our benchmark, with NEON field technicians accounting for 32.5\% of visits; App.~\ref{app:npn-observer-groups} reports performance separately for these visits.

\textbf{Retrieval and filtering.} We retrieve records from the USA-NPN observations API used by \texttt{rnpn::npn\_download\_status\_data()}. The procedure below follows the \texttt{rnpn} and USA-NPN product documentation~\citep{switzer2026rnpn,rosemartin2018usanpn}. The 14-day rule adapts the prior-``no'' precision criterion used for onset dates in USA-NPN phenometrics products.

\begin{lstlisting}[basicstyle=\small\ttfamily, breaklines=true, breakatwhitespace=true, columns=fullflexible, keepspaces=true, frame=single]
1. Download Status & Intensity records observed from
   2013-01-01 to 2025-12-31, including status-conflict flags.

2. Keep Plantae records.

3. Remove uncertain statuses, one- or multi-observer conflicts,
   and missing or invalid coordinates.

4. For each "yes" report:
       Keep it only if the same plant and phenophase
       has a "no" report 1-14 days earlier.
   Keep all remaining "no" reports.

5. Map phenophases to the 13 plant phenophase classes.

6. Keep coordinates within:
       latitude 24.5 to 49.5
       longitude -125 to -66

7. Group reports for the same plant and date into a visit.

8. For each visit and phenophase class, assign:
       1  if any report is active
       0  if reports exist but none are active
       NA if unreported

9. Apply the contiguous United States (CONUS) filter,
   then retain visits with complete PRISM and AlphaEarth context.
\end{lstlisting}

\textbf{Visits and labels.} We apply no minimum-observation threshold to species. Unreported and species-inapplicable classes are masked during training and evaluation so that missing or inapplicable observations are not treated as absences. Visits are retained regardless of activity, while macro AP is computed on visits with at least one active class.

After CONUS filtering and matching PRISM and AlphaEarth context, the benchmark contains 3.78M visits across 1,312 species. Each visit can include reports for several phenophases, so it may contribute to more than one class count. Table~\ref{tab:npn-classes} summarizes reported and active labels by class.

\begin{table}[H]
\centering
\small
\caption{\textbf{Reported and active cells per USA-NPN phenophase class} in the benchmark.}
\label{tab:npn-classes}
\begin{tabular}{@{}l l r r r@{}}
\toprule
& \textbf{Class} & \textbf{Reported} & \textbf{Active} & \textbf{Rate} \\
\midrule
1 & Initial shoot or leaf growth     & 2,948,498 & 215,481 & 0.073 \\
2 & Young leaves or needles          & 2,099,725 & 219,831 & 0.105 \\
3 & Leaves or needles                & 1,160,830 & 217,615 & 0.187 \\
4 & Colored leaves or needles        & 1,675,383 & 151,550 & 0.090 \\
5 & Falling leaves or needles        & 1,832,676 & 151,660 & 0.083 \\
6 & Flowers or pollen cones          & 2,128,835 & 130,106 & 0.061 \\
7 & Open flowers or pollen cones     & 3,532,263 & 148,442 & 0.042 \\
8 & Pollen release                   &   944,479 &  15,341 & 0.016 \\
9 & End of flowering                 &    59,625 &   4,369 & 0.073 \\
10 & Fruits or seed cones            & 1,959,586 & 114,115 & 0.058 \\
11 & Unripe fruits or seed cones     &    74,755 &   5,744 & 0.077 \\
12 & Ripe fruits or seed cones       & 2,231,892 &  82,033 & 0.037 \\
13 & Recent fruit, cone or seed drop & 2,206,465 &  65,475 & 0.030 \\
\bottomrule
\end{tabular}
\end{table}

\textbf{Splits.} We use three shared splits to distinguish performance on held-out visits from transfer across regions and years. The random split holds out stratified visits, while the spatial split holds out regions formed by clustering site coordinates with stratified quadrant allocation~\citep{brun2024multispecies}. The temporal split uses 2013--2021 for training, 2022 for validation, and 2023--2025 for testing. For each split, we report macro average precision on visits with at least one active class, over the classes present in the evaluated records (13 for all observers, 8 for NEON). Figure~\ref{fig:npn-data-efficiency} reports results on NEON field-technician records: each split keeps the NEON visits of its partitions, giving 0.90M, 0.75M, and 0.35M training visits (random, temporal, spatial). App.~\ref{app:npn-all-observers} reports results on all observers.

\subsection{USA-NPN additional results}
\label{app:npn-all-observers}

\begin{figure}[H]
\centering
\includegraphics[width=\linewidth]{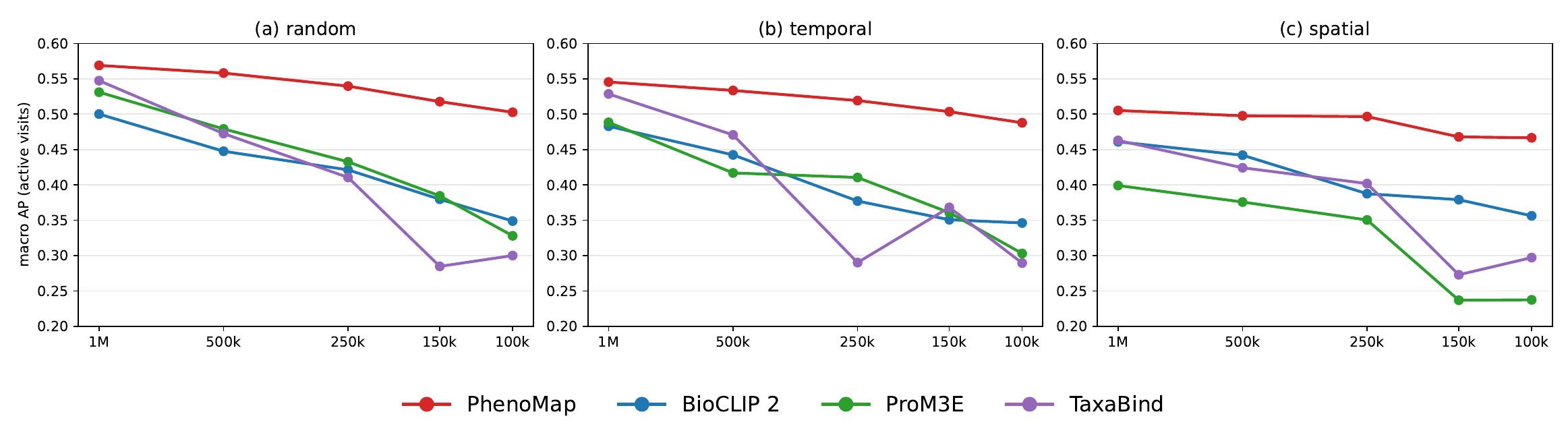}
\caption{\textbf{USA-NPN evaluation on all observers.} Macro AP on active visits over 13 phenophase classes vs.\ training-set size (100K to 1M visits), for random, temporal, and spatial splits. Baselines pair species text with year-to-date growing degree days (GDD).}
\label{fig:npn-all}
\end{figure}

Figure~\ref{fig:npn-all} and Table~\ref{tab:npn-macro-ap} report probes trained, and tested on visits from all observers, over the 13 classes, from 100K to 1M training visits. \name leads at every budget. From 1M to 100K training visits, \name loses 12\%, 11\%, and 8\% of its macro AP (random, temporal, spatial), against 23--45\% for the baselines.

\begin{table}
\centering
\caption{\textbf{USA-NPN macro AP on active visits, all observers.} Results from Figure~\ref{fig:npn-all} at 100K and 1M training visits. All baselines pair species embeddings with year-to-date growing degree days.}
\label{tab:npn-macro-ap}
\small
\begin{tabular}{lcccccc}
\toprule
\multirow{2}{*}{Model} & \multicolumn{2}{c}{Random} & \multicolumn{2}{c}{Temporal} & \multicolumn{2}{c}{Spatial} \\
\cmidrule(lr){2-3}\cmidrule(lr){4-5}\cmidrule(lr){6-7}
 & 100K & 1M & 100K & 1M & 100K & 1M \\
\midrule
\name & \textbf{0.503} & \textbf{0.569} & \textbf{0.488} & \textbf{0.546} & \textbf{0.467} & \textbf{0.505} \\
TaxaBind & 0.300 & 0.547 & 0.289 & 0.529 & 0.297 & 0.463 \\
ProM3E & 0.328 & 0.531 & 0.303 & 0.488 & 0.237 & 0.399 \\
BioCLIP 2 & 0.349 & 0.500 & 0.346 & 0.483 & 0.356 & 0.461 \\
\bottomrule
\end{tabular}
\end{table}

\subsection{TOL-200M contamination}
\label{app:tol-contamination}

We perform photo-level matching between Pheno3M and the original TreeOfLife-200M release used to train BioCLIP 2~\citep{treeoflife200m_dataset,gu2025bioclip2}. Of the 214M rows in TOL-200M, 134.9M (63\%) carry iNaturalist source URLs spanning 79.7M unique photo IDs. We extract these photo IDs and match them against the photo IDs of every observation in Pheno3M's evaluation splits. \textbf{Caveat: photo-level vs.\ observation-level matching.} A single iNaturalist observation can contain multiple photos, of which TOL-200M may have stored only a subset. Matching at the photo level therefore gives a \emph{lower bound} on observation-level contamination: a TOL-200M-trained model may have seen one photo of an observation in training while we evaluate on a different photo of the same observation. We report photo-level numbers and apply photo-level filtering, but note that the true contamination rate is likely modestly higher than reported.

\subsection{Licensing and access}
\label{app:license}

\textbf{Annotations and code.} Our curated annotations (phenophase labels, splits, contamination flags) are released under CC-BY 4.0, and the data-processing code under MIT.

\textbf{Photographs.} Photographs are governed by per-contributor licenses set on iNaturalist, ranging from CC0 to CC-BY-NC. We do not redistribute pixel data; users access photographs via the URLs we provide, subject to each photograph's individual license.

\textbf{Coordinates.} Geographic coordinates are user-reported. iNaturalist obfuscates the locations of some records for endangered species, and we retain those records at their published precision.

\textbf{Underlying data.}
PRISM data are distributed by the PRISM Climate Group at Oregon State University and used under their public terms. AlphaEarth embeddings are obtained from Source COOP. We release code that reproduces the full feature-construction pipeline from these sources.

\section{Qualitative Results}

\begin{figure*}
\centering
\includegraphics[width=\linewidth]{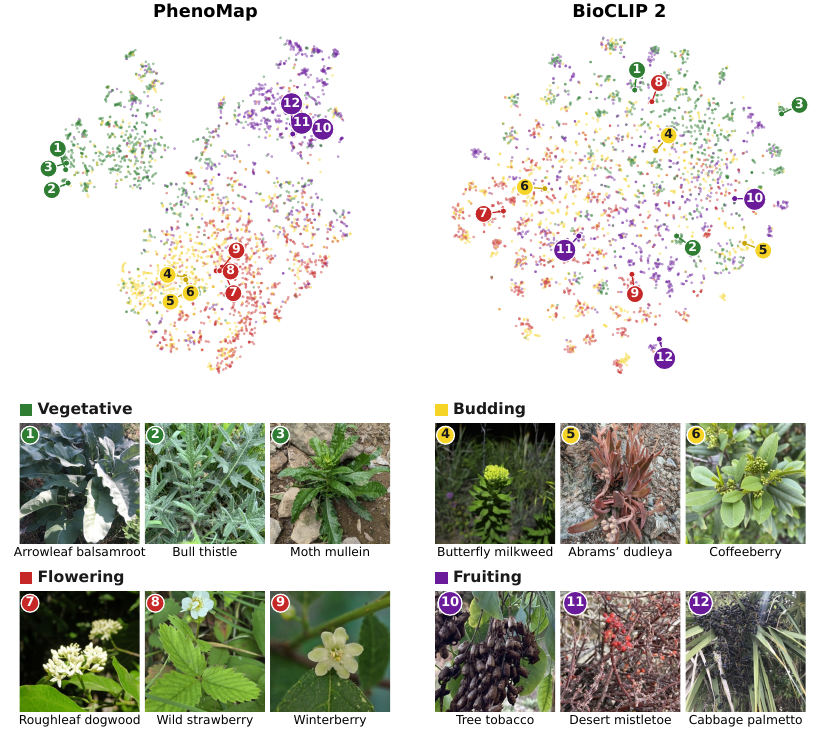}
\caption{\textbf{Same phenological state, different species.} t-SNE of image embeddings for 40 species (20 images per species and phenophase), with each species' mean embedding subtracted. Points are colored by phenophase: \textcolor{phenoVeg}{vegetative}, \textcolor{phenoBud}{budding}, \textcolor{phenoFlo}{flowering}, and \textcolor{phenoFru}{fruiting}. Numbered examples (bottom) show three species per phenophase and their positions in each embedding. \name groups images of the same phenophase across species, yielding a coherent phenological structure, while BioCLIP 2 scatters them.}
\label{fig:shared-phenology}
\end{figure*}

\paragraph{Shared phenological state across species.} Figure~\ref{fig:shared-phenology} shows stronger cross-species phenophase grouping in \name than BioCLIP 2. We sample 20 single-label images per phenophase from 40 species (3,200 total images) , subtract species means, and apply t-SNE with cosine distance. We find 58\% of an image's ten nearest cross-species neighbors share its phenophase in \name, versus 35\% in BioCLIP 2. 

\begin{figure*}
\centering
\includegraphics[width=\linewidth]{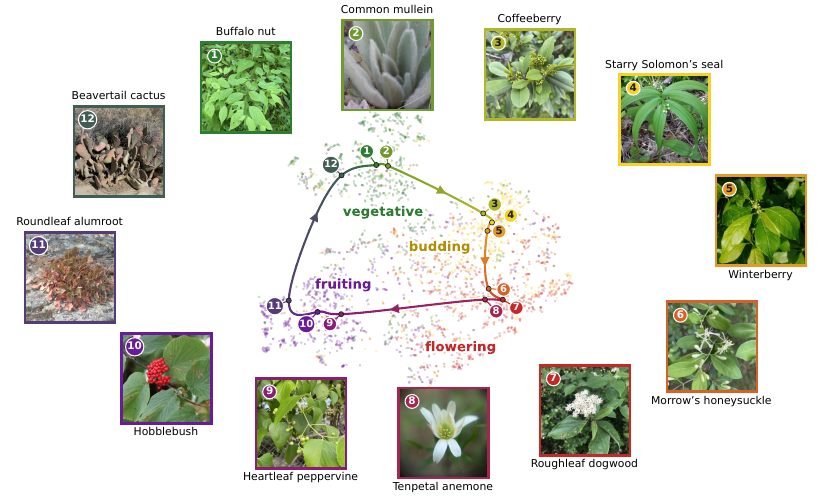}
\caption{\textbf{A walk around the phenology space.} Twelve evenly spaced points on a closed path \textcolor{phenoVeg}{vegetative}, \textcolor{phenoBud}{budding}, \textcolor{phenoFlo}{flowering}, \textcolor{phenoFru}{fruiting}, and back, interpolated between phase centroids in $\bz_d^v$ (species means subtracted) and drawn on the t-SNE of Figure~\ref{fig:shared-phenology} (rotated).}
\label{fig:walk}
\end{figure*}

\paragraph{Developmental order.} Figure~\ref{fig:shared-phenology} shows that phenophases occupy shared regions. Figure~\ref{fig:walk} tests whether the space between them is ordered. We interpolate between the four phase centroids of $\bz_d^v$ along the cycle and retrieve held-out images near each point. Along the path from vegetative to fruiting, the VLM-rated stage of the 50 nearest rated images rises with position (Spearman $\rho = 0.76$ for \name versus 0.59 for BioCLIP 2).

\begin{figure*}
\centering
\includegraphics[width=\linewidth]{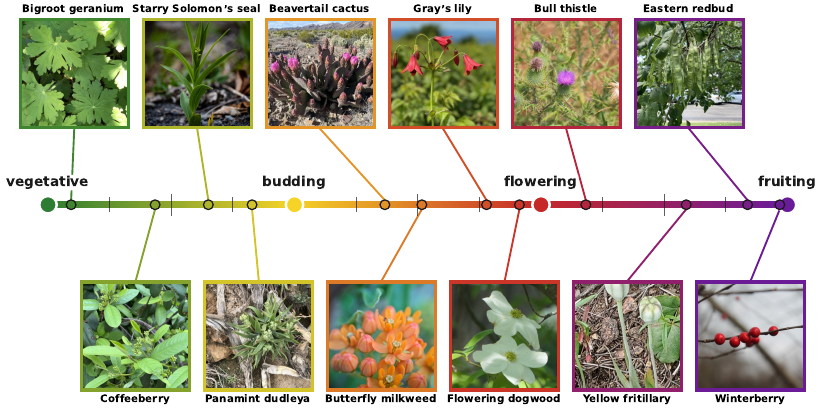}
\caption{\textbf{Fractional phenology.} Images placed at their predicted positions between \textcolor{phenoVeg}{vegetative}, \textcolor{phenoBud}{budding}, \textcolor{phenoFlo}{flowering}, and \textcolor{phenoFru}{fruiting}. Ticks mark quarters of each interval.}
\label{fig:fractional-line}
\end{figure*}

\paragraph{Fractional phenology.} Phenophase labels are discrete, but development is continuous. We test whether $\bz_d^v$ orders images between phenophases using the graded VLM concept ratings (App.~\ref{app:concepts}). We score an image's reproductive progress as the rating-weighted mean rank of its reproductive concepts. For each query image, we predict progress as the mean score of its 20 nearest images of other species in $\bz_d^v$ after subtracting species means, so the image's own label, ratings, and species never enter. Predictions track the VLM score with Spearman $\rho = 0.41$ for \name versus 0.28 for BioCLIP 2. Figure~\ref{fig:fractional-line} places images coherently along the phenophase axis.

\begin{figure*}
\centering
\includegraphics[width=\textwidth]{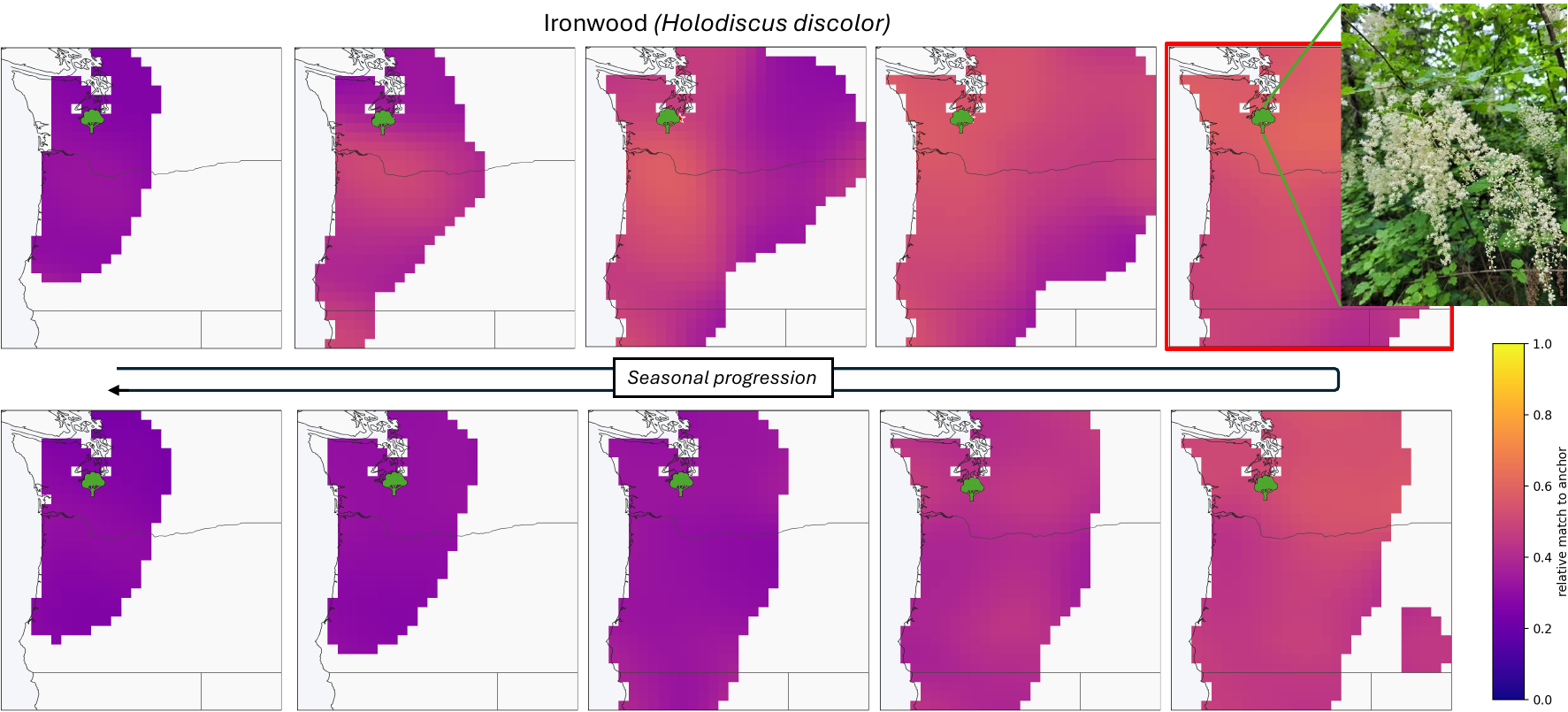}
\caption{\textbf{Image$\to$Field similarity visualization.} Ironwood image$\to$field embedding similarity across shared calendar dates. Similarity peaks where and when the anchor's phenophase is expected for that species, indicating state-conditioned spatiotemporal structure in the embedding. Red borders mark the anchor-date panel.}
\label{fig:sim-map}
\end{figure*}

\begin{figure*}
\centering
\includegraphics[width=\textwidth]{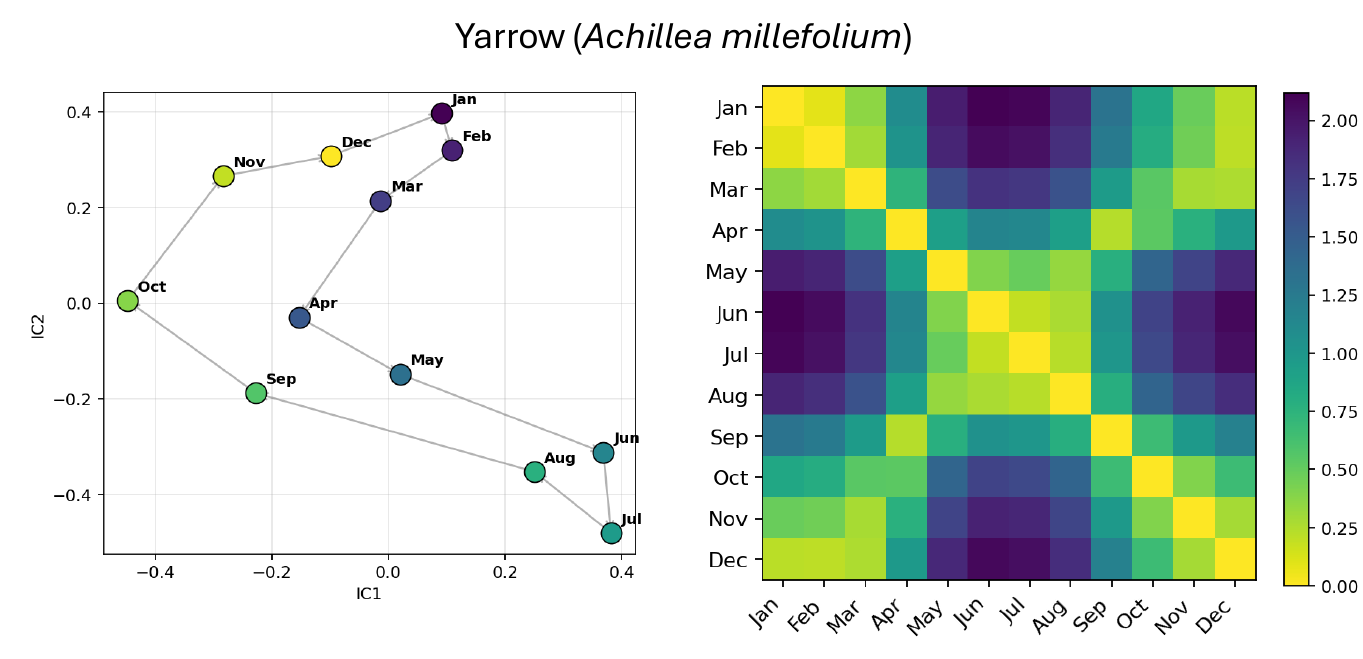}
\caption{\textbf{ICA dynamic time visualization.} ICA decomposition of species Yarrow, CONUS grid monthly average embeddings shows a cyclical nature in-line with changing seasons.}
\label{fig:ic-decomp}
\end{figure*}

Figure~\ref{fig:sim-map} provides qualitative support for the retrieval results by visualizing image-embedding similarity from each anchor across the test set in $\bz_d^v$. Similarity concentrates in species-appropriate regions and seasons: Oceanspray peaks on Jul 01 over the Puget lowlands and Willamette Valley and weakens into Pacific Northwest winter. Across Mar--Jul, oceanspray also shows a south-to-north progression in high-similarity regions, consistent with latitudinal phenology gradients in bloom timing. The non-overlapping spatial modes and approximately 80-day peak offset indicate state-conditioned spatiotemporal structure rather than a shared seasonal prior.

Figure~\ref{fig:ic-decomp} summarizes seasonal variation in the field embeddings through their monthly ICA components.

\section{Phenology Maps}
\label{app:phenology-maps}

\begin{figure*}
\centering
\includegraphics[width=\linewidth]{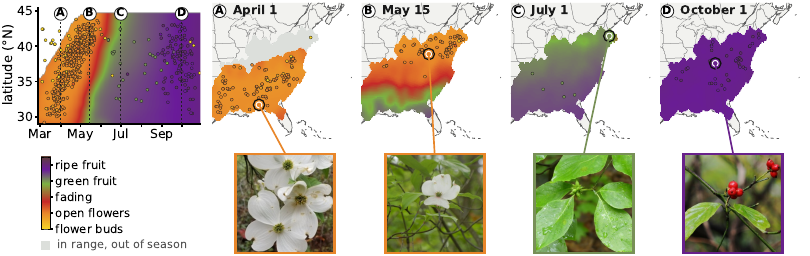}
\caption{\textbf{Phenology of flowering dogwood} Background colors show predicted reproductive stage from species and environmental context, without image inputs. The left panel summarizes predictions by latitude and week. Maps A--D show the four dates marked on the left. Dots represent held-out photographs colored by their VLM-derived stage on the same scale. The photographs below are selected examples from within a week of each map date. Grey indicates areas masked outside the displayed reproductive season.}
\label{fig:dogwood-map}
\end{figure*}

The field branch maps a species' phenological state at any location and date, given that the species is present. Queried on a 0.25$^\circ$ grid for each week of a typical year, it gives stage maps across a species' range. Combined with an occurrence model, these could become stage-resolved distribution maps. Here, we instead restrict every map to grid cells near the species' Pheno3M sightings. We illustrate stage maps read by the USA-NPN probe (Figure~\ref{fig:npn-stage-maps}). We evaluate field-only phenophase prediction on Pheno3M sightings under random and spatial holdouts (Table~\ref{tab:field-only}), and compare predicted phenological progression with held-out photos of flowering dogwood (Figure~\ref{fig:dogwood-map}).

\paragraph{Phenology maps.} Figure~\ref{fig:npn-stage-maps} shows open flower, leaf-out and autumn color maps for red maple and tulip tree. We query the field weekly on a 0.25$^\circ$ grid within 0.75$^\circ$ of the species' Pheno3M sightings. Each query uses the species name, climate history, and an AlphaEarth embedding. The USA-NPN probe (\S\ref{sec:results-foundation-probe}) maps each field embedding to the 13 USA-NPN phenophases. Each cell shows the week with the highest predicted probability, after light smoothing in space and time. Leaf-out advances northward, while autumn color progresses southward. Red maple flowers about two weeks before leaf-out, tulip tree about five weeks after. Quantitative comparisons of field-only phenophase prediction are reported in Figure~\ref{fig:npn-data-efficiency} and Tables~\ref{tab:npn-macro-ap}--\ref{tab:field-only}.

\begin{table}
\centering
\caption{\textbf{Field-only phenophase prediction on Pheno3M.} Macro AP using context only (species, location, date, and climate).}
\label{tab:field-only}
\small
\begin{tabular}{lcccc}
\toprule
\multirow{2}{*}{Model} & \multicolumn{2}{c}{Four phenophases} & \multicolumn{2}{c}{25 concepts} \\
\cmidrule(lr){2-3}\cmidrule(lr){4-5}
 & Random & Spatial & Random & Spatial \\
\midrule
\name & \textbf{0.644} & \textbf{0.655} & \textbf{0.258} & \textbf{0.230} \\
BioCLIP 2 & 0.589 & 0.632 & 0.199 & 0.186 \\
RCME & 0.589 & 0.627 & 0.197 & 0.185 \\
TaxaBind & 0.555 & 0.589 & 0.170 & 0.158 \\
ProM3E & 0.429 & 0.464 & 0.102 & 0.094 \\
\bottomrule
\end{tabular}
\end{table}

\paragraph{Field-only prediction.} Table~\ref{tab:field-only} evaluates the field underlying our maps on held-out Pheno3M observations. PhenoMap outperforms every baseline on the random and spatial splits for both four-phenophase and 25-concept prediction.

\paragraph{Seasonal phenology maps.} We map flowering dogwood (\textit{Cornus florida}) using \name's field embedding. We query the field as for Figure~\ref{fig:npn-stage-maps}.

An MLP is trained on the test sets to map field embeddings to the 25 concept probabilities. We smooth concept probabilities over three weeks and summarize them using the reproductive progress score defined for Figure~\ref{fig:fractional-line}. Cells are masked when the summed probability of reproductive concepts is below 0.35. 

Predictions show flowering advancing northward through spring, followed by fruit development. We compare each photograph's VLM-derived progress score with the prediction at its nearest grid cell and week. Predicted and photograph-derived scores have Spearman $\rho = 0.62$.

\begin{figure*}
\centering
\includegraphics[width=0.85\linewidth]{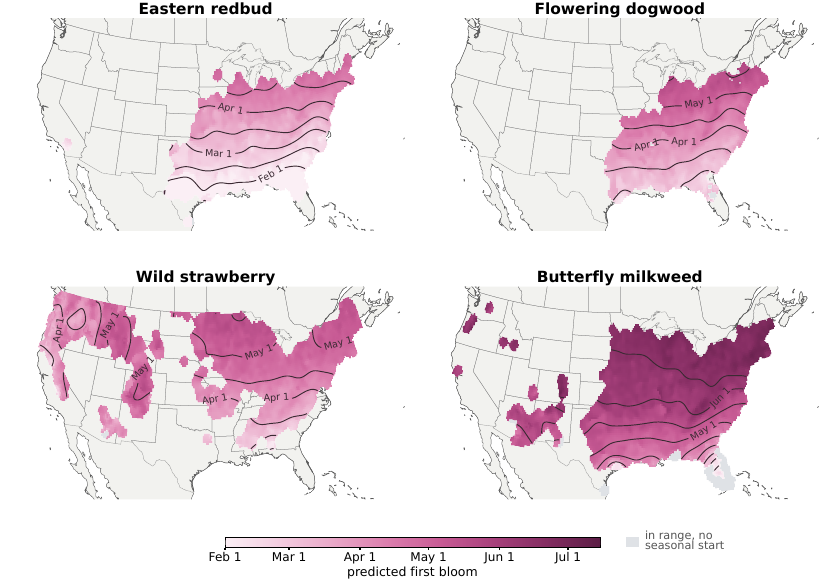}
\caption{\textbf{Predicted first-bloom dates.} Maps showing the date the predicted probability of flowering first exceeds 50\% in a typical year, with lines every two weeks.}
\label{fig:first-bloom}
\end{figure*}

\paragraph{First-bloom maps.} Thresholding the weekly maps gives derived products such as first-bloom dates (Figure~\ref{fig:first-bloom}). Across four example species, bloom advances northward in bands and follows elevation in the West. Redbud opens about a month before dogwood, and butterfly milkweed blooms in early summer.

\section{Semantic Embedding Richness}
Table~\ref{tab:MI} evaluates the informativeness of the learned image and text embeddings using entropy and mutual information estimates computed with CLUB~\citep{cheng2020club, liang2023factorized}. The entropy terms $H(\mathcal{I})$, $H(\mathcal{T})$ and $H(\mathcal{I, T})$ measure the total information content captured by the image and text embeddings, respectively, while the mutual information term $I(\mathcal{I};\mathcal{T})$ quantifies the amount of shared cross-modal information. The residual terms $H(\mathcal{I}) - I(\mathcal{I};\mathcal{T})$ and $H(\mathcal{T}) - I(\mathcal{I};\mathcal{T})$ correspond to unique information retained in each embedding space. Compared to BioCLIP and BioCLIP-2, our method produces substantially higher embedding entropy while also achieving the highest mutual information, indicating that the learned representations preserve richer semantic structure without sacrificing image–text alignment. Importantly, the larger residual information values suggest that the model retains more modality-specific information beyond the shared alignment signal, yielding embeddings that are both highly informative and complementary across modalities.

Table~\ref{tab:intrinsic-dim} reports the intrinsic dimensionality (ID) of the learned embeddings using the TwoNN~\citep{facco2017estimating} estimator. Intrinsic dimensionality provides an effective tool to measure representation compactness and redundancy. While BioCLIP and BioCLIP-2 exhibit higher intrinsic dimensionalities, our method achieves significantly lower IDs for both image and text embeddings. This indicates that the learned representations from our model lie on a more compact manifold containing task-specific rich information. This is consistent with other works which found that lower ID corresponds to linearly separable structures, higher task performance, and better generalization~\citep{rao2025measuring,ansuini2019intrinsic}.

\begin{table}[t]
\centering
\small
\caption{\textbf{Informativeness of Embeddings.} Evaluating the total, mutual and unique information of image and text embeddings using CLUB estimate.}
\label{tab:MI}
\begin{tabular}{lcccccc}
\toprule
Model & $H(\mathcal{I})$ & $H(\mathcal{T})$ & $I(\mathcal{I};\mathcal{T})$ & $H(\mathcal{I}) - I(\mathcal{I};\mathcal{T})$& $H(\mathcal{T}) - I(\mathcal{I};\mathcal{T})$&$H(\mathcal{I},\mathcal{T})$\\
\midrule
BioCLIP & 27.66 & 32.68 & 24.49 & 3.17 & 8.19 & 35.85\\
BioCLIP 2 & 26.88 & 27.44 & 21.74 & 5.14 & 5.70 & 32.58\\
\midrule
\textbf{Ours} & \textbf{62.65} & \textbf{54.92} & \textbf{26.00} & \textbf{36.65} & \textbf{28.92} & \textbf{91.57}\\
\bottomrule
\end{tabular}
\end{table}

\begin{table}[t]
\centering
\small
\caption{\textbf{Intrinsic Dimensionality (ID) of Embeddings}. We compute intrinsic dimension of image and text embeddings using the TwoNN method. Lower ID indicates compact and task-specific representations that are highly generalizable.}
\label{tab:intrinsic-dim}
\begin{tabular}{lcc}
\toprule
Model & $\mathcal{I}$ & $\mathcal{T}$\\
\midrule
BioCLIP & 20.37 & 20.46\\
BioCLIP 2 & 13.45 & 13.48\\
\midrule
\textbf{Ours} & 10.19 & 10.31 \\
\bottomrule
\end{tabular}
\end{table}

\section{Formalizing Phenological Bias in InfoNCE}
\label{app:infonce-proof}

Consider a species-image foundation model trained using the InfoNCE loss. Let $s$ be a species and $\phi$ denote its phenophase (e.g., vegetative, flowering). The training distribution of images for a given species can be decomposed by phenophase: $p(v|s) = \sum_{\phi} p(\phi|s) p(v|s, \phi)$, where $v$ is the image embedding and $p(\phi|s)$ is the marginal probability of observing a specific phenophase in the dataset.

\paragraph{Standard InfoNCE.}
In practice, InfoNCE optimizes contrastive alignment over a finite batch rather than the global population. However, under uniform random sampling, the empirical distribution of phenophases within any randomly sampled batch $\mathcal{B}_s$ for species $s$ reflects the global training distribution in expectation. Thus, at the population limit, minimizing the InfoNCE loss is equivalent to maximizing the mutual information $I(V; S)$. The optimal text embedding $t_s$ for species $s$ satisfies:
$$t_s \propto \mathbb{E}_{p(v|s)}[v] = \sum_{\phi} p(\phi|s) \mathbb{E}[v | s, \phi]$$
This demonstrates that the ideal text embedding $t_s$ is a convex combination of the phase-conditional image centroids $\mu_{s,\phi} = \mathbb{E}[v | s, \phi]$. If $p(\phi|s)$ is highly skewed in the training data (e.g., $p(\text{flowering}|s) \gg 0.25$), the batch will consistently be dominated by that phenophase. Consequently, $t_s$ will be pulled significantly closer to $\mu_{s,\text{flowering}}$ than to the centroids of underrepresented phases, inducing a systematic phenological bias.

\paragraph{Hierarchical InfoNCE.}
BioCLIP and BioCLIP 2 use hierarchical InfoNCE, which encodes hierarchy by passing a flattened taxonomic string (from Kingdom down to Species) through an autoregressive text encoder, or by randomly sampling from a mixture of text types (taxonomic, scientific, and common names) during training~\citep{gu2025bioclip2, stevens2024bioclip}. Let $T_s$ be the set of valid hierarchical text descriptions for species $s$. For a given batch, a text embedding $t \sim T_s$ is paired with an image $v \sim p(v|s)$.  

While this hierarchical text strategy robustly regularizes the text embedding space and acts as a strong prior for zero-shot generalization to unseen taxa, it does not alter the underlying image sampling distribution $p(v|s)$. The expected gradient updating any sampled hierarchical text representation $t \in T_s$ is still strictly governed by the weighted sum $\sum_{\phi} p(\phi|s) \mu_{s,\phi}$. Therefore, while higher-order taxonomic tokens help position the species globally within the tree of life, the local fine-grained alignment remains inherently biased toward the phenophases most frequently sampled into the batch.

\section{Implementation Details}
\label{app:implementation}

\paragraph{Compute and resources.}
All \name models are trained on a single GPU (NVIDIA H100, 80~GB) in bfloat16 mixed precision, batch size 8{,}192, with the AdamW optimizer (lr $5\times10^{-4}$, weight decay $10^{-4}$, gradient clipping at $1.0$).

\paragraph{Architecture Details.}
We provide architecture details for our small, medium, and large model in Table~\ref{tab:model-scales}. 

\begin{figure*}[t]
    \centering
    \includegraphics[width=0.7\linewidth]{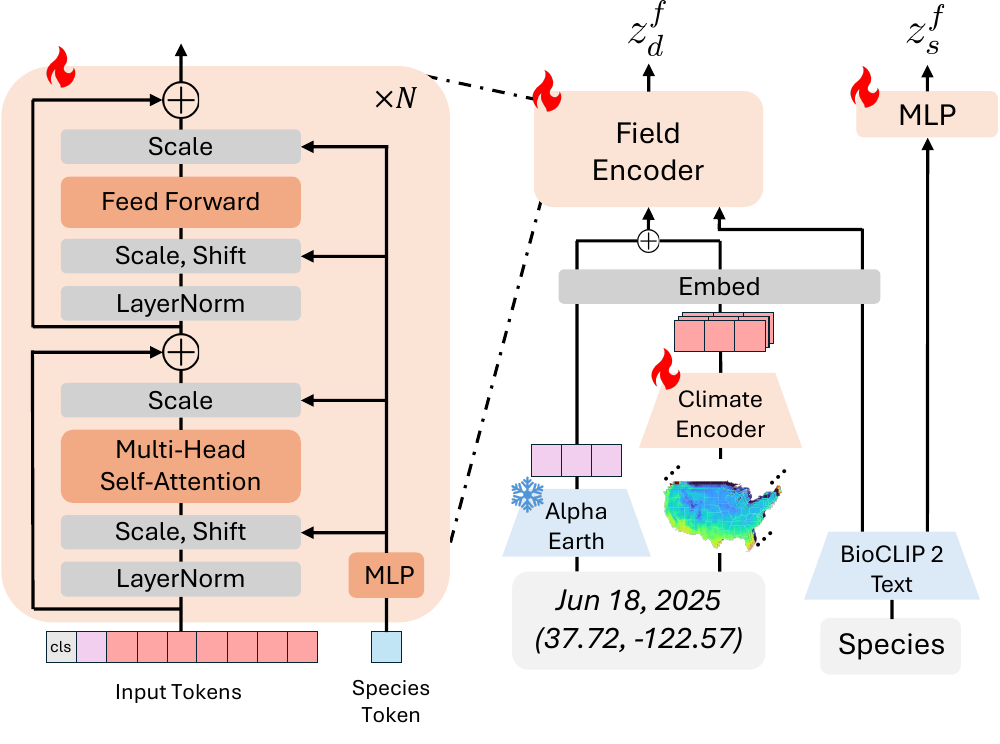} 
    \caption{\textbf{Field Branch Architecture.}}
    \label{fig:field}
\end{figure*}

\paragraph{Field Branch Details.}
As detailed in Figure~\ref{fig:field}, the \name field branch produces the static field embedding $\bz_{s}^f$ by passing a frozen BioCLIP 2 text embedding through a learnable projection. For the dynamic field embedding, 365-day PRISM climate windows are tokenized into 52 weekly tokens through 1D convolution with kernel size 7 and stride=7. These tokens, along with the spatiotemporally localized AlphaEarth embeddings are linearly projected into the hidden dimension of the field encoder. These tokens are concatenated with a learned CLS token and processed by Transformer blocks. Simultaneously, a frozen BioCLIP-2 species embedding modulates these layers via AdaLN-Zero to output the final dynamic field embedding, $\bz_{d}^f$.

\paragraph{Image Decoder Details.}
To prevent representation collapse, we reconstruct the frozen image embedding $\bz$ from the factorized embeddings ($\bz_s$, $\bz_d$). This is achieved using a learned 2-layer transformer decoder with self-attention, where $\bz_s$ and $\bz_d$ are treated as input tokens.

\paragraph{Cyclic phenophase weighting.}
\label{app:cyclic-weight}
Phases are indexed on the four-cycle vegetative $\to$ budding $\to$ flowering $\to$ fruiting $\to$ vegetative, and $\delta(a,b) = \min(|a-b|,\,4-|a-b|)$ is their cyclic distance. For anchor $i$ and instance $k$ with phases $\phi_i$ and $\phi_k$, the weight on the negative pool in Eq.~\ref{eq:dynamic} is
\begin{equation}
  W_{ik} = \begin{cases}
    0   & \delta(\phi_i,\phi_k) = 0 \quad \text{(identical phase, masked)} \\
    0.8 & \delta(\phi_i,\phi_k) = 1 \quad \text{(adjacent)} \\
    1   & \delta(\phi_i,\phi_k) = 2 \quad \text{(opposite)}
  \end{cases}
  \qquad W_{i,p(i)} = 1.
\end{equation}
It is defined on phenophase rather than day-of-year because the same date maps to different phenophases across species, latitudes, and climates. Related supervised and ordinal contrastive losses (SupCon~\citep{khosla2020supcon}, Rank-N-Contrast~\citep{zha2023rank}) are compared in Table~\ref{tab:ppe_ablations2}.

\begin{table}[H]
\centering
\caption{\name scale variants. Static and dynamic latent dimensions
sum to the total field embedding dimension. Trainable parameter counts
exclude the frozen BioCLIP~2 image and species text encoders. Steps and
wall-clock are measured under our species-stratified sampler with a
per-species cap.}
\label{tab:model-scales}
\small
\begin{tabular}{lccc}
\toprule
\textbf{Component} & \textbf{\name-S} & \textbf{\name-M} & \textbf{\name-L} \\
\midrule
Backbone (frozen)             & BioCLIP~2  & BioCLIP~2  & BioCLIP~2  \\
Image / species emb dim             & 768        & 768        & 768        \\
\midrule
Static latent dim ($z_s$)           & 192        & 384        & 576        \\
Dynamic latent dim ($z_d$)          & 64         & 128        & 192        \\
Total field embedding dim           & 256        & 512        & 768        \\
Field encoder hidden dim          & 128        & 256        & 512        \\
Field encoder layers / heads      & 2 / 4      & 3 / 4      & 4 / 4      \\
Decoder hidden / layers / heads     & 256 / 2 / 4 & 512 / 2 / 4 & 768 / 2 / 4 \\
\midrule
Trainable parameters                & 3.4M       & 13.0M & 37.2M     \\
Optimizer steps                     & 15k        & 15k & 30k       \\
\bottomrule
\end{tabular}
\end{table}

\section{Additional Ablation Studies}
\label{sec:add_ablate}

\paragraph{Static-Dynamic Dimension Ratio.}
We investigate the impact of the hidden dimension allocation between the static and dynamic components. Our baseline Small \name ($d=256$) model utilizes a 3:1 ratio (192 for the static factor, 64 for the dynamic factor). We ablate this against 1:1 (128, 128) and 6:1 (224, 32) dimension ratios. As shown in Table \ref{tab:ppe_ablations2}, our 3:1 baseline achieves slight performance gains over the alternative configurations. Based on these results, we adopt the 3:1 ratio for all subsequent scaling to larger models.

\paragraph{Losses.}
We compare our dynamic loss with Dynamic InfoNCE, a standard instance-discrimination objective, and Dynamic SupCon~\citep{khosla2020supcon}, which treats same-phenophase observations as positives. Dynamic Cyclic SupCon adds cyclic negative weighting to SupCon. We also compare with Dynamic RnC, adapted from Rank-N-Contrast~\citep{zha2023rank}, and Dynamic ConOrd~\citep{lee2026conord}, which use target-distance rankings and rank differences, respectively.

Dynamic SupCon gives higher image$\to$image R@5 than our loss on the random split (28.0 versus 27.3), while our loss gives higher field$\to$image R@5 (26.2 versus 23.1). ConOrd gives field$\to$image R@5 of 22.5 and image$\to$image R@5 of 27.3. We prioritize field$\to$image alignment because learning representations queryable from species and environmental context is our primary objective. Removing the reconstruction loss also reduces performance across all reported metrics.

\paragraph{LoRA Fine-tuning.}
To determine if tuning the vision encoder's weights improves representation learning, we apply LoRA finetuning to the BioCLIP 2 ViT backbone. Due to computational constraints, this necessitates lowering the training batch size to 256. For a direct comparison, we train a \name-S baseline at this identical, lower batch size. As observed in Table \ref{tab:ppe_lora_batch}, while LoRA finetuning provides marginal gains in Field $\to$ Image retrieval over the low-batch baseline, it ultimately degrades the visual representations, resulting in worsened Image $\to$ Image retrieval. More importantly, both low-batch configurations are still outperformed by our standard high-batch ($B=8192$) \name-S. 

\paragraph{Model Scaling.}
Finally, we scale the capacity of the \name model by increasing the total embedding dimension $d$. We evaluate \name-S ($d=256$), \name-M ($d=512$), and \name-L ($d=768$). As demonstrated in Table \ref{tab:ppe_scaling}, scaling the embedding dimension yields steady, consistent improvements across both retrieval tasks and corresponding metrics.

\begin{table*}[t]
  \centering  
  \caption{\textbf{More \name Ablations.} We evaluate based on matched-pair retrieval at $\alpha=0.9$. We use Small \name ($d=256$) for ablations, trained for 15k steps. 1:1 is (128, 128) and 6:1 is (224, 32) hidden dimension ratio for (static, dynamic) factors.}
  \label{tab:ppe_ablations2}
  \renewcommand{\arraystretch}{1.2}
  \setlength{\aboverulesep}{0pt}
  \setlength{\belowrulesep}{0pt}                                                                                                                                                                             
  \resizebox{\textwidth}{!}{%
  \begin{tabular}{l | ccc ccc | ccc ccc}                                                                                                                                                                       
  \hline   
  \multirow{3}{*}{\textbf{Method}}
  & \multicolumn{6}{c|}{\textbf{Field$\to$Image Retrieval}}
  & \multicolumn{6}{c}{\textbf{Image$\to$Image Retrieval}} \\
  \cline{2-13}
  & \multicolumn{3}{c}{\textbf{Random}}
  & \multicolumn{3}{c|}{\textbf{Spatial}}
  & \multicolumn{3}{c}{\textbf{Random}}
  & \multicolumn{3}{c}{\textbf{Spatial}} \\
  \cmidrule(lr){2-4}\cmidrule(lr){5-7}\cmidrule(lr){8-10}\cmidrule(lr){11-13}
  & $R@5$ & $R@10$ & $mAP$
  & $R@5$ & $R@10$ & $mAP$
  & $R@5$ & $R@10$ & $mAP$
  & $R@5$ & $R@10$ & $mAP$ \\
  \hline
  \rowcolor{supgray} \name-S & 26.2 & 49.6 & 54.3 & 25.4 & 47.4 & 51.9 & 27.3 & 49.5 & 53.0 & 27.9 & 50.0 & 53.5 \\
  \hline
  \multicolumn{13}{@{}l}{\textit{Static-Dynamic Dimension Ratio}} \\
  \hline
  1:1 & 25.9 & 49.3 & 53.9 & 25.0 & 47.1 & 51.4 & 27.2 & 49.3 & 52.8 & 27.7 & 49.8 & 53.3 \\
  6:1 & 26.0 & 49.5 & 54.2 & 24.9 & 47.3 & 51.6 & 27.2 & 49.4 & 52.9 & 27.8 & 49.7 & 53.4 \\
  \hline                                                                                                                                                                                                       
  \multicolumn{13}{@{}l}{\textit{Losses}} \\
  \hline
  w/ Dynamic InfoNCE       & 25.1 & 47.8 & 52.5 & 24.5 & 46.2 & 50.7 & 27.0 & 48.9 & 52.4 & 27.6 & 49.3 & 53.0 \\
  w/ Dynamic SupCon        & 23.1 & 44.5 & 49.2 & 22.5 & 43.1 & 47.6 & 28.0 & 50.7 & 54.1 & 28.5 & 51.3 & 54.8 \\
  w/ Dynamic Cyclic SupCon & 24.0 & 46.0 & 50.7 & 23.4 & 44.2 & 48.8 & 27.3 & 49.4 & 52.9 & 28.0 & 50.0 & 53.6 \\
  w/ Dynamic RnC           & 25.3 & 48.6 & 52.8 & 24.7 & 47.0 & 51.1 & 27.7 & 50.5 & 53.7 & 28.4 & 51.2 & 54.5 \\
  w/ Dynamic ConOrd & 22.5 & 43.2 & 48.4 & 21.5 & 41.5 & 46.1 & 27.3 & 49.1 & 52.2 & 27.8 & 49.4 & 52.6 \\
  w/o reconstruction    & 23.5 & 44.1 & 48.0 & 22.2 & 41.7 & 44.7 & 24.6 & 44.1 & 46.9 & 24.5 & 43.4 & 46.1 \\
  \bottomrule
  \end{tabular}%
  }
\end{table*}

\begin{table*}[t]
\centering
\caption{\textbf{LoRA Finetuning BioCLIP 2 ViT.} Due to computational cost, we lower the batch size with LoRA Finetuning. For direct comparison, we also evaluate \name-S with the same batch size.}
\label{tab:ppe_lora_batch}
\renewcommand{\arraystretch}{1.2} 
\setlength{\aboverulesep}{0pt}
\setlength{\belowrulesep}{0pt}
\resizebox{\textwidth}{!}{%
\begin{tabular}{l|c | ccc ccc | ccc ccc}
\hline
\multirow{3}{*}{\textbf{Method}} 
& \multirow{3}{*}{\textbf{Batch size}}
& \multicolumn{6}{c|}{\textbf{Field $\to$ Image Retrieval}} 
& \multicolumn{6}{c}{\textbf{Image $\to$ Image Retrieval}} \\
\cline{3-14}
& 
& \multicolumn{3}{c}{\textbf{Random}} 
& \multicolumn{3}{c|}{\textbf{Spatial}} 
& \multicolumn{3}{c}{\textbf{Random}} 
& \multicolumn{3}{c}{\textbf{Spatial}} \\
\cmidrule(lr){3-5}\cmidrule(lr){6-8}\cmidrule(lr){9-11}\cmidrule(lr){12-14}
& & $R@5$ & $R@10$ & $mAP$ 
& $R@5$ & $R@10$ & $mAP$ 
& $R@5$ & $R@10$ & $mAP$ 
& $R@5$ & $R@10$ & $mAP$ \\
\hline
\name-S         & 8192 & 26.2 & 49.6 & 54.3 & 25.4 & 47.4 & 51.9 & 27.3 & 49.5 & 53.0 & 27.9 & 50.0 & 53.5 \\
\name-S         & 256  & 24.2 & 46.3 & 50.5 & 23.5 & 44.4 & 48.7 & 26.6 & 47.8 & 51.1 & 27.0 & 48.4 & 51.7 \\
\name-S w/ LoRA & 256  & 25.0 & 46.8 & 50.9 & 24.3 & 45.1 & 49.0 & 26.0 & 46.8 & 50.1 & 26.6 & 47.2 & 50.5 \\
\hline
\end{tabular}%
}
\end{table*}

\begin{table*}[t]
\centering
\caption{\textbf{\name size matters.} Scaling \name to larger embedding dimensions improves compositional retrieval.}
\label{tab:ppe_scaling}
\renewcommand{\arraystretch}{1.2} 
\setlength{\aboverulesep}{0pt}
\setlength{\belowrulesep}{0pt}
\resizebox{\textwidth}{!}{%
\begin{tabular}{l| c | ccc | ccc | ccc | ccc} 
\hline          
\multirow{3}{*}{\textbf{Method}} & \multirow{3}{*}{\textbf{Dim}} & \multicolumn{6}{c|}{\textbf{Field $\to$ Image Retrieval}} & \multicolumn{6}{c}{\textbf{Image $\to$ Image Retrieval}} \\
\cline{3-14}
& & \multicolumn{3}{c|}{\textbf{Random}} & \multicolumn{3}{c|}{\textbf{Spatial}} & \multicolumn{3}{c|}{\textbf{Random}} & \multicolumn{3}{c}{\textbf{Spatial}} \\
\cmidrule(lr){3-5} \cmidrule(lr){6-8} \cmidrule(lr){9-11} \cmidrule(lr){12-14}
& & $R@5$ & $R@10$ & $mAP$ & $R@5$ & $R@10$ & $mAP$ & $R@5$ & $R@10$ & $mAP$ & $R@5$ & $R@10$ & $mAP$ \\
\hline
\name-S & 256 & 26.2 & 49.6 & 54.3 & 25.4 & 47.4 & 51.9 & 27.3 & 49.5 & 53.0 & 27.9 & 50.0 & 53.5 \\
\name-M & 512 & 27.7 & 52.8 & 57.7 & 26.8 & 50.3 & 55.0 & 27.8 & 50.4 & 54.1 & 28.2 & 50.4 & 54.2 \\
\name-L & 768 & \textbf{29.2} & \textbf{55.1} & \textbf{60.3} & \textbf{27.7} & \textbf{52.0} & \textbf{56.7} & \textbf{28.6} & \textbf{52.0} & \textbf{56.1} & \textbf{28.4} & \textbf{51.0} & \textbf{54.9} \\
\hline
\end{tabular}%
}
\end{table*}

\section{Additional Experiments}
\subsection{Species identification across phenophases}
\label{app:species-id-phenophase}

To test whether the retrieval preference in Table~\ref{tab:retrieval-bias} also corresponds to differences in species recognition, we evaluate identification accuracy separately for each phenophase. \name's static channel achieves the highest accuracy in every phenophase and the smallest flowering-to-vegetative gap (Table~\ref{tab:species-id-phenophase}).

\begin{table}[H]
\centering
\caption{\textbf{Species identification by phenophase.} Top-1 accuracy (\%) classifying each test image among 427 species by nearest species embedding, with 8 images per species and phenophase (13,664 images).}
\label{tab:species-id-phenophase}
\small
\begin{tabular}{lccccc}
\toprule
Model & Vegetative & Budding & Flowering & Fruiting & Flow.\,$-$\,Veg. \\
\midrule
TaxaBind & 46.0 & 61.1 & 64.3 & 52.8 & +18.3 \\
BioCLIP & 44.7 & 60.2 & 62.9 & 51.3 & +18.3 \\
BioCLIP 2 & 69.6 & 76.8 & 77.0 & 74.4 & +7.5 \\
BioCLIP 2-FT & 76.1 & 84.9 & 86.0 & 81.9 & +9.9 \\
\name\ $\bz_s$ & \textbf{88.4} & \textbf{93.6} & \textbf{94.7} & \textbf{91.6} & \textbf{+6.3} \\
\bottomrule
\end{tabular}
\end{table}

\paragraph{Coarse phenophase retrieval.}
Table~\ref{tab:ndcg-inat-phenophase-k5} reports NDCG@5 using the four iNaturalist phenophase labels, complementing the 25-concept evaluation in Table~\ref{tab:ndcg-combined-k5}.

\begin{table}[H]
    \centering
    \renewcommand{\arraystretch}{1.2}
    \setlength{\aboverulesep}{0pt}
    \setlength{\belowrulesep}{0pt}
     \caption{\textbf{Pheno3M 4-class phenophase retrieval (NDCG@5).} Field$\to$image and image$\to$image ranking on the random and spatial splits. \textit{Same} restricts the gallery to same-species images, \textit{All} uses the full pool, and \textit{Cross} restricts to cross-species images. Relevance uses iNat's 4-class label (no\_phenology, budding, flowering, fruiting). Best per column in bold.}
    \resizebox{\textwidth}{!}{%
    \begin{tabular}{l | ccc ccc | ccc ccc}
    \hline
    \multirow{3}{*}{\textbf{Method}}
    & \multicolumn{6}{c|}{\textbf{Field$\to$Image Retrieval}}
    & \multicolumn{6}{c}{\textbf{Image$\to$Image Retrieval}} \\
    \cline{2-13}
    & \multicolumn{3}{c}{\textbf{Random}}
    & \multicolumn{3}{c|}{\textbf{Spatial}}
    & \multicolumn{3}{c}{\textbf{Random}}
    & \multicolumn{3}{c}{\textbf{Spatial}} \\
    \cmidrule(lr){2-4}\cmidrule(lr){5-7}\cmidrule(lr){8-10}\cmidrule(lr){11-13}
    & $Same$ & $All$ & $Cross$
    & $Same$ & $All$ & $Cross$
    & $Same$ & $All$ & $Cross$
    & $Same$ & $All$ & $Cross$ \\
    \hline
    TaxaBind~\citep{sastry2024taxabind} & 0.419 & 0.529 & 0.344 & 0.535 & 0.643 & 0.457 & 0.609 & 0.616 & 0.505 & 0.761 & 0.752 & 0.672 \\
    RCME~\citep{sastry2025global} & 0.426 & 0.530 & 0.347 & 0.536 & 0.647 & 0.466 & 0.624 & 0.622 & 0.522 & 0.770 & 0.757 & 0.677 \\
    ProM3E~\citep{sastry2025prom3e} & 0.453 & 0.435 & 0.267 & 0.545 & 0.530 & 0.342 & 0.565 & 0.577 & 0.447 & 0.724 & 0.710 & 0.602 \\
    BioTrove-CLIP~\citep{yang2024arboretum} & 0.418 & 0.499 & 0.340 & 0.507 & 0.605 & 0.443 & 0.610 & 0.609 & 0.473 & 0.759 & 0.747 & 0.623 \\
    BioCLIP~\citep{stevens2024bioclip} & 0.428 & 0.528 & 0.348 & 0.537 & 0.647 & 0.462 & 0.621 & 0.617 & 0.513 & 0.766 & 0.751 & 0.663 \\
    BioCLIP 2~\citep{gu2025bioclip2} & 0.435 & 0.523 & 0.349 & 0.508 & 0.625 & 0.434 & 0.631 & 0.626 & 0.494 & 0.781 & 0.760 & 0.656 \\
    BioCLIP 2--FT~\citep{gu2025bioclip2}    & 0.457 & 0.545 & 0.365 & 0.550 & 0.659 & 0.472 & 0.596 & 0.593 & 0.410 & 0.734 & 0.728 & 0.529 \\
    BioCLIP 2--Sup~\citep{gu2025bioclip2}   & 0.440 & 0.380 & 0.335 & 0.525 & 0.470 & 0.445 & \textbf{0.690} & 0.535 & 0.505 & \textbf{0.801} & 0.665 & 0.660 \\
    \hline
    \rowcolor{supgray}\name $\bz_d$ & \textbf{0.590} & \textbf{0.619} & \textbf{0.502} & \textbf{0.695} & \textbf{0.715} & \textbf{0.625} & 0.673 & \textbf{0.667} & \textbf{0.596} & 0.794 & \textbf{0.785} & \textbf{0.728} \\
    \hline
    \end{tabular}%
    }
    \label{tab:ndcg-inat-phenophase-k5}
\end{table}

\begin{table}[H]
\centering
\renewcommand{\arraystretch}{1.2}
\setlength{\aboverulesep}{0pt}
\setlength{\belowrulesep}{0pt}
\caption{\textbf{Factorized channel ablation.} The static channel $\bz_s$ is supervised toward species identity, the dynamic channel $\bz_d$ toward phenology, and late fusion combines their similarity scores with weights of $0.9$ on $\bz_s$ and $0.1$ on $\bz_d$. $\bz_d$ is strongest on phenophase NDCG@5; late fusion is strongest on compositional matched-pair retrieval, which requires matching both species and phenophase. Best per column in bold within each block.}
\label{tab:factorized-ablation}
\resizebox{\textwidth}{!}{%
\begin{tabular}{l | ccc ccc | ccc ccc}
\toprule
& \multicolumn{6}{c|}{\textbf{Field$\to$Image Retrieval}} & \multicolumn{6}{c}{\textbf{Image$\to$Image Retrieval}} \\
\cmidrule(lr){2-7}\cmidrule(lr){8-13}
& \multicolumn{3}{c}{Random} & \multicolumn{3}{c|}{Spatial} & \multicolumn{3}{c}{Random} & \multicolumn{3}{c}{Spatial} \\
\midrule
\multicolumn{13}{l}{\textit{Phenophase NDCG@5 (Pheno3M 4-class)}} \\
\cmidrule(lr){2-4}\cmidrule(lr){5-7}\cmidrule(lr){8-10}\cmidrule(lr){11-13}
& Same & All & Cross & Same & All & Cross & Same & All & Cross & Same & All & Cross \\
\midrule
$\bz_s$ (static)   & 0.430 & 0.528 & 0.331 & 0.528 & 0.642 & 0.452 & 0.587 & 0.586 & 0.406 & 0.734 & 0.720 & 0.543 \\
$\bz_d$ (dynamic)  & \textbf{0.597} & \textbf{0.622} & \textbf{0.530} & \textbf{0.684} & \textbf{0.712} & \textbf{0.623} & \textbf{0.688} & \textbf{0.675} & \textbf{0.618} & \textbf{0.808} & \textbf{0.796} & \textbf{0.750} \\
Late $\alpha=0.9$  & 0.574 & 0.597 & 0.426 & 0.666 & 0.712 & 0.548 & 0.654 & 0.631 & 0.506 & 0.788 & 0.765 & 0.650 \\
\midrule
\multicolumn{13}{l}{\textit{Compositional matched-pair retrieval}} \\
\cmidrule(lr){2-4}\cmidrule(lr){5-7}\cmidrule(lr){8-10}\cmidrule(lr){11-13}
& R@5 & R@10 & mAP & R@5 & R@10 & mAP & R@5 & R@10 & mAP & R@5 & R@10 & mAP \\
\midrule
$\bz_s$ (static)   & 21.2 & 43.3 & 48.3 & 21.5 & 42.4 & 46.7 & 26.0 & 47.7 & 51.9 & 25.8 & 46.7 & 50.4 \\
$\bz_d$ (dynamic)  & 17.2 & 26.4 & 23.9 & 16.1 & 25.2 & 23.1 & 15.7 & 23.7 & 21.2 & 16.4 & 25.2 & 22.8 \\
Late $\alpha=0.9$  & \textbf{29.2} & \textbf{55.1} & \textbf{60.3} & \textbf{27.7} & \textbf{52.0} & \textbf{56.7} & \textbf{28.6} & \textbf{52.0} & \textbf{56.1} & \textbf{28.4} & \textbf{51.0} & \textbf{54.9} \\
\bottomrule
\end{tabular}%
}
\end{table}

\subsection{Metadata and self-supervised baselines}
\label{app:extra-baselines}

Tables~\ref{tab:extra-matched-pair} and~\ref{tab:extra-ndcg} extend the main-text comparison. \textbf{$\oplus$ fields} tests whether \name's gain comes from access to time, location, climate, and satellite metadata rather than from factorization. BioCLIP 2 receives the same inputs through the same field encoder as \name, the static and dynamic factors are concatenated on both the image and field sides, and a single InfoNCE loss aligns them. All $\oplus$ fields variants are trained for 15k steps in the \name-S setting of Table~\ref{tab:matched-pair-k5-log}. We also compare with \textbf{DINOv3}~\citep{simeoni2025dinov3} which tests whether phenological signal is already present in generic self-supervised features, frozen and with a phenophase-supervised head. It has no text or field encoder, so field$\to$image cells are marked --.

\textbf{Metadata alone does not close the gap.} On matched-pair retrieval, frozen $\oplus$ fields falls far short (21.8 vs.\ 29.2 R@5 on Random field$\to$image) and even degrades mAP relative to plain frozen BioCLIP 2 (37.7 vs.\ 44.7). Appending metadata entangles species and phenology and factorization recovers the joint structure.

\textbf{Tuning the backbone does not substitute for factorization.} Finetuned $\oplus$ fields improves on frozen $\oplus$ fields in field$\to$image matched-pair retrieval and supervised $\oplus$ fields improves further, but both remain well short of \name and their image$\to$image gains are modest. We hypothesize that tuning the BioCLIP 2 ViT collapses the visual embedding around the coarser metadata target, making it less discriminative within a phase.

\textbf{Generic features encode phenophase but not its composition with species.} Supervised DINOv3 is the strongest method on fine-grained image$\to$image retrieval, but our main capability is to capture the composition of phenophase with species, on which it is weakest. On matched-pair retrieval, frozen DINOv3 reaches only 18.6 R@5 (image$\to$image, Random) against \name's 28.6, and supervision makes it worse (12.0). DINOv3 also cannot be queried by species and context. 

\begin{table}[H]
    \centering
    \renewcommand{\arraystretch}{1.2}
    \setlength{\aboverulesep}{0pt}
    \setlength{\belowrulesep}{0pt}
    \caption{\textbf{Matched-pair retrieval (species $\land$ phenophase) for metadata and self-supervised baselines.} Same protocol and columns as Table~\ref{tab:matched-pair}. $\oplus$ fields: BioCLIP 2 with the same field inputs as \name, concatenated rather than factorized (see text). DINOv3 has no field encoder, so field$\to$image cells are marked --. Best per column in bold.}
    \resizebox{\textwidth}{!}{%
    \begin{tabular}{l | ccc ccc | ccc ccc}
    \hline
    \multirow{3}{*}{\textbf{Method}}
    & \multicolumn{6}{c|}{\textbf{Field$\to$Image Retrieval}}
    & \multicolumn{6}{c}{\textbf{Image$\to$Image Retrieval}} \\
    \cline{2-13}
    & \multicolumn{3}{c}{\textbf{Random}} & \multicolumn{3}{c|}{\textbf{Spatial}}
    & \multicolumn{3}{c}{\textbf{Random}} & \multicolumn{3}{c}{\textbf{Spatial}} \\
    \cmidrule(lr){2-4}\cmidrule(lr){5-7}\cmidrule(lr){8-10}\cmidrule(lr){11-13}
    & $R@5$ & $R@10$ & $mAP$ & $R@5$ & $R@10$ & $mAP$ & $R@5$ & $R@10$ & $mAP$ & $R@5$ & $R@10$ & $mAP$ \\
    \hline
    \multicolumn{1}{l|}{BioCLIP 2~\citep{gu2025bioclip2}} & \multicolumn{6}{c|}{} & \multicolumn{6}{c}{} \\
    \quad frozen                     & 20.2 & 39.4 & 44.7 & 19.9 & 39.2 & 43.9 & 27.2 & 48.8 & 51.5 & 27.9 & 49.6 & 52.3 \\
    \quad finetuned                  & 23.2 & 44.5 & 49.3 & 20.8 & 39.2 & 43.7 & 25.6 & 46.8 & 51.5 & 25.0 & 45.0 & 48.9 \\
    \quad supervised                 & 22.5 & 43.0 & 47.8 & 20.1 & 38.0 & 42.5 & 27.4 & 50.3 & 54.2 & 27.0 & 48.3 & 52.6 \\
    \quad frozen $\oplus$ fields     & 21.8 & 37.7 & 37.7 & 21.9 & 38.0 & 38.6 & 24.4 & 42.1 & 42.7 & 25.2 & 43.2 & 44.5 \\
    \quad finetuned $\oplus$ fields  & 23.7 & 43.3 & 46.5 & 23.2 & 42.6 & 45.8 & 25.6 & 45.5 & 48.2 & 26.4 & 46.7 & 49.7 \\
    \quad supervised $\oplus$ fields & 24.3 & 44.5 & 47.8 & 24.2 & 43.9 & 47.2 & 25.7 & 45.9 & 48.3 & 26.5 & 46.7 & 49.5 \\
    \hline
    \multicolumn{1}{l|}{DINOv3~\citep{simeoni2025dinov3}} & \multicolumn{6}{c|}{} & \multicolumn{6}{c}{} \\
    \quad frozen     & -- & -- & -- & -- & -- & -- & 18.6 & 29.9 & 28.4 & 21.5 & 34.4 & 33.7 \\
    \quad supervised & -- & -- & -- & -- & -- & -- & 12.0 & 17.8 & 15.2 & 14.6 & 21.7 & 19.4 \\
    \hline
    \rowcolor{supgray}\name & \textbf{29.2} & \textbf{55.1} & \textbf{60.3} & \textbf{27.7} & \textbf{52.0} & \textbf{56.7} & \textbf{28.6} & \textbf{52.0} & \textbf{56.1} & \textbf{28.4} & \textbf{51.0} & \textbf{54.9} \\
    \hline
    \end{tabular}}
    \label{tab:extra-matched-pair}
\end{table}

\begin{table}[H]
    \centering
    \renewcommand{\arraystretch}{1.2}
    \setlength{\aboverulesep}{0pt}
    \setlength{\belowrulesep}{0pt}
    \caption{\textbf{Fine-grained phenological retrieval (25 concepts, NDCG@5) for metadata and self-supervised baselines.} Same protocol and columns as Table~\ref{tab:ndcg-combined-k5}; $\oplus$ fields and -- as in Table~\ref{tab:extra-matched-pair}. Best per column in bold.}
    \resizebox{\textwidth}{!}{%
    \begin{tabular}{l | ccc ccc | ccc ccc}
    \hline
    \multirow{3}{*}{\textbf{Method}}
    & \multicolumn{6}{c|}{\textbf{Field$\to$Image Retrieval}}
    & \multicolumn{6}{c}{\textbf{Image$\to$Image Retrieval}} \\
    \cline{2-13}
    & \multicolumn{3}{c}{\textbf{Random}} & \multicolumn{3}{c|}{\textbf{Spatial}}
    & \multicolumn{3}{c}{\textbf{Random}} & \multicolumn{3}{c}{\textbf{Spatial}} \\
    \cmidrule(lr){2-4}\cmidrule(lr){5-7}\cmidrule(lr){8-10}\cmidrule(lr){11-13}
    & $Same$ & $All$ & $Cross$ & $Same$ & $All$ & $Cross$ & $Same$ & $All$ & $Cross$ & $Same$ & $All$ & $Cross$ \\
    \hline
    \multicolumn{1}{l|}{BioCLIP 2~\citep{gu2025bioclip2}} & \multicolumn{6}{c|}{} & \multicolumn{6}{c}{} \\
    \quad frozen                     & 0.623 & 0.538 & 0.385 & 0.593 & 0.519 & 0.407 & 0.765 & 0.641 & 0.514 & 0.754 & 0.638 & 0.540 \\
    \quad finetuned                  & 0.641 & 0.637 & 0.405 & 0.614 & 0.629 & 0.421 & 0.738 & 0.667 & 0.433 & 0.721 & 0.669 & 0.458 \\
    \quad supervised                 & 0.640 & 0.635 & 0.402 & 0.612 & 0.625 & 0.418 & 0.762 & 0.688 & 0.460 & 0.745 & 0.682 & 0.475 \\
    \quad frozen $\oplus$ fields     & 0.733 & 0.660 & 0.483 & \textbf{0.705} & 0.648 & 0.491 & 0.776 & 0.706 & 0.545 & 0.760 & 0.704 & 0.563 \\
    \quad finetuned $\oplus$ fields  & 0.721 & 0.587 & 0.421 & 0.694 & 0.569 & 0.432 & 0.748 & 0.637 & 0.455 & 0.723 & 0.629 & 0.474 \\
    \quad supervised $\oplus$ fields & 0.730 & 0.579 & 0.429 & 0.699 & 0.549 & 0.432 & 0.765 & 0.668 & 0.502 & 0.745 & 0.668 & 0.523 \\
    \hline
    \multicolumn{1}{l|}{DINOv3~\citep{simeoni2025dinov3}} & \multicolumn{6}{c|}{} & \multicolumn{6}{c}{} \\
    \quad frozen     & -- & -- & -- & -- & -- & -- & 0.799 & 0.692 & 0.603 & 0.787 & 0.688 & 0.618 \\
    \quad supervised & -- & -- & -- & -- & -- & -- & \textbf{0.810} & \textbf{0.760} & \textbf{0.644} & \textbf{0.796} & \textbf{0.756} & \textbf{0.655} \\
    \hline
    \rowcolor{supgray}\name $\bz_d$ & \textbf{0.740} & \textbf{0.671} & \textbf{0.502} & 0.697 & \textbf{0.654} & \textbf{0.498} & 0.776 & 0.702 & 0.545 & 0.761 & 0.696 & 0.558 \\
    \hline
    \end{tabular}}
    \label{tab:extra-ndcg}
\end{table}

\subsection{Retrieval error analysis}
\label{app:error-analysis}

Matched-pair retrieval is demanding: a gallery item is relevant only when species and phenophase both match, and the gallery is balanced across cells to remove the flowering skew of Table~\ref{tab:retrieval-bias}, so absolute recall is modest for every model. Table~\ref{tab:matched-pair-by-phase} breaks down the R@10 of Table~\ref{tab:matched-pair} by query phenophase. \name is best for every query phenophase, with the largest field$\to$image gains over the strongest baseline on vegetative (+23.4) and fruiting (+19.7) queries. Table~\ref{tab:confusion} groups the phenophase of \name's top-10 field$\to$image retrievals by query phenophase on the random split. The main confusion is between adjacent stages, and distant-stage confusions are rare. 

\begin{table}[H]
\centering
\small
\setlength{\tabcolsep}{4pt}
\caption{\textbf{Matched-pair retrieval by query phenophase.} Recall@10 on the random split, broken down from Table~\ref{tab:matched-pair} by the phenophase of the query. Best per column in bold.}
\label{tab:matched-pair-by-phase}
\begin{tabular}{@{}l rrrrr rrrrr@{}}
\toprule
& \multicolumn{5}{c}{\textbf{Field$\to$Image}} & \multicolumn{5}{c}{\textbf{Image$\to$Image}} \\
\cmidrule(lr){2-6}\cmidrule(lr){7-11}
\textbf{Method} & All & Veg. & Bud. & Flow. & Fruit & All & Veg. & Bud. & Flow. & Fruit \\
\midrule
TaxaBind & 38.0 & 17.1 & 30.8 & 45.6 & 27.6 & 27.0 & 20.9 & 22.5 & 30.6 & 20.8 \\
RCME & 39.6 & 19.4 & 31.0 & 47.4 & 29.5 & 30.5 & 25.3 & 24.9 & 34.3 & 23.6 \\
ProM3E & 24.4 & 12.7 & 20.6 & 28.4 & 19.5 & 27.0 & 20.9 & 22.5 & 30.6 & 20.8 \\
BioTrove-CLIP & 24.8 & 14.7 & 19.5 & 29.4 & 17.8 & 36.1 & 30.0 & 28.9 & 40.6 & 28.4 \\
BioCLIP & 38.8 & 18.2 & 31.7 & 46.6 & 27.5 & 28.0 & 22.5 & 23.2 & 31.6 & 21.2 \\
BioCLIP 2 & 43.4 & 30.5 & 33.0 & 50.5 & 32.8 & 48.8 & 47.6 & 37.9 & 53.2 & 41.4 \\
BioCLIP 2-FT & 44.5 & 30.5 & 33.1 & 52.5 & 31.7 & 46.8 & 41.6 & 36.8 & 51.9 & 38.8 \\
\name & \textbf{55.1} & \textbf{53.9} & \textbf{40.2} & \textbf{59.4} & \textbf{52.5} & \textbf{52.0} & \textbf{52.0} & \textbf{40.3} & \textbf{55.4} & \textbf{49.0} \\
\bottomrule
\end{tabular}
\end{table}

\begin{table}[H]
\centering
\footnotesize
\caption{\textbf{Phenophase of \name top-10 field$\to$image retrievals by query phenophase} (random split, row-normalized).}
\label{tab:confusion}
\begin{tabular}{l cccc}
\toprule
Query $\downarrow$ / Retrieved $\rightarrow$ & Vegetative & Budding & Flowering & Fruiting \\
\midrule
Vegetative & 0.62 & 0.10 & 0.10 & 0.18 \\
Budding    & 0.07 & 0.42 & 0.39 & 0.12 \\
Flowering  & 0.03 & 0.23 & 0.62 & 0.11 \\
Fruiting   & 0.14 & 0.10 & 0.17 & 0.59 \\
\bottomrule
\end{tabular}
\end{table}

\subsection{USA-NPN evaluation by observer group}
\label{app:npn-observer-groups}

Using the \texttt{partner\_group} field, we evaluate visits by NEON field technicians separately from all other visits, which include both volunteer and professional contributions (Table~\ref{tab:npn-neon}). NEON records contain labels for only 8 of the 13 classes (classes 1--5, 7, 10, and 12 in Table~\ref{tab:npn-classes}), so both groups are evaluated on these shared classes. \name leads both baselines in every split for both groups. Thus, its advantage persists on records collected by professional field technicians. Absolute AP is higher on NEON visits for every model, but the groups differ in positive rates and monitoring density.

\begin{table}[H]
\centering
\caption{\textbf{USA-NPN macro AP by observer group.} Macro AP on active visits over the 8 classes present in NEON records, for visits by NEON field technicians and all other visits. Same probes as Table~\ref{tab:npn-macro-ap} at 1M training visits, trained on all observers. Both baselines pair species embeddings with year-to-date growing degree days. Values are not directly comparable to Table~\ref{tab:npn-macro-ap}, which averages over 13 classes.}
\label{tab:npn-neon}
\small
\begin{tabular}{lcccccc}
\toprule
\multirow{2}{*}{Model} & \multicolumn{3}{c}{NEON} & \multicolumn{3}{c}{Other observers} \\
\cmidrule(lr){2-4}\cmidrule(lr){5-7}
 & Random & Temporal & Spatial & Random & Temporal & Spatial \\
\midrule
\name & \textbf{0.711} & \textbf{0.656} & \textbf{0.683} & \textbf{0.631} & \textbf{0.608} & \textbf{0.562} \\
TaxaBind & 0.680 & 0.613 & 0.627 & 0.594 & 0.584 & 0.520 \\
BioCLIP 2 & 0.618 & 0.603 & 0.619 & 0.544 & 0.534 & 0.497 \\
\midrule
Active test visits & 45K & 52K & 91K & 156K & 236K & 263K \\
\bottomrule
\end{tabular}
\end{table}

\section{Limitations}
\label{sec:limitations}
Pheno3M currently focuses on the contiguous United States, providing a strong foundation for large-scale phenological modeling. Expanding the framework globally with additional imagery and climate data offers an exciting direction for future work and would enable broader ecological coverage across diverse ecosystems. Beyond phenology, the dual-axis factorization framework could naturally be extended to capture other within-species dimensions such as habitat, microhabitat, and ecological context. The longitudinal structure of Pheno3M also creates a promising pathway toward phenological forecasting.

While citizen-science datasets inevitably contain geographic, taxonomic, and observer-driven biases, Pheno3M explicitly addresses important entanglement effects through the species-channel debiasing strategy described in \S~\ref{sec:entanglement}. Acquisition-level variability cannot be controlled at collection time, so fine-grained cues are not uniformly visible; recent work has shown that ecological models remain robust to such noise at the aggregate level even as rare and visually similar cases become harder~\citep{bevan2026camera}.

\end{document}